\documentclass[draft]{agujournal2019}
\usepackage{verbatim}
\usepackage{multirow}
\usepackage{amsmath}
\usepackage{url} 
\usepackage{lineno}
\usepackage[inline]{trackchanges} 
\usepackage{soul}
\draftfalse

\journalname{}
\makeatletter
\def\@oddhead{}
\def\@evenhead{}
\makeatother
\begin{document}
%
%


\title{
Understanding Neural Network Reparameterization in Geophysical Inversion from an Optimization Perspective
}

%
%




\authors{Anran Xu\affil{1}, Lindsey J. Heagy\affil{1}, Kamran Karimi\affil{2}, and Doug Schouten\affil{2}
}

\affiliation{1}{Department of Earth, Ocean and Atmospheric Sciences,
The University of British Columbia, Vancouver, British Columbia, Canada}
\affiliation{2}{Ideon Technologies, Vancouver, British Columbia, Canada}





\correspondingauthor{Anran Xu}{anranxu@eoas.ubc.ca}



\begin{keypoints}
\item Test time learning uses implicit bias from optimizer that can provide regularization beyond that introduced by neural network architecture.
\item A larger learning rate which can lead to two-phase learning can let loss converge to a flatter limit and model recover sharper boundaries.
\item The convergence rate and the recovered features are affected by an inductive bias from applying different positional encoding functions.
\end{keypoints}
%
%

%
%


\begin{abstract}
Neural network reparameterization methods, also called test-time learning (TTL) methods or implicit neural representation methods, have recently emerged as a promising approach for geophysical inversion. These methods provide implicit regularization effects, that can complement explicit regularization. Previous studies have focused on effective neural network architectures, but how these methods learn during an inversion has received little attention. Drawing on studies of implicit regularization in supervised learning, we show that the benefits of TTL come not only from the inductive bias of the network but also from the implicit bias of the optimizer. We find that the learning rate can be tuned to control smoothness of boundaries and compactness of target in inverted geophysical models. We compare sharpness values (curvature of the loss landscape at a limit) and show the catapult effect (loss increases at beginning of learning, before decreasing and converging). We find that a larger learning rate tends to cause the optimization to land in a flatter minimum and that flatter minima are associated with sharper boundaries of the recovered target. We argue that the effect of a large learning rate is associated with two-phase learning, which is a process that allows the optimization to escape a sharp region, which is observed and explained in supervised learning methods. We also find that positional encoding introduces an inductive bias that affects the convergence rate and the features recovered. We test our hypotheses using synthetic examples in three-dimensional muon tomography surveys, two-dimensional direct current resistivity surveys, and two-dimensional seismic tomography surveys. 
\end{abstract}

\section*{Plain Language Summary}
Neural networks reparameterization methods can be used to solve geophysical problems, such as imaging the Earth’s interior, without requiring any training data. These methods often produce more realistic subsurface models, but it is not fully understood why they work well. To investigate this, we study how both the neural network design and the optimization process influence the final results. Using numerical experiments inspired by two mining sites, we find that the way machine learning model is learning affects how sharp the loss geometry is at the end of the inversion, and the learning rate controls how smooth the recovered subsurface model is. Other practical considerations such as positional encoding are also discussed. Our results show that both model design and training strategy are important, which provide guidance for applying these methods to other geophysical problems.
%
%

%


%
%
%
%

\section{Introduction}
\label{Introduction}
Geophysical inversions are essential tools for imaging subsurface structures and play a critical role in mineral exploration, environmental monitoring, and resource management \cite{ref25}. Geophysical inversion can be framed as an optimization problem in which we seek a subsurface model whose predicted data matches the observed data. The geophysical inverse problem is ill-posed, meaning that multiple subsurface models can fit the observed data to comparable levels \cite{Parker1977}; therefore, inverse modeling focuses on designing a regularization to recover geologically plausible models \cite{tikhonov1977solutions}. Many efforts have been put into designing explicit regularization, but this remains a central difficulty in practice \cite{tikhonov1977solutions, constable1987occam, OldenburgandLi, Haber2000, Huitzil2025RamBO, Sun2015, Astic2021, ref21}. In recent years, neural network reparameterization methods, also called test-time learning (TTL) methods or implicit neural representation methods, have been shown to recover geologically plausible models with little or no explicit regularization term. 

TTL methods are machine learning methods that do not require any pre-training or training dataset. They have been applied to seismic, gravity, electrical, magnetotellurics, and to joint inversion problems \cite{10097732, LI2026106082, 10587271, Mishra2025INRGravity, Liu2023JointInversionPINN, https://doi.org/10.1029/2022JB025964, WANG2027106277}.
In the direct current resistivity (DCR) method, we found that unwanted artifacts caused by sensitivity can be reduced by applying TTL methods \cite{11053853}. Neural network frameworks have also been used to conduct Bayesian inversion in an unsupervised manner \cite{Zhang2021BayesianINN, Wu2025Variational, Romero2025Bayesian}. Uncertainty quantification methods, adapted from supervised machine learning, have also been developed for TTL methods \cite{zhu2021integratingdeepneuralnetworks, 10978066}. Many variants of ML models have also been proposed to improve geophysical inversion results. \citeA{Yang2025GaborFWI} utilized a Gabor wavelet activation. \citeA{Wu2026HighResolutionEFWI} designed a dual-channel network that combines a CNN and a Kolmogorov–Arnold network. \citeA{NiuPhysicsConstrained2025} adopted an attention block in their model design. \citeA{https://doi.org/10.1029/2025JH000621} argued that an under-parameterized network can perform as well as an over-parameterized network. \citeA{11053853} found that the Jacobian of the weights of the NN model after inversion has geometry-adaptive harmonic bases. Existing reasoning about why TTL methods work considers only the effectiveness of the ML model design. In other words, all these studies focus on the inductive bias, which is a property inherent to the ML architecture. 

Inductive bias is the tendency of a learning algorithm to have certain properties based on the model structure. For example, a convolutional neural network (CNN) has the property of translational invariance. Some architectures are designed to have a specific inductive bias. For example, PointNet has invariance under geometric transformations \cite{qi2017pointnetdeeplearningpoint}. Another way to think about inductive bias is by considering the loss-landscape, which is a geometric representation of how the loss function varies as a function of the model's weights. Changes in an ML architecture alter the loss landscape. For example, a ResNet with smaller kernel sizes has a more chaotic loss landscape around the optimum, as tested on CIFAR-10 (tested on CIFAR-10) \citeA{li2018visualizinglosslandscapeneural}. 

Implicit bias from the optimization algorithm is an equally important factor for the success of TTL methods. The choice of optimization algorithms affects where the optimization process eventually lands in the loss landscape \cite{Haber2000, goodfellow2016deep}. In other words, with the same model structure and training dataset, different optimization algorithms find different minimizers. This effect is typically called implicit bias \cite{gunasekar2020characterizingimplicitbiasterms}, and a certain optimization algorithm has an implicit bias towards a certain model. For example, gradient descent on a linear problem initialized at 0 will return a min-L2-norm interpolator \cite{gunasekar2020characterizingimplicitbiasterms}. Similar results can be found with mirror descent (minimum Bregman divergence interpolation) and least-angle regression (minimum L1 norm interpolation) \cite{gunasekar2020characterizingimplicitbiasterms, Efron_2004}.

It is well-recognized that the success of modern machine learning relies on both implicit bias and inductive bias \cite{vardi2022implicitbiasdeeplearningalgorithms, razin2022implicitregularizationhierarchicaltensor, beneventano2024neuralnetworkslearnsupport}. Both act indirectly on the optimization problem by supplying additional prior information, thus, we use implicit regularization as an umbrella term for the two. This notion may differ from the definition of implicit regularization in some previous works. For example, \citeA{rethink} refer to implicit regularization as early stopping, batch normalization, dropout, and weight decay since those techniques can improve the generalization performance, the ability of an ML model to predict unseen data accurately, implicitly. We recognize that these techniques are important for generalization. In this work, we use the term ``implicit regularization'' in contrast to ``explicit regularization'', which includes prior information directly in the loss function. We use the word ``bias'' in a broader sense, which differs from the statistical bias that measures the difference between the predicted values and the true values. Here, we use implicit bias to refer to preferences from the optimization and inductive bias to refer to preferences built into the ML model. The loss landscape depends on the structure of the model (inductive bias), but there are many different minima, and we need a proper optimizer to land in the ``right'' place in the landscape (implicit bias), so the two biases are intertwined.

Although supervised machine learning requires a dataset to train the neural network, some implicit regularization effects are independent of the properties of the training datasets. In TTL methods, we do not have a training dataset, but we use the same optimizers and similar architectures as supervised learning. As a result, it is worth investigating whether some of the implicit regularization effects observed in supervised machine learning can be used in TTL methods. To gain more insights, we first review relevant research studying implicit regularization in supervised learning methods.

In standard supervised learning methods, we have a dataset of many input-output pairs. A neural network maps the input to its corresponding output. The goal of training is to find a set of model parameters (weights and biases in the neural network) that minimize a loss function, which measures the discrepancy between the network’s predictions and the true outputs. This turns learning into an optimization problem: given a high-dimensional, often non-convex loss landscape, we seek parameter values that lead to low error \cite{goodfellow2016deep, kalita2023machine}. Modern machine learning models are typically overparameterized \cite{pmlr-v97-oymak19a}.
Thus, this optimization problem is also ill-posed, and some regularization techniques have been proposed for improving the generalizability \cite{peng2025deep}. One explicit regularization technique for achieving better generalizability is weight decay, which adds a term that measures the norm of the weights into the loss function. Although the ``low-norm'' notion is adherent to the philosophical principle of Occam’s Razor, it does not explain the generalization puzzles: there are empirical results that the model with a lower L2 norm can have higher test error \cite{rethink}. 

One fundamental conjecture regarding optimization algorithms and implicit bias is that good optimizers should guide the optimization to land at flat minima and escape from sharp minima \cite{zhu2019anisotropicnoisestochasticgradient, wen2023sharpnessminimizationalgorithmsminimize}. This conjecture states that the flat minima are stable, that is, resilient to perturbations of either the data or the parameters, and therefore enhance generalization \cite{chaudhari2017entropysgdbiasinggradientdescent}. Hence, converging to a limit at a wide valley tends to yield models that generalize better, and interestingly, most deep learning optimizers seem to discover these regions naturally \cite{chaudhari2017entropysgdbiasinggradientdescent, sagun2017eigenvalueshessiandeeplearning}. For example, \citeA{chaudhari2017entropysgdbiasinggradientdescent} found that local critical points associated with good generalization tend to have Hessians dominated by near-zero eigenvalues, indicating flat curvature in most directions, with only a few directions of substantial positive or negative curvature. Many other works also study the relation between the sharpness of the limit and the generalization \cite{zhu2019anisotropicnoisestochasticgradient, keskar2017largebatchtrainingdeeplearning, wang2023goodregularitycreateslarge, keskar2017largebatchtrainingdeeplearning}.
This conjecture is controversial since counterexamples exist in which a model generalizes well from a sharp minimum \cite{wen2023sharpnessminimizationalgorithmsminimize}. We take from this literature the observation that the sharpness of the limit, that is, the curvature of the loss landscape where the optimization ends, is an informative property of an optimization. We do not take a position on whether flat minima generalize better, because our argument does not depend on it: we relate sharpness to properties of the subsurface model recovered by TTL methods. 

Partly motivated by stability theory, where the stability of a minimum can be determined by the relation between the magnitude of the learning rate and the sharpness of the minimum, \citeA{wang2023goodregularitycreateslarge} explored the influence of the magnitude of the learning rate on the behaviors of the training process in simplified machine learning settings. They found that in certain cases, a large learning rate may cause the catapult phenomenon where the loss increases at the beginning of learning before decreasing and converging to a flatter limit. It can also cause the balancing phenomenon in the norm of the weights, and the edge-of-stability phenomenon in the sharpness. A large learning rate alone does not guarantee the emergence of these phenomena; they showed that the latter two phenomena are more likely to appear when the objective functions have better regularity. The work of \citeA{wang2023goodregularitycreateslarge} give us useful tools for examining the effects of a large learning rate on TTL methods in geophysics. Specifically, we will examine implications for the learning dynamics and the models recovered in a TTL inversion. 

In addition to examining the implicit bias from the optimizer, we also explore the inductive bias from positional encoding. In work applying neural fields to 3D rendering in computer graphics, \citeA{tancik2020fourierfeaturesletnetworks} provide an explanation of the benefits of adding positional encoding to coordinate-based neural networks utilizing the Neural Tangent Kernel (NTK) theory. Classical NTK theory provides a theoretical framework for understanding the training dynamics. While it assumes an infinite-width neural network, the connection it makes between neural networks and kernel methods has been shown to be useful in analyzing training behavior \cite{huang2020deepresidualnetworksgeneralize, tancik2020fourierfeaturesletnetworks}. NTK theory enables us to study the training dynamics of a deep neural network by kernel regression, with the Gram matrix defined by the inner products of the network's parameter gradients with respect to the input samples \cite{NEURIPS2018_5a4be1fa}. 

Using tools from the NTK theory, we can analyze the effects of applying positional encoding. Positional encoding maps low-dimensional coordinates to a high-dimensional representation with sinusoidal functions. In doing so, it turns the similarity measurements used to construct the kernel from rotation-invariant (inner-product based) to translation-invariant (Euclidean-distance based) in the space of low-dimensional coordinates. This transformation in the input space allows coordinate-based neural networks to overcome spectral bias \cite{tancik2020fourierfeaturesletnetworks}. This work provides motivation for our study on the effects of positional encoding on TTL optimization in geophysical inversion.  

This paper has three main contributions. First, we illustrate the effect of different learning rates on the features of the targets in the inverted model. Second, we provide an explanation for this learning rate effect, based on the sharpness of the limit and the catapult phenomenon described in supervised learning, and support it with case studies from different survey methods. Third, we empirically investigate the effects of positional encoding on the convergence rates and the complexity of the inverted models. These results provide practical guidance: the learning rate can be considered as a tunable regularization choice, and the positional encoding should be selected based on the scale of the structures and the type of survey.

This paper is organized as follows. In Section \ref{Methodology}, we review geophysical inversion and TTL methods. Because the subsurface is complex and survey geometries can vary, both conventional and TTL methods have many variants. In Section \ref{Methodology}, we present only their general forms as background for our study.
In Section \ref{Test Results}, we provide two synthetic case studies motivated by two different mining sites. The comparison of results from the conventional and TTL methods show that the TTL method can can improve the recovery of subsurface models. The effects of the learning rate scheme and the positional encoding motivate us to study the mechanisms behind the good performance of TTL methods. In Section \ref{Behind the Good Performance of the TTL method}, we provide empirical studies on the implicit bias from the optimizer and the inductive bias from the ML model's structure in the numerical experiments. We then provide potential theoretical explanations, motivated by recent developments in learning theory, and support our arguments with evidence from case studies with different survey methods. In Section \ref{Discussion}, we further discuss other factors that affect the inversion results and the potential future work on the theoretical exploration. Finally, we conclude our study in Section \ref{Conclusion}.

\section{Methodology}
\label{Methodology}
In this section, we review the general frameworks of both conventional methods and TTL methods in geophysical inversion. We introduce the notations used throughout this paper and present the loss/objective functions for each optimization problem. 

The goal of a geophysical inversion is to find a subsurface model that can both fit the field measurements $d^{obs} \in R^N$ to a desirable degree and be geologically reasonable. Given a discretized subsurface model $\mathbf{m} \in R^M$, the corresponding predicted measurements can be calculated by applying the forward modeling operator $F(\mathbf{m}): R^M \to R^N$ to the input $\mathbf{m} \in R^M$. Since different survey methods are governed by different partial differential equations, the forward modeling operators are problem-dependent \cite{COCKETT2015142, Tromp2005, doi:https://doi.org/10.1002/9781119722748.ch16}. To measure the difference between the predicted measurements and the field measurements, we define the data misfit term, $\phi_d$.
\begin{eqnarray}
\label{data_misfit}
  \phi_d = \frac{1}{2}||W_d(F(\mathbf{m}) - d^{obs})||^2.
\end{eqnarray}
In our work, we use the L2 norm for the data misfit term, where $W_d$ is a constant uncertainty matrix defined in \citeA{ref47}. In the conventional method, explicit regularization terms are typically applied to the objective function to ensure the inverted subsurface model is geologically reasonable \cite{tikhonov1977solutions}. 

The inverse problem is non-unique and without using explicit regularization, such as Tikhonov regularization, optimizing over the original mesh space often finds solutions with unwanted artifacts. Common explicit regularization terms include a smallness term, a smoothness term, and, for some problems, these terms incorporate sensitivity weighting or depth weighting \cite{ref21}. The conventional Tikhonov-style inversion can be expressed as:
\begin{eqnarray*}
\label{convention_objective_1}
  \min_{\mathbf{m}} \phi_d(\mathbf{m}) + \beta \phi_m(\mathbf{m}),
\end{eqnarray*}
where
\begin{eqnarray}
\label{convention_objective}
\phi_m(\mathbf{m}) =\alpha_s ||(\mathbf{m}-m_{ref})||^{p_s}+\alpha_x \left|| D_x \mathbf{m}\right||^{p_x}+\alpha_y \left|| D_y \mathbf{m}\right||^{p_y}+\alpha_z \left|| D_z \mathbf{m}\right||^{p_z}.
 \end{eqnarray}
Scalar parameters $\alpha_{s,x,y,z}$ are constant and control the influence of each explicit regularization term. The exponents $p_{s,x,y,z}$ specify the norm used for each term. $D_{x,y,z}$ are the first-order differential operators. $m_{ref}$ is the reference model.

Common TTL methods include Multilayer perceptron (MLP) based methods \cite{10097732, 11053853, Yang2025GaborFWI, Mishra2025INRGravity}, deep-image-prior/CNN-based methods \cite{zhu2021integratingdeepneuralnetworks, 10587271, https://doi.org/10.1029/2025JH000621}, and Bayesian-based methods \cite{Romero2025Bayesian, Liu2023JointInversionPINN}. Although the machine learning models adopted by these methods may differ substantially, the key idea of the TTL methods is to switch the optimization space from the model parameters on the mesh to the weights of a neural network. Unlike supervised learning, TTL leverages the implicit regularization of ML architectures and optimizers without requiring training data. In other words, the subsurface model $\mathbf{m}$ can be represented by the weights $\mathbf{w} \in R^K$ through a machine learning model $\mathbf{m} = f(z,\mathbf{w})$, where $z$ is the input of the machine learning model. We consider a constant $z$ in our work; in this case, the TTL methods without explicit regularization can be expressed as:
\begin{eqnarray}
\label{NN_objective_no_smallness}
  \min_{\mathbf{w}} \phi_d\big(f(z,\mathbf{w})\big).
\end{eqnarray}
In our experiments, we randomly initialize the weights of the model $f$. This is different from the conventional methods, where a reference model is pre-determined by the geological information from the site and is used as the initial model. We find that incorporating the information of a reference model into the inversion, by adding an explicit regularization term to the above equation, can be useful in some cases. In that case, the TTL optimization can be expressed as:
\begin{eqnarray}
\label{NN_objective}
  \min_{\mathbf{w}} (1-\beta)\phi_d\big(f(z,\mathbf{w})\big) + \beta||f(z,\mathbf{w})-m_{ref}||^1.
\end{eqnarray}
Although the objective function for both the conventional methods (Equation \ref{convention_objective}) and the TTL methods (Equation \ref{NN_objective}) contain the trade-off parameter $\beta$, the decay functions for calculating $\beta$ at each iteration of the inversion are different. Moreover, since we choose to add $(1-\beta)$ in front of the data misfit term as suggested by \citeA{10587271}, the $\beta$ value is always in (0, 1) in Equation \ref{NN_objective}.  

\section{Motivating Examples and Results Comparison}
\label{Test Results}
In this section, we present results based on two syntethic examples motivated by applications in mineral exploration.
By comparing the results from the TTL method and the conventional methods, we show the benefits of the TTL methods. The two case studies also reveal the effects of learning rate and of positional encoding on the recovered subsurface model. More analysis of these effects will be presented in Section \ref{Behind the Good Performance of the TTL method}. The 3D muon tomography modelling operator was provided by Ideon Technologies and is proprietary; this is used with the SimPEG workflow \cite{COCKETT2015142}. Muon tomography is a geophysical method that uses cosmic-ray muons to penetrate and map the subsurface density. It recovers the subsurface density model by analyzing the trajectories and attenuation of cosmic-ray muons that pass through the survey area \cite{NAGAMINE1995585, TANAKA2007104, doi:https://doi.org/10.1002/9781119722748.ch16, https://doi.org/10.1029/2010JB007677}. 


The experimental settings, which are the same for both cases, are as follows. Both use a tensor mesh with $20 m \times 20 m \times 20 m$ cubic cells. The conventional inversions use $L_2$ norms for all regularization terms ($p_{s,x,y,z}$ $ = $ 2.0) and the beta cooling schedule described in Cockett et al. (2015), with a cooling factor of 1.5 and a cooling rate of 2. $W_d$ is a diagonal weighting matrix with diagonal elements given by the inverse square roots of the measurement counts predicted by a uniform-background reference model. We do not add any noise to the predicted measurements. Details for the TTL inversions are discussed in each section. The aim of this section is to demonstrate how the implicit regularization effects of TTL can improve inversion results. We will present results that include positional encoding and employ different learning rate strategies in order to obtain a good model. Here, we will simply state the choices made, and the reasoning behind these choices will be discussed further in sections \ref{Effect of large learning rate on the training dynamics} and \ref{Positional encoding}.

\subsection{Example 1: Block Cave}
\label{Block Cave}

Block caving is a large-scale underground mass mining method in which an ore body is undercut so that it fragments through stress redistribution and collapses under its own weight and in a controlled way. The caved zone has three parts: the cave back (the roof of the cavity), an air gap beneath it, and a fragmented muck pile from which ore is drawn. How these parts evolve, and the air gap in particular, affects both production efficiency and safety. A sudden collapse of the cave back into a large air gap can displace air rapidly through the underground workings and cause a hazardous air blast, so tracking cave propagation and monitoring the growth of an air gap requires high-resolution imaging over time. The block cave model is a single time-step from a synthetic 60-month geotechnical cave propagation sequence provided by Ideon Technologies. At this stage it consists of a central muck pile with a significant air gap at the top of the cave. 

\begin{figure}
\centering
\noindent\includegraphics[width=0.78\textwidth]{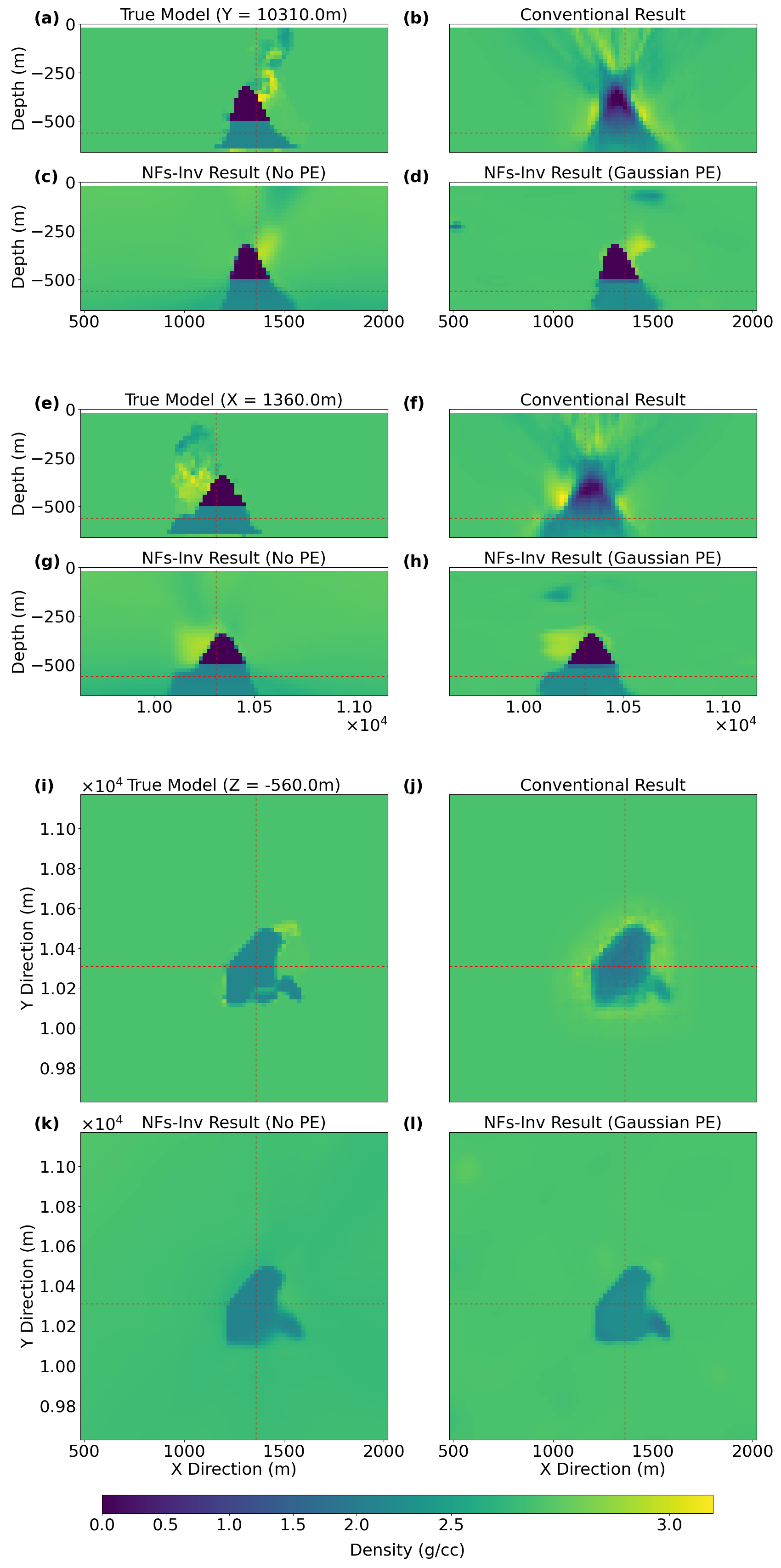}
\caption{The true model and inverted models for the Block Cave example. (a, e, i): The true density model; (b, f, j): The inversion result from the conventional method; (c, g, k): The inversion result from NFs-Inv without the positional encoding; (d, h, l): The inversion result from NFs-Inv with the Gaussian positional encoding ($\sigma$ = 2.0)}
\label{Block_inversion}
\end{figure}

The model we use, shown in Figure \ref{Block_inversion} (a, e, i), consists of a central muck pile with an air gap at the top of the cave. Above the cave, there is a region of heterogeneous density. In this study, the density of the muck pile is assumed to be uniform except on the boundary between the main body (muck pile) and the background cave (cave back). A study on a heterogeneous muck pile model will be a future research direction. The aim of the survey is to dynamically image the cave back surface, image the air gap and muck pile, and identify the heterogeneous in-situ geology outside the cave. The sensors are usually positioned in the extraction, ventilation, or service mine workings below the undercut level. In this case, the survey consists of 50 sensors below the cave in a grid pattern at the same depth. The numbers of radiograph bins on both x and y direction are 15, so the number of measurements is 11250 ($15 \times 15 \times 50$). In practice, field exposure times are typically 14 to 30 days, so that the cave can be imaged as it evolves. In this study, we invert a single time-step of the cave model and set the exposure time to 30 days. The synthetic heterogeneous background density is generated based on the assumption of in-situ geology containing the ore body in the host rock prior to block cave initiation.

All numerical experiments for this example are performed on a tensor mesh with 373248 active cells, with the number of cells in dimensions (x, y, z) as (108, 108, 33). The reference model for the conventional inversion is uniform with a density value of 2.7 $g/cc$. We do not need a reference model for the TTL method. 

For the conventional inversion, $\alpha_{s,x,y,z}$ are 1 $\times 10^{-3}$, 1.0, 1.0, and 2.0, respectively. The conventional inversion result is presented in Figure \ref{Block_inversion} (b, f, j). The conventional inversion recovers the main density contrasts, but the boundaries of the cave and air gap are blurred. Ray-path artefacts above the cave, far from the sensors, obscure the heterogeneous density structure there. 

For the neural network representation method, we present the results from an MLP-based method, NFs-Inv \cite{11053853}. The input $z$ is the spatial coordinates described in \citeA{11053853}, and all three dimensions are normalized to the range [-1, 1]. The function $f$ is an MLP. We present results that use no positional encoding (no PE) and a Gaussian positional encoding (Gaussian PE). Introducing a positional encoding function changes the dimensionality of the input space, so the input dimensionality of the first layer of the MLP changes accordingly. In this work, we adopt the same equations and notation for the basic positional encoding (basic PE), linear positional encoding (linear PE) and Gaussian positional encoding (Gaussian PE) described in \ref{Positional encoding notation}. For both results, we use a 10-layer MLP; the architecture is described in \ref{Machine Learning Model Architecture}. 

The NFs-Inv results with and without positional encoding are presented in Figure \ref{Block_inversion}. The only difference between the two MLPs is the input dimensionality. We do not need to add any explicit regularization for this example. We choose Adam as the optimizer \cite{kingma2017adammethodstochasticoptimization}. For the case without positional encoding, we run 8200 epochs with learning rate of Adam set to 0.0006. For the case with Gaussian positional encoding ($\sigma$ = 2), we run 1300 epochs with learning rate of Adam set to 0.001. The inversions converge to a similar misfit. The NFs-Inv result without positional encoding (Figure \ref{Block_inversion} (c, g, k)) recovers a more compact reconstruction of the main target, with a sharp boundary that more closely matches the true model than the conventional result. The high-density anomalies on the top of the air gap and the low-density anomalies near the surface are better recovered than in the conventional result, though the predicted structures are blurred and less extensive than those in the true model. The NFs-Inv result with Gaussian positional encoding (Figure \ref{Block_inversion} (d, h, l)) further improves the recovery of these anomalies in the heterogeneous background by predicting the density values that better match the true model. Adding Gaussian positional encoding without adding a smallness term may introduce small spurious artifacts in the background, as shown in the slice in Figure \ref{Block_inversion}(d). We will further discuss the implications of positional encoding in Section \ref{Positional encoding}. To quantitatively measure the performance of the inversions, we show the mean squared error (MSE) and mean absolute error (MAE) between a recovered subsurface model and the true subsurface model in Table \ref{Table Block Figure 3 comparison}. MSE weights large localized errors more heavily, while MAE is more influenced by small errors spread over many cells, so the two provide different metrics. The inversion result from the NFs-Inv with Gaussian positional encoding has the lowest MSE and MAE. 

\begin{table}
\caption{Inversion Performance on the Block Cave Example for Conventional Method and TTL Methods}
\label{Table Block Figure 3 comparison}
\centering
\begin{tabular}{l c c c c c}
\hline
  & \shortstack{Input \\ dimensionality} & Model size & Data misfit & MSE $\downarrow$ & MAE $\downarrow$ \\
\hline
   Conventional  &  N/A & 373248 & 49 & 0.0029 & 0.0096 \\
   No PE  & 3 & 403713 & 22 & 0.0022 & 0.0360 \\
   Gaussian PE  & 256 & 501761 & 13 & \textbf{0.0009} & \textbf{0.0055} \\
\hline
\end{tabular}
\end{table}
\subsection{Example 2: Creighton Mine}
\label{Creighton Mine}
Mining at Creighton began with open-pit operations in 1901 and transitioned to underground extraction in 1906. There is active underground mining and expansion plans could extend the life of the mine. Creighton Mine produces nickel, copper, and platinum-group elements (PGE). It is located approximately 15 km west of Sudbury, Ontario. Its depth reaches 2.4 km, which makes it the deepest nickel mine in Canada \cite{ideonTechnologies2026Creighton}. The old open-pit mine has been partially infilled with rubble, and there are void areas associated with the historic mine operations. The objectives are to map remnant massive sulphide mineralization and to identify low density areas associated with historic mining operations which could present geotechnical risks \cite{ideonTechnologies2026Creighton}. 
In this section, we use a synthetic model that has been built from geological information and geophysical inversions at the Creighton Mine.  

\begin{figure}
\centering
\noindent\includegraphics[width=0.8\textwidth]{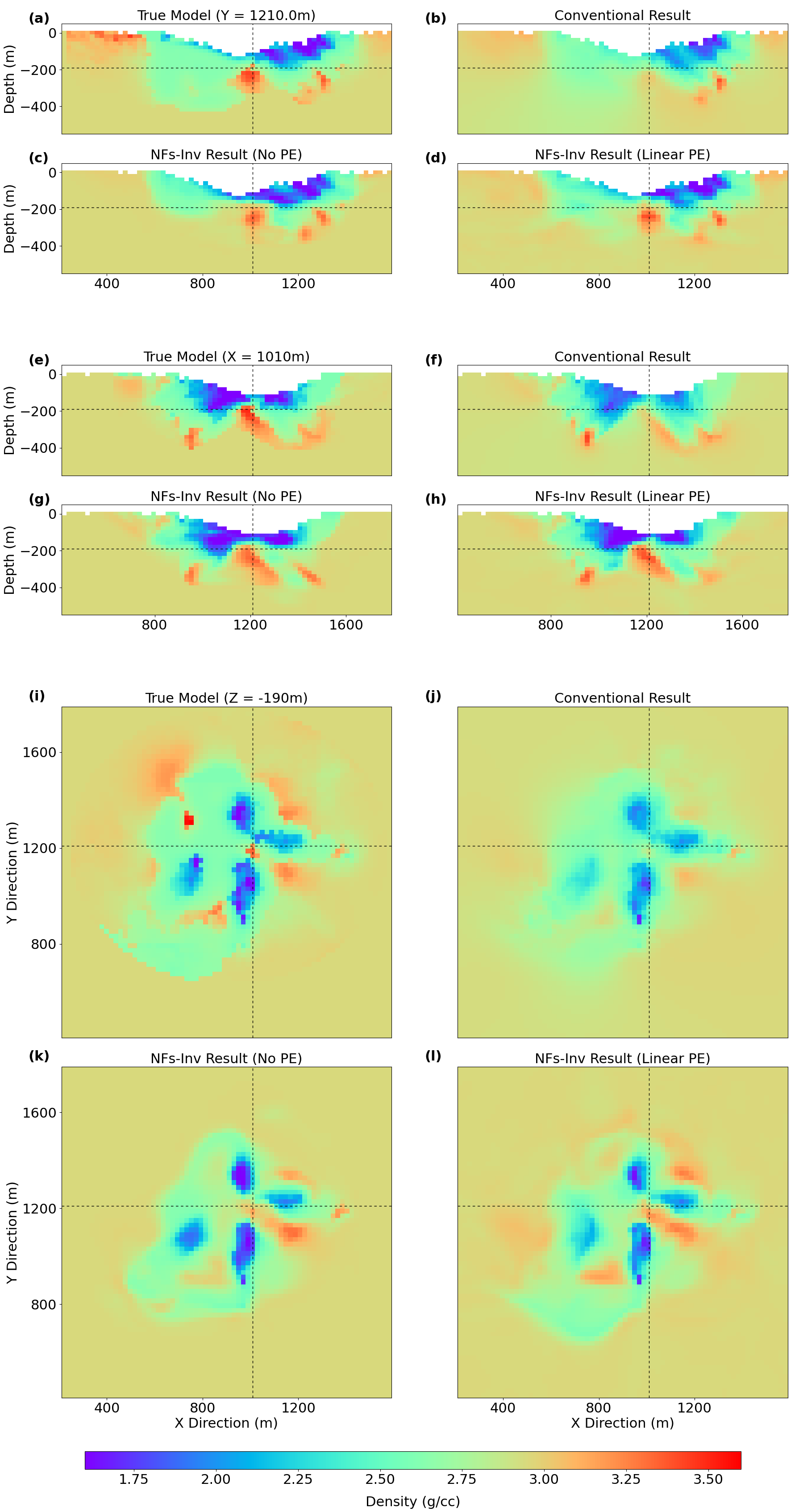}
\caption{The true model and inverted models for the Creighton Mine example. (a, e, i): The true density model; (b, f, j): The inversion result from the conventional method; (c, g, k): The inversion result from NFs-Inv without the positional encoding (no PE); (d, h, l): The inversion result from NFs-Inv with the linear positional encoding (L = 4)}
\label{Creighton_inversion}
\end{figure}

The synthetic model that we work with is shown in Figure \ref{Creighton_inversion} (a, e, i). The host rock density ranges from 2.65 to 2.95 g/cc. The background density is uniform with a density of 2.95 g/cc. The main anomalous feature of the synthetic model is the centrally located low-density region. It extends from about 200 m depth to about 450 m depth, narrowing and becoming more fragmented downward, with several localized low-density regions. The low-density region near x = 600, extending to 400 m depth is associated with the old mine. High-density zones are distributed asymmetrically around the low-density region, appearing as patchy features. The aim of the survey is to identify high density regions which may be ore-bearing. For the Creighton Mine example, four sensor arrays are arranged along the drill holes around the open pit at the Creighton site. Each sensor array contains four nearly evenly spaced detectors. The depths of the detectors range from 200 to 645 meters. The distribution of the detectors is very sparse \cite{ideonTechnologies2026Creighton}. In the synthetic study, we set the exposure time, which is the period of collecting data, to be 180 days. The numbers of radiograph bins on both x and y direction are 60, so the total number of measurements is 57600 ($60 \times 60 \times 16$). 

For all the inversions for the Creighton Mine, the mesh has 275,924 active cells, with (100, 100, 30) cells in the (x, y, z) directions. The reference model is set to be uniform with a density value of 2.95 g/cc. The topography of this example is not flat, as shown in Figure \ref{Creighton_inversion} (a, e, i).

For the conventional inversion, we apply Tikhonov regularization described in Section \ref{convention_objective}. $\alpha_{s,x,y,z}$ are 1 $\times 10^{-6}$, 1.0, 1.0, and 1.0, respectively. The inversion result is presented in Figure \ref{Creighton_inversion} (b, f, j). The inversion result captures the general position and overall shape of the central low-density region. In contrast, the conventional inversion result recovers a diffuse boundary between the low density region and the host. Moreover, the recovered low-density structures are concentrated along the ray path near the sensors.
Additionally, the true model shows distinct, irregular high-density bodies surrounding the low-density region. These high-density bodies are recovered with reduced contrast in the conventional inversion. 

We adopt NFs-Inv as the TTL method for this case \cite{11053853}.
We choose the objective function with a smallness term described in Equation \ref{NN_objective}. The details of the model architecture can be found in \ref{Machine Learning Model Architecture}. We use the same decay function for $\beta$, as described in \citeA{10587271}, with $\tau = 8 \times 10^3$ for the case without positional encoding, and $\tau = 4 \times 10^3$ for the case with linear positional encoding. This difference in $\tau$ is a direct consequence of the effects of positional encoding on the convergence rate of the optimization.

In this example, we find that a customized learning rate scheme is more effective in enabling the inversion to converge to a sufficiently low loss. The value for the learning rate $R$ for Adam at the $i$th iteration follows this scheme:
\begin{eqnarray*}
R(i) = \alpha \times 0.5 \times \Bigg(1+\sin\Big((\pi \times \frac{i}{\gamma})+\frac{\pi}{2}\Big)\Bigg) + \epsilon,
\end{eqnarray*}
where
\begin{eqnarray}
\label{cos_lr}
\alpha = 0.001, \textrm{ }\epsilon = 0.0001, \textrm{ and } \gamma = 30000.
\end{eqnarray}
The initial learning rate $\alpha$ is 0.001. The rest of the parameters deployed for the Adam algorithm remain the same over the whole learning process: $\beta_1 = 0.9$ and $\beta_2 = 0.999$. The lower bound $\epsilon$ of the learning scheme is set to 0.0001. Although this learning rate scheme is similar to a cyclical learning rate as described in \citeA{loshchilov2017sgdrstochasticgradientdescent}, it differs from the warm restart learning schedule. Since we set $\gamma$ to be 30000, the learning rate monotonically decreases throughout the inversion rather than following a cyclical schedule. We run 30000 iterations for all the cases without the Gaussian positional encoding, and we set $\gamma$ to be 30000 so that the learning rate will be monotonically decreasing throughout the inversion. To avoid potential ambiguity in discussing the effects of the positional encoding, all the numerical experiments on the Creighton Mine examples presented in this section and Section \ref{Positional encoding} adopt this learning rate schedule scheme with the same parameter values. 

The inversion results for NFs-Inv without the positional encoding and the linear positional encoding (L = 4) are shown in Figure \ref{Creighton_inversion}. The inversion result for NFs-Inv without positional encoding are shown in Figure \ref{Creighton_inversion} (c, g, k), we observe that NFs-Inv can recover the low-density region and its lateral structures. The overall features are broadly consistent with the true density model, although the anomaly appears slightly smoother. The surrounding high-density regions are better recovered compared to the conventional method. The inversion result for NFs-Inv with linear positional encoding (L = 4) are shown in Figure \ref{Creighton_inversion} (d, h, l). The low-density region has sharper boundaries and a more coherent geometry that better matches the shape in the true model. The surrounding high-density features are more distinctly recovered. It also reduces the over-smoothed structures seen in the case without positional encoding (see the results comparison of the slice X = 1010 m). However, with linear positional encoding, small perturbations appear in the background where sensitivity is low (see the results comparison of the slice Z = -190 m). The inversions with NFs-Inv do not have the ray-path artifacts observed in the conventional method. From Table \ref{Creighton Figure 1 comparison}, we find that the lowest mean squared error (MSE) and mean absolute error (MAE) between a recovered model and the true model are those from the inversion with linear positional encoding and the no positional encoding cases, respectively. 

These results and metrics further support our statement that using TTL methods can improve the inversion results. Note that reparameterizing the mesh space with an ML model will change the dimensionality of the search space. The dimensionality of the original search space (i.e., number of active cells in the mesh space) is 275924. The NFs-Inv without positional encoding will overparameterize the problem, but NFs-Inv with linear positional encoding will underparameterize the problem. In the underparameterized case, the inversion results can match the ground truth to a satisfactory degree, which agrees with the argument stated in \citeA{https://doi.org/10.1029/2025JH000621} for full-waveform inversion.

\begin{table}
\caption{Inversion Performance for the Creighton Model by Conventional Method and TTL Methods}
\label{Creighton Figure 1 comparison}
\centering
\begin{tabular}{l c c c c c}
\hline
  & \shortstack{Input \\ dimensionality} & Model size & Data misfit & MSE $\downarrow$ & MAE $\downarrow$\\
\hline
   Conventional  &  N/A & 275924  & 48 & 0.0028 & 0.0297 \\
   No PE  & 3 & 535297 & 168 & 0.0028 & \textbf{0.016} \\
   Linear PE & 24 & 274817 & 89 & \textbf{0.0025} &0.0176 \\
\hline
\end{tabular}
\end{table}


In this section, we presented the inversion results in two different synthetic cases with different settings for the TTL methods. We observed that the learning rate of the optimizer and the positional encoding added to the ML architecture can affect the inversion results. These observations motivate us to further investigate the implicit bias from the optimizer and the inductive bias from the ML architecture, which we will discuss in the next section. An analysis on the sensitivity to the random initialization of the neural-network weights can be found in the supporting document.

\section{Sources of Implicit Regularization in TTL Inversions}
\label{Behind the Good Performance of the TTL method}
The previous section illustrated that TTL methods can recover structures in an inversion with little, or no explicit regularization. In this section, we work toward understanding the sources of this good performance. We examine two factors that affect the subsurface model recovered by a TTL inversion: the implicit bias of the optimizer, which depends on the learning rate, and the inductive bias of the positional encoding. We will show empirical evidence to illustrate these effects. We then state our hypotheses and conduct numerical analyses to test them on 3D muon tomography, 2D DCR and seismic tomography methods.

\subsection{Effect of a Large Learning Rate}
\label{Effect of large learning rate on the training dynamics}
In this section, we first present inversion results with different learning rates to show the effects of the implicit bias on the smoothness of the boundaries of the inverted model. In a non-convex problem, multiple local minima with different associated sharpness (the curvature of the loss landscape at the limit) exist in the loss landscape. The implicit bias from the optimizer can affect which minimum the optimization eventually lands in. We find a relation between the sharpness of the limit and the inverted model. The experiments demonstrate behavior consistent with the catapult mechanism. We choose Adam as the optimizer for all the inversions presented in this section \cite{kingma2017adammethodstochasticoptimization}.

\subsubsection{Effect of the Learning Rate on the Recovered Model}
\label{Implications of the large learning rate to the smoothness of the inverted model}

We present the empirical studies with a homogeneous background (i.e., uniform host rock properties) to better illustrate the effects of the learning rate on the recovered model. To avoid potential ambiguity, no explicit regularization has been applied to the objective function for any inversion presented in this subsection.

\begin{figure}
\centering
\noindent\includegraphics[width=\textwidth]{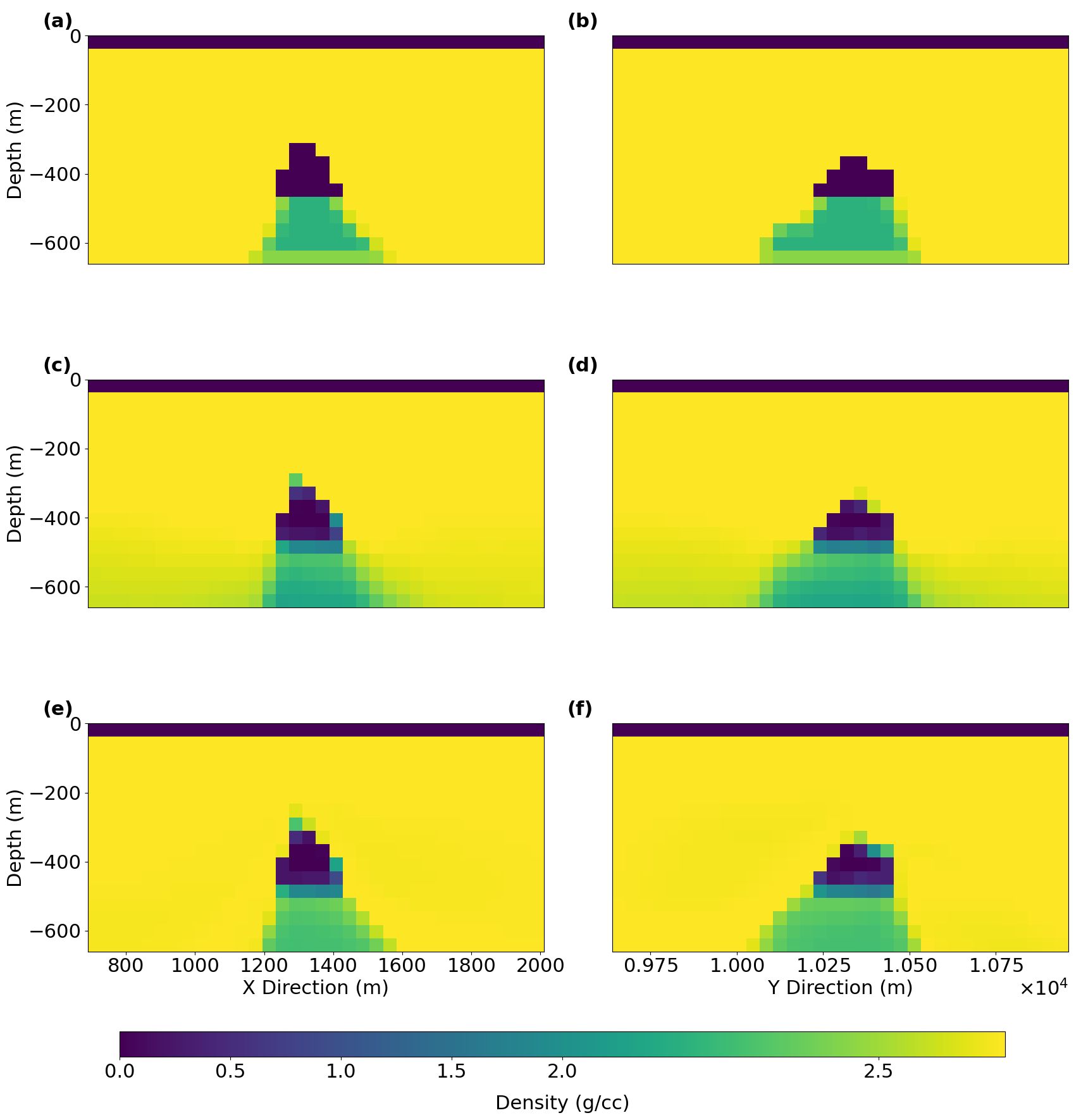}
\caption{The 3D muon tomography inversion results using NFs-Inv without any explicit regularization. (a, b): The 2D slices of the true simplified Block Cave model at (Y = 10300.0 m and X = 1350.0 m); (c, d): The 2D slices of the NFs-Inv inversion result from a learning rate of 0.0001; (e, f): The 2D slices of the NFs-Inv inversion result from a learning rate of 0.003. The experimental settings, such as neural network architecture and initialization, for generating (c, d) and (e, f) are identical except for the learning rate.}
\label{muon_lr_curve}
\end{figure}

The first example is on 3D muon tomography inversion with the same survey configuration as in Section \ref{Block Cave}. We simplify the problem and use a coarser mesh. The total number of active cells is 49572, with cell size $40 m \times 40 m \times 40 m$ (the dimension size (z, y, x) = (17, 54, 54)). The true subsurface model is shown in Figure \ref{muon_lr_curve} (a, b). The inversion results with learning rates 0.0001 and 0.003 are shown in Figure \ref{muon_lr_curve} (c, d) and (e, f), respectively. The inversion converges more quickly with a larger learning rate, so we use a different number of iterations so that they fit the data to approximately the same level. We run 9500 and 1400 iterations for the cases with learning rates 0.0001 and 0.003, respectively, so that both optimization processes fit the data to the same degree (indicated by the data misfit values shown in Table \ref{sharp values}). 
The input matrix, initial weights, and neural network architecture are the same in both inversions (see \ref{Machine Learning Model Architecture}). Both inversion results can recover the general location and shape of the central cave zone. The inverted model from a smaller learning rate is smoother between the cave region and the background, with blurred boundaries and reduced density contrast. The inverted model from a larger learning rate is more compact, with a sharper and more clearly defined low-density core that better matches the geometry of the true model. This observation can be quantified by the total variation values of the two inverted models. From Table \ref{sharp values}, we can see that the inverted model from a larger learning rate has a smaller total variation value. Total variation sums the magnitude of the model gradient, so an inverted model with a compact target and sharp boundaries has a lower value than one in which the target is smeared across a wider region.

\begin{figure}
\centering
\noindent\includegraphics[width=\textwidth]{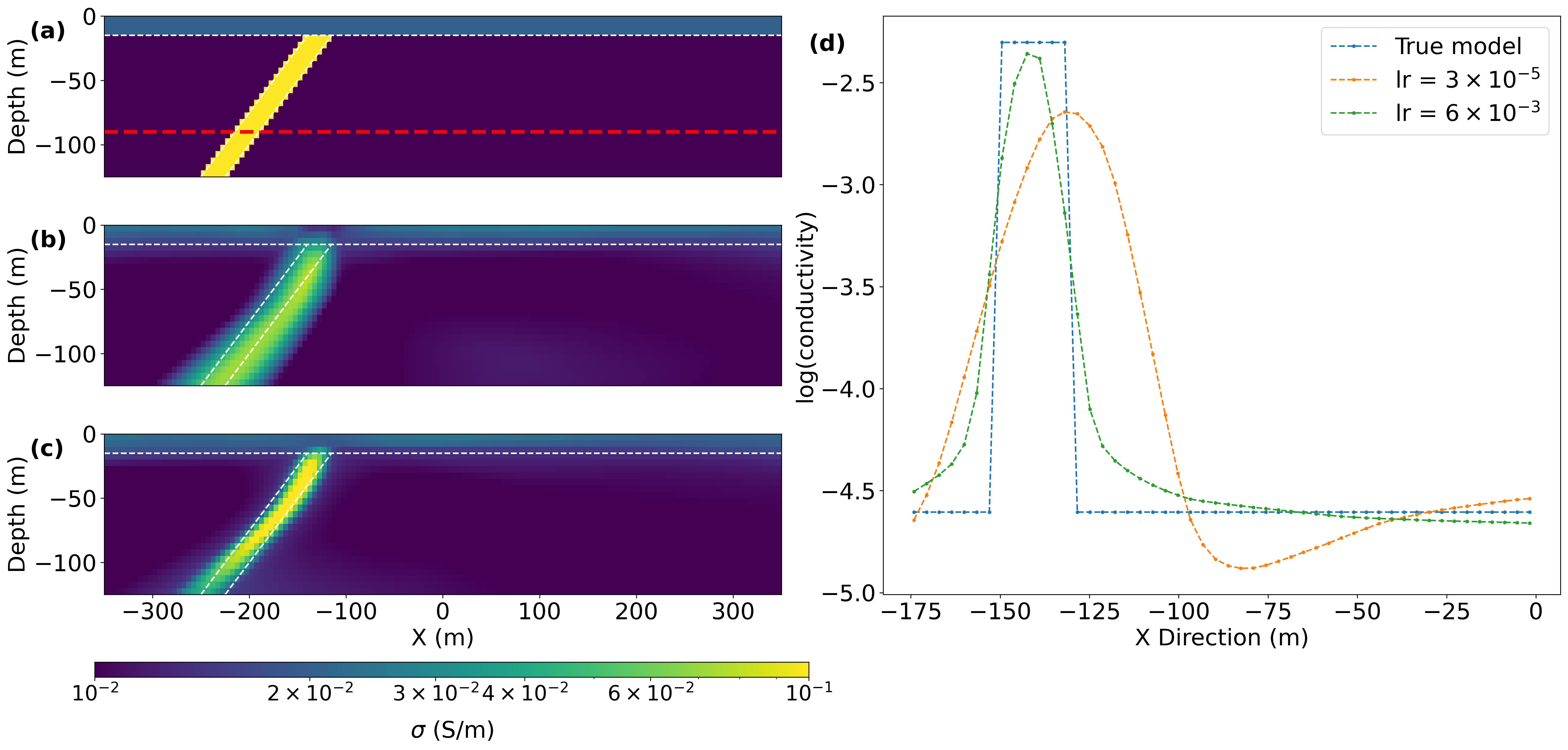}
\caption{2D DCR inversion results using NFs-Inv without any explicit regularization. (a): The true model; (b): The NFs-Inv inversion result with learning rate 0.00003; (c): The NFs-Inv inversion result with learning rate 0.006; (d): The 1D curve of the NFs-Inv inversion results along the red line shown in (a). }
\label{DCR_lr_curve}
\end{figure}

The same effect can be observed in other geophysical methods as well. Here, we present an example from 2D direct current resistivity (DCR) inversion with a dipole-dipole survey. The neural network architecture, survey geometry, and input matrix are the same as in the work of \citeA{11053853}. The number of measurements is 348. The noise is Gaussian and depends on the magnitude of the voltage measurements in the DCR survey. We add $5\%$ Gaussian noises to the data. The true subsurface model is shown in Figure \ref{DCR_lr_curve} (a). The true model has a dike structure in a two-layer earth. The inversion results with learning rates 0.00003 and 0.006 are shown in Figure \ref{DCR_lr_curve} (b) and (c), respectively. We run 2000 and 400 iterations for the cases with learning rates 0.00003 and 0.006, respectively, to achieve a comparable fit to the data (Table \ref{sharp values}). 
In both inversion results, we can identify the location of the shallow conductive layer and the main dipping structure, but they differ markedly in how well they reconstruct the boundaries of the dipping structure. The inverted model from a smaller learning rate recovers a more diffuse dipping structure. The inverted model from a larger learning rate recovers a more compact dike that aligns with the true geometry, though it is broadened and more spread out at depth, where we lose sensitivity. Similar to the 3D muon tomography example, the inverted model from a larger learning rate has a smaller total variation value in this 2D DCR example (see Table \ref{sharp values}). Note that in the DCR example, the total variation is evaluated in the log-conductivity space. Figure \ref{DCR_lr_curve} (d) shows the conductivity values along the red line in Figure \ref{DCR_lr_curve} (a). From Figure \ref{DCR_lr_curve} (d), we conclude that the inversion result from the larger learning rate has a more defined boundary between the background and the dike structure. In contrast, the inversion results of the small learning rate have a smoother transition between the background region and the dike structure; therefore, it predicts a reduced conductivity contrast compared to the true model.

To understand why the learning rate changes how well-defined or diffuse the target boundaries are, we will examine how the learning rate affects the training dynamics. In supervised learning, there is emperical evidence that shows the learning rate impacts the ``generalizability'' of a model, that is how well a model performs on unseen data. In the next section, we will adapt ideas from supervised learning, in particular examining the sharpness of the loss landscape at the solution (the ``limit''), to look for a similar relationship in the inversion setting. 

\subsubsection{Sharpness of the Limit}
A standard way to understand the properties of a specific optimization is to study the curvature of the loss function at the point where the optimization lands. In addition to the studies reviewed in Section \ref{Introduction}, several works have studied the sharpness of minima and found similar properties across many different tasks \cite{cohen2022gradientdescentneuralnetworks, wang2023goodregularitycreateslarge, keskar2017largebatchtrainingdeeplearning, dinh2017sharpminimageneralizedeep, neyshabur2017exploringgeneralizationdeeplearning, chaudhari2017entropysgdbiasinggradientdescent, dziugaite2017computingnonvacuousgeneralizationbounds}. Many works argue the belief that ``flat minima imply good generalizability'', while some results show that the contrary also exists \cite{wen2023sharpnessminimizationalgorithmsminimize}. We are not interested in making any argument on this conjecture, but only state that these studies inspire the idea that the sharpness of a minimum may have implications for the results of the optimization.

In Section \ref{Introduction}, we introduced the work of \citeA{wang2023goodregularitycreateslarge}. They found that gradient-based methods tend to converge to a flat region with a large learning rate in some scenarios, even if it is initialized near a sharp minimum. The criterion for defining a large learning rate is based on a simplified setting, so it cannot be directly used to guide the training in real applications. However, similar training dynamics may occur in real scenarios. We find their explanation of the catapult phenomenon useful in our study. 

Similar to \citeA{wang2023goodregularitycreateslarge}, we define the sharpness as the maximum eigenvalue of the Hessian $H$ (the matrix of second-order partial derivatives of the objective function $L$ with respect to the trainable weights of the NN) at the limit $w^*$:
\begin{eqnarray}
\label{sharpness}
  S(w^*) = max\big(\textrm{eigenvalue of } H(w^*)\big), \textrm{ where } H(w^*) = \nabla_w^2 \textit{L}(F(f(w^*)))
\end{eqnarray}
One way to understand this definition is by considering the Taylor expansion of the objective function $L(w)$ at the limit $w^*$, where $\nabla L(w^*) \approx 0$:

\begin{eqnarray}
L(w^* + h) = L(w^*) + h^T \nabla L(w^*) + \frac{1}{2} h^T H_L(w^*) h + \textrm{higher order terms}
\end{eqnarray}
In that case, we assume the higher-order terms are negligible; then the change in $L$ is determined by the second-order term. 

There are multiple way to define sharpness/flatness is controversial. For example, \citeA{schliserman2025flatminimageneralizationinsights} define the concept of a flatness radius, within which the loss value is zero. This is a very strict condition. \citeA{keskar2017largebatchtrainingdeeplearning} characterized sharpness by the largest value that the function can attain in the neighborhood of a minimum, which is not a very accurate approximation. \citeA{chaudhari2017entropysgdbiasinggradientdescent} use the concept of local entropy to define the sharpness, which is difficult to estimate in real applications. We adopt the definition in Equation \ref{sharpness} since it is neither overly strong in theory nor too computationally expensive to calculate in practice. 

Moreover, for a subclass of the objective functions, \citeA{wang2023goodregularitycreateslarge} proved that the trajectory of gradient descent has a two-phase feature: it travels in a sharp region in the first phase; then escapes from this sharp region to the flatter region and finally converges to a limit in the second phase. This work provides a potential explanation for the catapult phenomenon, where the loss value increases in the first few iterations of the training process and then decreases and finally converges to a flat minimum. When applying a large learning rate, the initial increase in the loss curve indicates that the optimization is escaping from the sharp minimum region. Once it finds a flat region, it will get ``trapped'' in this wide valley, which is the second phase. 

Although the above findings are only rigorously proved for specific scenarios, \citeA{wang2023goodregularitycreateslarge} suggest that some properties may also be true in more complicated high-dimensional optimization, such as the training of some neural network models. Inspired by these analyses, \citeA{wang2023goodregularitycreateslarge} argued that the loss catapult phenomenon can serve as an indicator: if the loss curve is smooth throughout training, this may indicate that the learning rate is so small that the optimization is ``trapped'' and converged in a sharp region. To improve the generalizability of a trained model, it may better to increase the magnitude of the learning rate and re-train the model until the loss value oscillates at the beginning of the training, which implies that the optimization is escaping from a sharp region. Again, this indicator is not always reliable in practice. However, it provides meaningful insights into the loss behaviors we observe in some cases. \citeA{wang2023goodregularitycreateslarge} also found a relation between the regularity of the learned function, which depends on the network architecture, and the appearance of the edge of stability in the Hessian sharpness. However, these topics are outside the scope of our work, so we do not discuss them here.

In our work, we use the term ``limit'' or ``limiting point'' to refer to the location of the loss landscape at the end of the optimization. Technically speaking, the gradient is small but not exactly zero when the optimization ends, so it is not accurate to state that it converges to a true minimum or critical point. As a result, we can only state that the Hessian analysis implies that an optimization converges to a flat region or a sharp region.

\subsubsection{Two-phase Learning and Catapult}

Motivated by the previous works on the training dynamics, we first show the sharpness values for different learning rates. We use the following approximation to calculate the sharpness value in the limit:

\begin{eqnarray}
  H(w^*) \nonumber& = & \nabla^2 \textit{L}(F(f(w^*)))\\\nonumber
        & = & \nabla^2 (\frac{1}{2}||W_d(F(f(w^*) - d^{obs})||^2)) \\\nonumber
        & = & \nabla (J^TW_d^TW_d(F(f(w^*) - d^{obs}))), \textrm{ where } J = \nabla_w F(f(w^*)) \\\nonumber
        &=&  J^TW_d^TW_dJ +  (\nabla J)^TW_d^TW_d(F(f(w^*) - d^{obs})) \\
        &\approx&  J^TW_d^TW_dJ. 
\end{eqnarray}

This approximation is only valid when estimating the Hessian in the limit, since $F(f(w^*) - d^{obs})$ is approximately zero in the limit. Only the term $J^TW_d^TW_dJ$ remains dominant. With this approximation, the Hessian at the limit is always positive semi-definite, so the largest absolute eigenvalue of the Hessian, which is the definition of sharpness in the works of \citeA{wang2023goodregularitycreateslarge}, is the same as the sharpness in our definition. 

\begin{table}
\caption{Data Misfit, Sharpness, Cosine Similarity, and Total Variation of the Inverted Density/Conductivity Models With Different Learning Rates}
\label{sharp values}
\centering
\begin{tabular}{l c c c c c c c}
\hline
Case  & Learning rate & Data misfit &MSE $\downarrow$& MAE$\downarrow$&Sharpness & Similarity&Total variation\\
\hline
   Block Cave  &  3e-3  & 21 & 0.0007&0.0142&3.08$\times 10^6$ & 0.84 & 8188\\
   Block Cave  &  1e-4  & 18 & 0.0037&0.0487&3.17 $\times 10^7$ & 0.93 & 8675\\
   DCR  & 6e-3 & 165 & 0.0782& 0.1938&9.7$\times 10^5$ & 0.74 & 446\\
   DCR  & 3e-5 & 158 & 0.1746& 0.2666&5.9$\times 10^7$ & 0.97 &539\\
\hline
\end{tabular}
\end{table}

The sharpness values of the limits in the cases shown in Section \ref{Implications of the large learning rate to the smoothness of the inverted model} are listed in Table \ref{sharp values}. Due to the difference in $W_d$ between the two survey methods, the sharpness values for the muon and DCR inversions differ by orders of magnitude. From Table \ref{sharp values}, we conclude that the inversions with larger learning rates converge to flatter regions. More results can be found in \ref{More Examples of Hessian Analysis}. In short, these empirical evidence suggest that using a larger learning rate may lead the optimization to converge in a flatter limit, as indicated by a lower sharpness value. The corresponding inverted geophysical model has less boundary smoothness, as reflected by a lower total variation value.

\begin{figure}
\centering
\noindent\includegraphics[width=\textwidth]{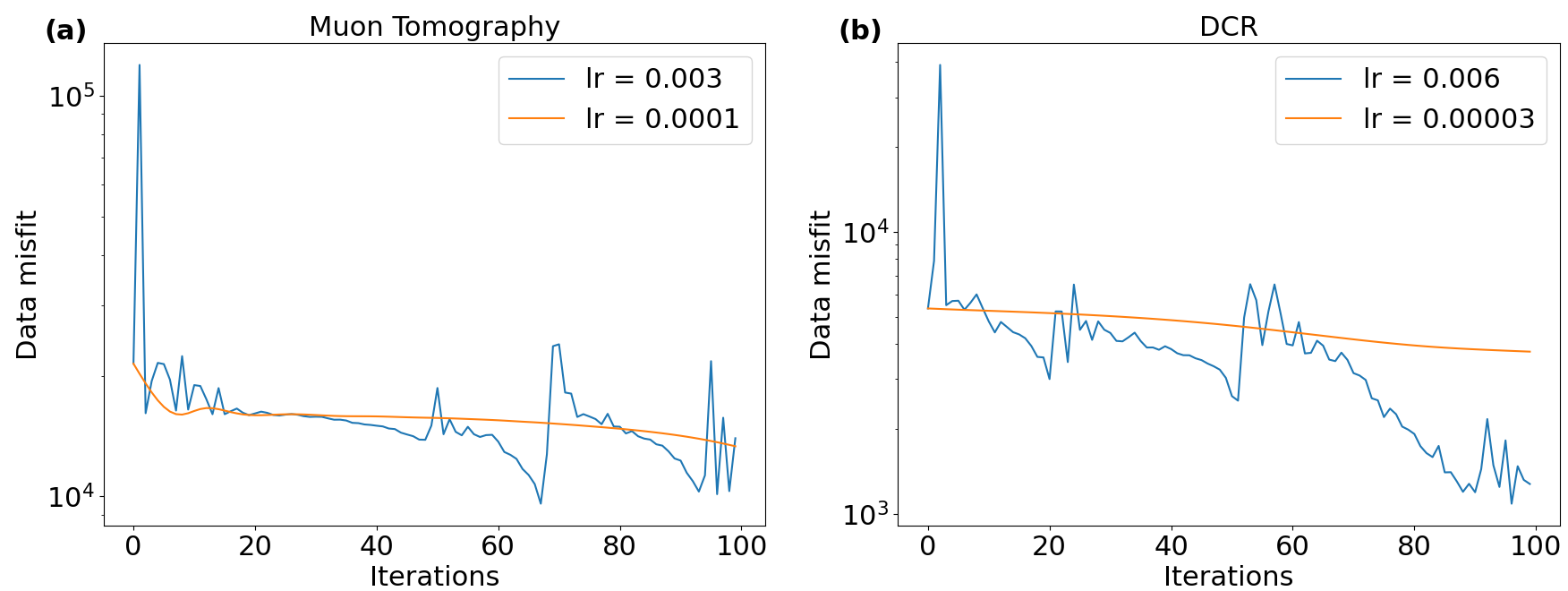}
\caption{The catapult phenomenon at the beginning of learning. (a): The loss curve of the first 100 iterations for the 3D muon tomography inversion on the simplified Block Cave example with learning rate 0.003 and 0.0001; (b): The loss curves of the first 100 iterations for the 2D DCR inversion with learning rate 0.006 and 0.00003.}
\label{muon_DCR_loss}
\end{figure}

By providing the loss curves of the two study cases (Figure \ref{muon_DCR_loss}), we find that our experiments demonstrate behavior consistent with the catapult effect and two-phase learning illustrated in \citeA{wang2023goodregularitycreateslarge}. Figure \ref{muon_DCR_loss}(a) shows the loss for two different learning rates: blue curve represent the loss curve in the case of a large learning rate and orange curve represent the loss curve in the case of a small learning rate. The loss value increases at the beginning of learning (followed by a decrease) in the case of a larger learning rate; in contrast, the loss value decreases smoothly in the case of a small learning rate. A similar pattern can be observed in the DCR case (Figure \ref{muon_DCR_loss}(b)). We also calculate the cosine similarity, which is the normalized inner product, between the initial weights of the MLP (before the inversion) and the final weights of the MLP (after the inversion) (Table \ref{sharp values}). From Table \ref{sharp values}, we observe that the similarity measure when using a larger learning rate is always smaller. This reflects that a large learning rate can help the optimization find a flat limit that may be far away from the initial point, whereas the optimization tends to land in a nearby limit when a small learning rate is used. The experimental results exhibit patterns characteristic of the catapult effect and two-phase learning.


The experimental results exhibit patterns characteristic of the catapult effect and two-phase learning observed in supervised learning \cite{wang2023goodregularitycreateslarge}. In supervised learning methods, a large learning rate helps find a flatter minimum, and a flatter minimum may imply better generalization performance. In TTL methods, a large learning rate also helps find a flatter minimum. A larger learning rate allows the optimization to escape the sharp minimum and then converge to the minimum in the flat region. Our results suggest that the flatter the loss landscape at the limit, the sharper the boundaries of the recovered main target, as indicated by the total variation values. As a result, the learning rate can also provide a useful implicit bias, which can be tuned to recover a model with more well-defined boundaries in the geophysical inversion with TTL methods. 

We do not expect a similar effect in conventional geophysical inversion. The two approaches differ in parameterization and in their sources of regularization, and hence in their loss landscapes. Whether comparable effects arise in conventional inversions is left for future work.

\subsection{Positional Encoding}
\label{Positional encoding}
From Section \ref{Test Results}, we observe that applying positional encoding can help recover finer structures in the subsurface model. These numerical experiments motivate us to further investigate the effects of positional encoding on TTL methods. The technique of positional encoding was first introduced in the Neural Fields literature in computer graphics, where positional encoding transforms input coordinates into a higher-dimensional representation before feeding them into a neural network \cite{tancik2020fourierfeaturesletnetworks}. Its main role is to help the neural network represent high-frequency details that a standard MLP struggles to recover because of spectral bias \cite{rahaman2019spectralbiasneuralnetworks}. In this section, we provide an empirical study on the positional encoding, followed by two different ways of explaining the observed effects. There are many positional encoding functions that can be considered. In this work, we consider the three most common positional encoding functions: basic positional encoding, linear positional encoding, and Gaussian positional encoding \cite{mildenhall2020nerfrepresentingscenesneural, 9606601, tancik2020fourierfeaturesletnetworks}. We choose Adam as the optimizer for all the inversions presented in this section \cite{kingma2017adammethodstochasticoptimization}.

\subsubsection{Effects of Positional Encoding on the Convergence and Complexity of Recovered Structures}
\label{Trade off between the convergence rate and the noisy artifacts}
In this section, we present the inversion results of the Creighton Mine example with different positional encoding functions. The experimental settings presented in this section, including the true model, initialization, reference model, optimizer, and survey geometry, are the same as described in Section \ref{Creighton Mine} except for the number of layers of the neural network model and the $\tau$ values, which we specify in each of the following experiments. 
 
\begin{figure}
\centering
\noindent\includegraphics[width=0.78\textwidth]{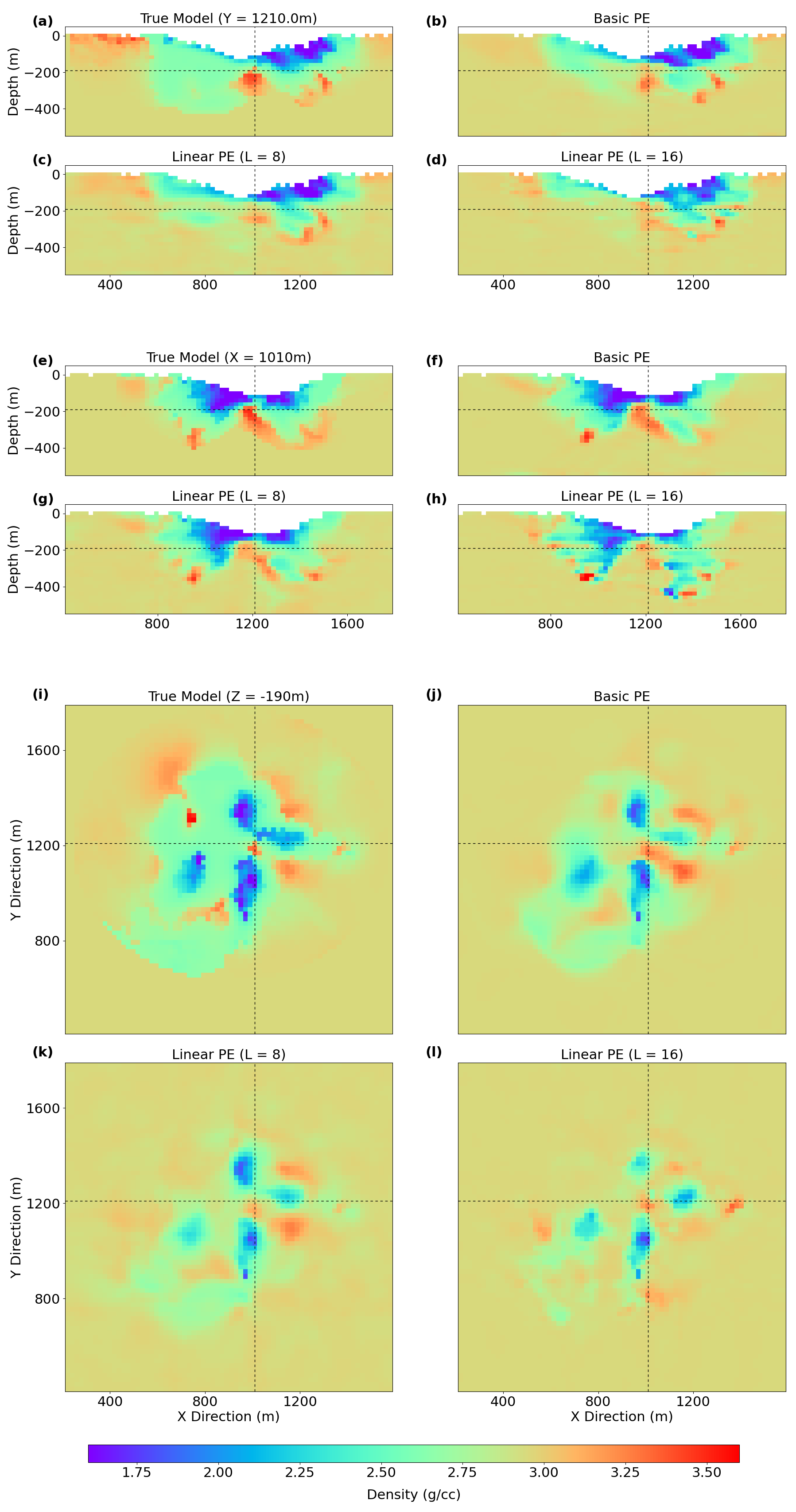}
\caption{Inversion results for the Creighton Mine example. (a, e, i): The true subsurface model; (b, f, j): NFs-Inv result with the basic positional encoding; (c, g, k): NFs-Inv result with the linear positional encoding (L = 8); (d, h, i): NFs-Inv result with linear positional encoding (L = 16). The experimental settings for the two linear positional encoding cases are the same except for the dimensionality of the first layer of the MLP. The MLPs for applying the basic positional encoding and the linear positional encoding have 8 and 6 layers, respectively.}
\label{linear_pe}
\end{figure}

From Section \ref{Creighton Mine}, we observe that both the inversion without positional encoding and the inversion with positional encoding recover roughly the same geometry of the true density model. However, the recovered models are different in some fine-structures. We run more inversions varying the positional encoding. Figure \ref{linear_pe} shows the results of case the basic positional encoding (b, f, j) and the linear positional encoding ((c, g, k), (d, h, l)).


With moderate—dimensional positional encoding such as the basic positional encoding (Figure \ref{linear_pe} (b, f, j)) and the linear positional encoding with L = 4 (Figure \ref{Creighton_inversion} (d, h, l)), the inversions can recover sharper density contrasts and finer geological structures compared with models without positional encoding. Based on the definition given in \citeA{11053853}, increasing L will increase the number of frequency components. However, increasing the frequency components in the positional encoding further (linear positional encoding with L = 8 and L = 16) can introduce noticeable high—frequency artifacts into the inversion results (Figure \ref{linear_pe} (c, g, k) and Figure \ref{linear_pe} (d, h, l)). The recovered models contain scattered anomalous patches that are not present in the true density model. These spurious noisy structures are especially visible in deeper regions where the survey has less sensitivity.

\begin{figure}
\centering
\noindent\includegraphics[width=\textwidth]{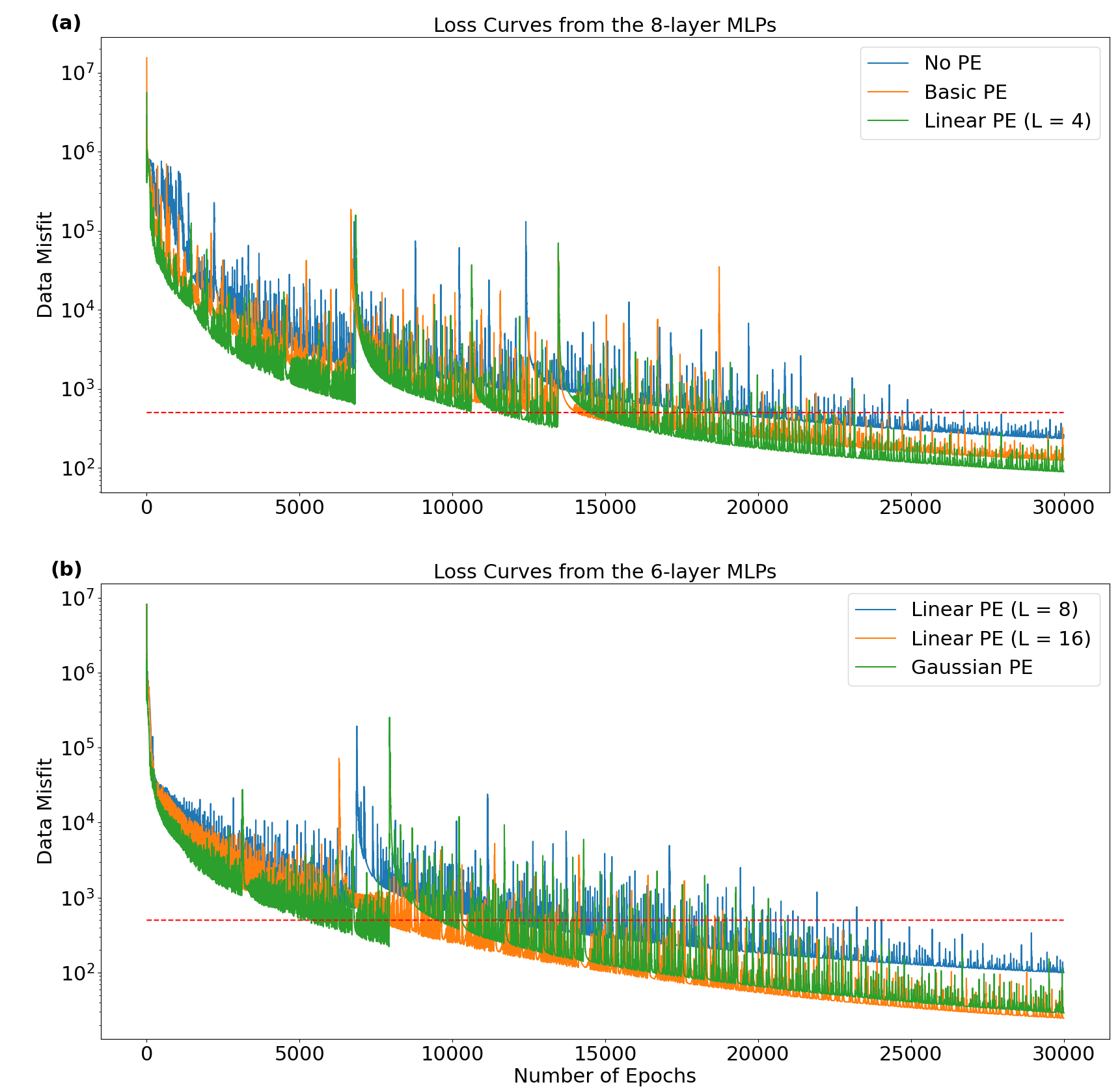}
\caption{The loss curves of the inversions with different positional encodings. (a): The loss curves of the inversions without positional encoding, basic positional encoding, and linear positional encoding. (b): The loss curves of the inversions with linear positional encoding (L = 8, 16) and Gaussian positional encoding ($\sigma$ = 2.0). The red dotted line represents the data misfit value of 500. To avoid a potential ambiguity, the MLPs used in the inversions for all the examples in (a) have 8 hidden layers, and the MLPs used in the inversions for all the examples in (b) have 6 hidden layers.}
\label{loss_curve_pe}
\end{figure}

The convergence rate improves with increasing the output dimensionality of the positional encoding. Using a data misfit of 500 as a reference, the inversion without positional encoding requires nearly 20 000 iterations to reach it, while Gaussian positional encoding with $\sigma$ = 2.0 reaches it in approximately 5000 (Figure \ref{loss_curve_pe}). The basic and linear encodings fall between these, requiring 10000–12000 iterations. The same pattern holds for the other surveys (\ref{More Loss Curves of the Inversions}).

The number of hidden layers was tuned separately for each case, so the architectures differ: 12 layers for the case without positional encoding, 8 layers for the case with basic or linear positional encoding (L = 4), and 6 layers for the remaining cases. To confirm that the difference in convergence rate is not an artifact of the depth of each network, we repeated the inversion without positional encoding using an 8-layer MLP for the case without positional encoding and compared its loss curve against the basic and linear (L = 4) cases (Figure \ref{loss_curve_pe} (a)). Results for using an 8-layer MLP for the case without positional encoding are shown in \ref{NFs-Inv with different number of hidden layers}.

In short, there is a trade-off between inversion complexity and convergence rate: no positional encoding leads to overly smooth reconstructions and the slowest convergence; increasing the dimensionality of positional encoding can help recover finer structures and accelerate the convergence; however, overly complex positional encoding may generate spurious high-frequency features that reduce the reliability of the recovered model. 

\subsubsection{Explanation from Neural Tangent Kernel (NTK) Theory}
NTK theory offers a partial explanation for the trade-off observed in these examples. As noted in Section \ref{Introduction}, the entries of the Gram matrix in NTK are inner products of parameter gradients. \citeA{tancik2020fourierfeaturesletnetworks} provide a direct supervision example to illustrate the effects of the $\sigma$ value on the recovered single-variable function. Without positional encoding, the coordinate-based neural network learns low-frequency components quickly but never learns the middle- and high-frequency components. With a high $\sigma$ value in the Gaussian positional encoding, it learns high-frequency components that do not exist in the training data. \citeA{tancik2020fourierfeaturesletnetworks} also provides direct supervision examples on natural images to show this pattern.

\begin{figure}
\centering
\noindent\includegraphics[width=0.78\textwidth]{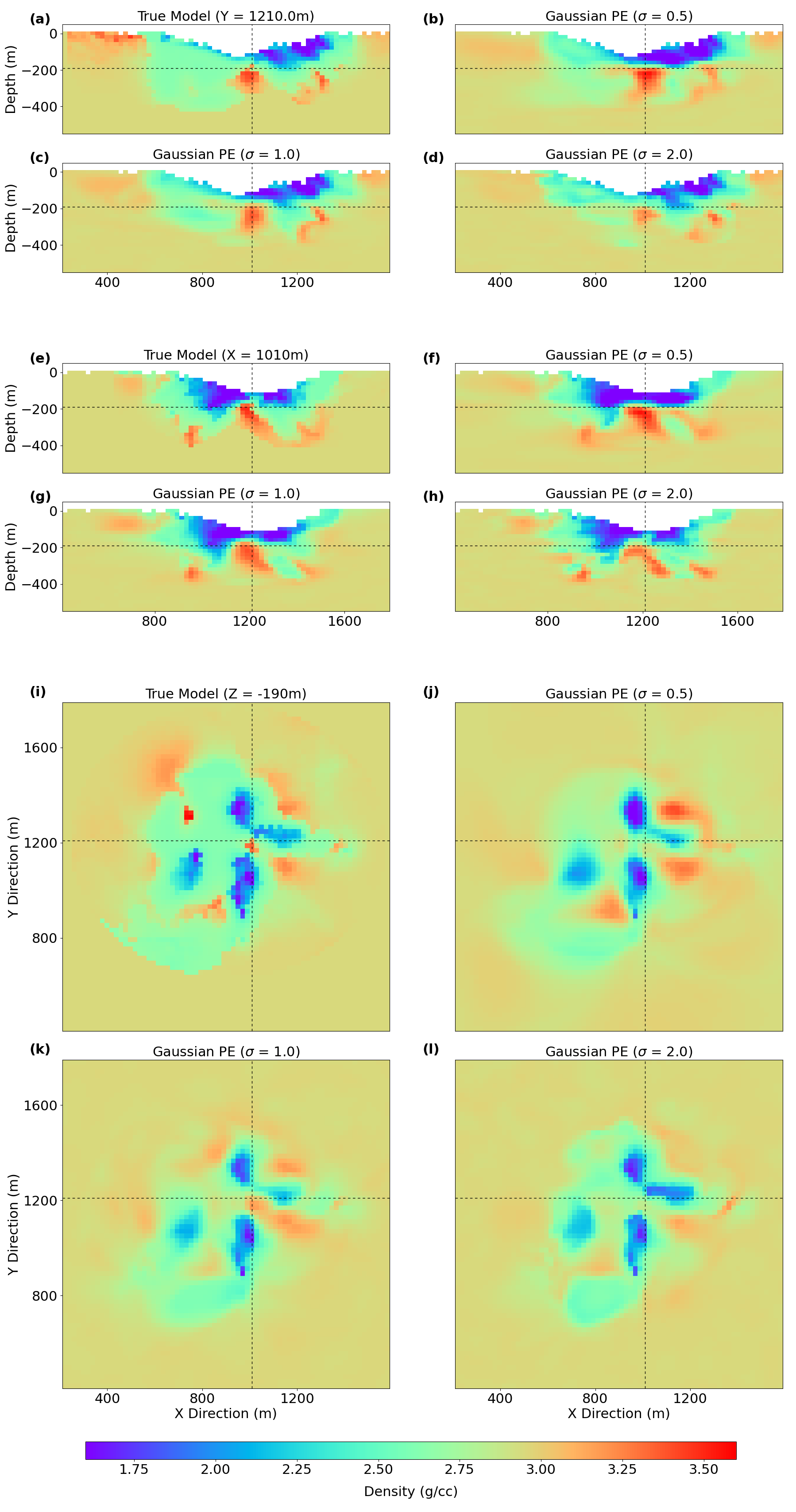}
\caption{The true model and inverted models for the Creighton Mine example with different $\sigma$ values in the Gaussian positional encoding. (a, e, i): The true subsurface model; (b, f, j): NFs-Inv result with Gaussian positional encoding ($\sigma$ = 0.5); (c, g, k): NFs-Inv result with Gaussian positional encoding ($\sigma$ = 1.0); (d, h, l): NFs-Inv result with Gaussian positional encoding ($\sigma$ = 2.0). The experimental settings (the $\tau$ value and the MLP architecture) for the different $\sigma$ cases are exactly the same. We run 20000 iterations for the 3 cases with the Gaussian positional encoding since their loss functions converge faster.}
\label{sigma_creigton}
\end{figure}

\begin{figure}
\centering
\noindent\includegraphics[width=1.\textwidth]{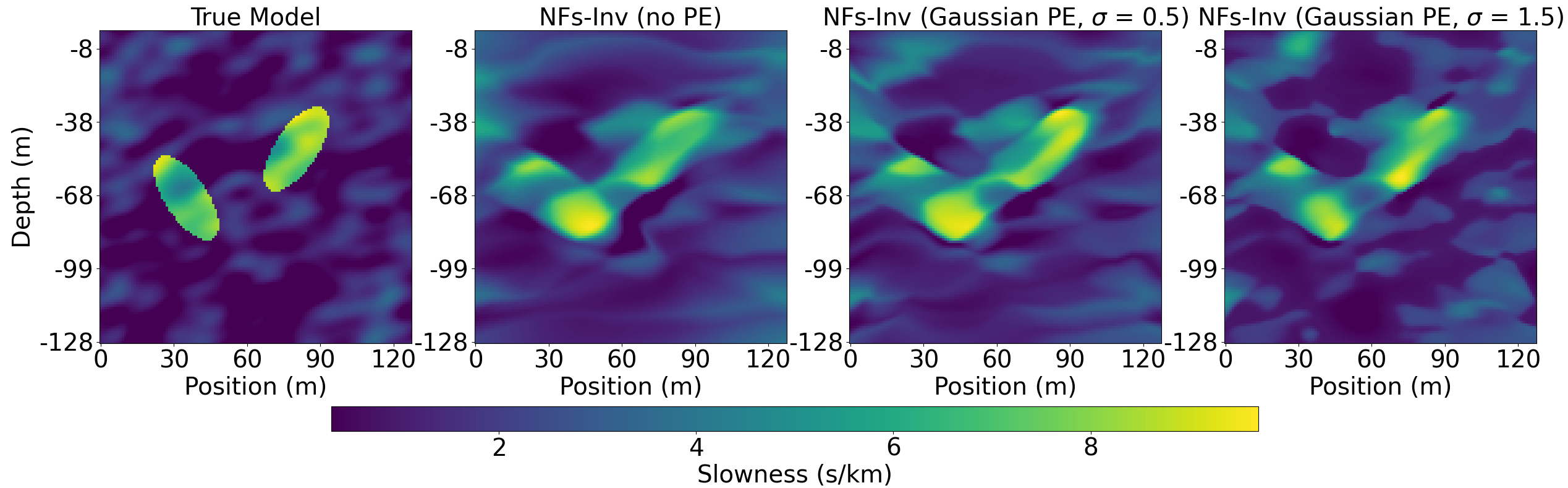}
\caption{2D seismic tomography inversion results with different $\sigma$ values in the Gaussian positional encoding. From left to right: The true velocity model, the inverted model without positional encoding, the inverted model with Gaussian positional encoding ($\sigma$ = 0.5), and the inverted model with Gaussian positional encoding ($\sigma$ = 1.5). }
\label{sigma_seismic}
\end{figure}

Note that this theoretical explanation is based on a direct supervision task (i.e., a representation task), so its extension to many indirect supervision tasks (e.g., tasks requiring physical forward modeling) is unclear in theory. \citeA{tancik2020fourierfeaturesletnetworks} extended the theory to indirect supervision with a linear forward operator, and gave empirical examples showing that similar patterns hold when the forward operator is non-linear. Analogous to \citeA{tancik2020fourierfeaturesletnetworks}, we show that a similar pattern in the effects of the $\sigma$ values can be observed for 3D muon tomography inversion and 2D seismic tomography inversion (Figure \ref{sigma_creigton} and \ref{sigma_seismic}).

With $\sigma$ = 0.5 in the Gaussian positional encoding, the recovered model is smeared and fails to accurately reconstruct the sharp boundaries and the geometry of the low-density anomalies in the true model (Figure \ref{sigma_creigton} (b, f, j)). The recovered structures appear blurred, reflecting the low-frequency bias of standard MLPs. With $\sigma$ = 1.0, the inversion begins to recover sharper boundaries. As $\sigma$ increases to 2.0, the recovered anomalies and the heterogeneous background become more consistent with the true model, indicating that moderate bandwidth values allow the neural field to represent higher-frequency spatial variations more effectively.


We can observe the same patterns in other survey methods such as 2D seismic straight-ray tomography inversion (Figure \ref{sigma_seismic}). In cross-hole seismic tomography, sources are located in one borehole, while receivers in a second borehole record first-arrival travel times, from which the slowness of the subsurface material is recovered \cite{Tromp2005}. In this seismic tomography example, the survey domain is discretized using a $128 m \times 128 m$ tensor mesh, where each cell has a size of $1 m \times 1 m$. The two boreholes are separated by 128 m. Receivers are uniformly distributed along one borehole with a spacing of 4 m, while sources are uniformly distributed along the other borehole with the same spacing. The total number of measurements is 1089. In this case, the noise is Gaussian but is independent of the magnitude of the arrival time, so we adapt an identity matrix for $W_d$. We add Gaussian noise with a mean of 0 ms and a standard deviation of 20 ms to the data. The starting model is randomly initialized. The inversion uses the Adam optimizer with a learning rate of 0.001. We use Gaussian positional encoding with $B \in R^{128\times 2}$ with two different standard deviations ($\sigma$ = 0.5, 1.5), so the input dimensionality of $f$ is 256. The details of the MLP architecture can be found in \ref{Machine Learning Model Architecture}. More analysis of this 2D seismic tomography inversion can be found in \ref{More Analysis on the Seismic Tomography example}. As $\sigma$ increases to 1.5, the recovered anomalies and the heterogeneous background become more consistent with the true model, as indicated by the lowest MSE and MAE shown in Table \ref{Seismic table}.

\citeA{tancik2020fourierfeaturesletnetworks} further explained the effects of positional encoding on the convergence rate by analyzing the speeds of learning for different frequency components. In the single-variable representation task, an MLP with a simple positional encoding (e.g., basic encoding) or without positional encoding fits the lower-frequency signals faster than an MLP with a complex positional encoding (e.g., Gaussian positional encoding). However, the inversion with a complex positional encoding fits the middle- and high-frequency components faster, so it converges more quickly overall. In other words, if the ground truth model does not contain many middle- or high-frequency components, adding positional encoding cannot speed up convergence. Moreover, as discussed earlier, there exists a risk of having spurious artifacts in the final results by applying a complex positional encoding. We suggest avoiding higher-order positional encoding for diffusive problems such as direct current resistivity inversion, where sensitivities are broad. For problems with more localized sensitivities, such as seismic and muon tomography, we recommend starting with basic positional encoding.

\subsubsection{Analysis from Perspectives of Loss Landscape}
Another useful perspective comes from the loss landscape itself; here we adapt the technique described in \citeA{li2018visualizinglosslandscapeneural} to visualize the loss landscape. For a trained neural network $f(z,w)$, the loss landscape can be visualized by plotting a 2D surface of the loss values around the limit $w^*$. We choose two random directions $a$ and $a'$ whose dimensionality is the same as the trainable weights $w$ in the neural network. Unlike \citeA{li2018visualizinglosslandscapeneural}, we define $b = a' - \frac{a^Ta'}{a'a^T}a'$ so that $b$ and $a$ are orthogonal. $b$ and $a$ are normalized layer-wise, as described in \citeA{li2018visualizinglosslandscapeneural}. The 2D surface is generated by calculating the loss values at the points of the linear combinations of the two directions as shown in Equation \ref{loss_landscape}. We choose $\epsilon \in [-2.0, 2.0]$ and $\mu \in [-2.0, 2.0]$. 
\begin{eqnarray}
\label{loss_landscape}
  L(\epsilon, \mu) & = & \frac{1}{2}||W_d(F(f(z,w^* + \epsilon a + \mu b)) - d^{obs})||^2
\end{eqnarray}

\begin{figure}
\centering
\noindent\includegraphics[width=1.1\textwidth]{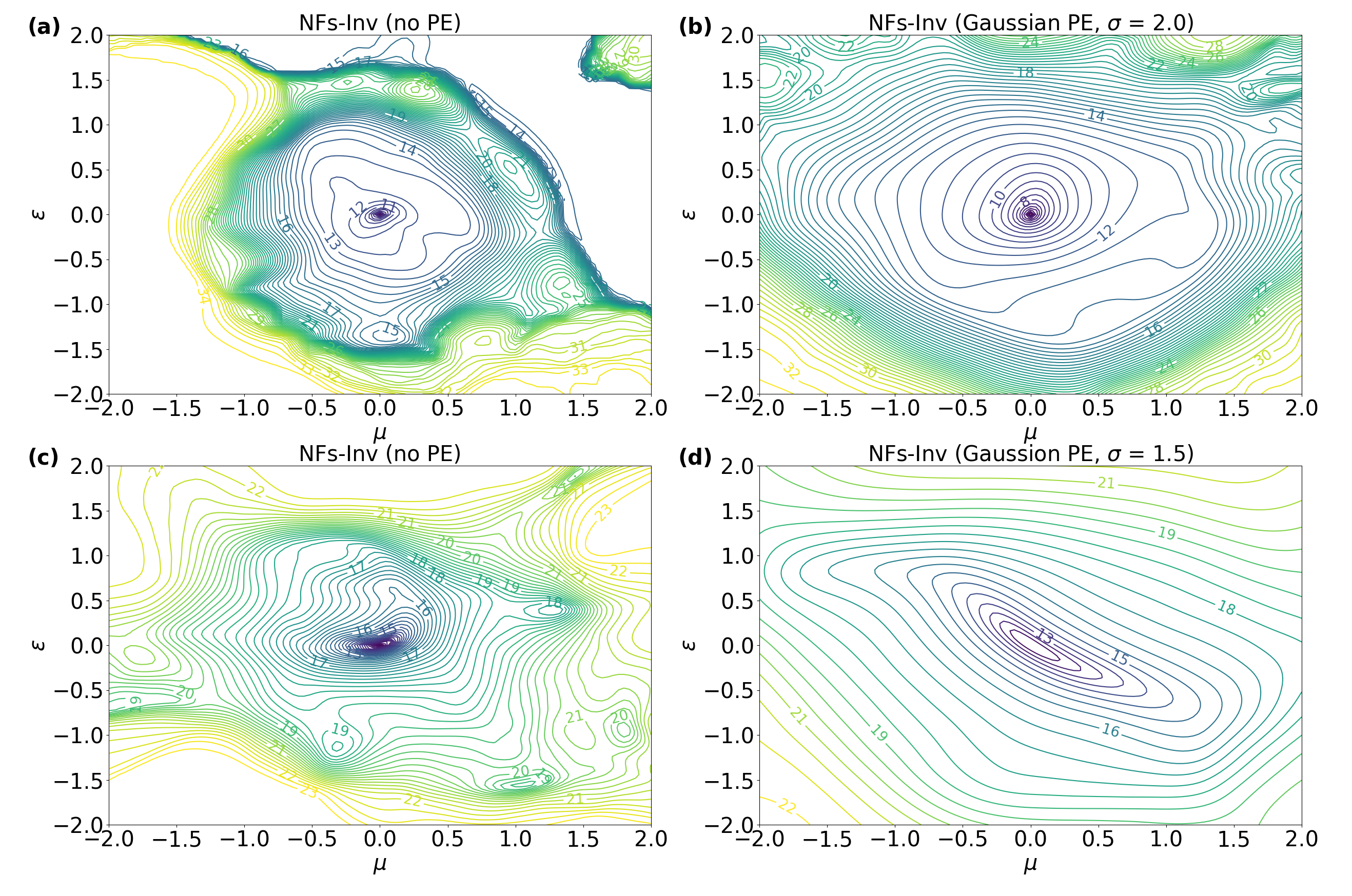}
\caption{2D visualizations of the loss landscape around the limit. In Equation \ref{loss_landscape}, a, b denote vectors, while $\epsilon$ and $\mu$ denote scalar quantities.. (a, b): The visualizations for the Creighton Mine example for the cases without positional encoding and with the Gaussian positional encoding ($\sigma$ = 2.0), respectively; (c, d): The visualizations for the seismic tomography example for the cases without positional encoding and with the Gaussian positional encoding ($\sigma$ = 1.5), respectively.}
\label{Creighton_muon_loss_landscape}
\end{figure}


In Figure \ref{Creighton_muon_loss_landscape}, we visualize the 2D loss landscapes for the Creighton Mine example and seismic tomography example. Figure \ref{Creighton_muon_loss_landscape} (a, b) are the visualizations for the Creighton Mine example for the cases without positional encoding and with Gaussian positional encoding ($\sigma$ = 2.0), respectively. Figure \ref{Creighton_muon_loss_landscape} (c, d) are the visualizations for the seismic tomography example for the cases without positional encoding and with Gaussian positional encoding ($\sigma$ = 1.5), respectively. From the visualization of the inversion without positional encoding, we can observe an uneven surface around the limit, with distorted valleys and many local minima (Figure \ref{Creighton_muon_loss_landscape} (a, c)). In contrast, the inversion with the Gaussian positional encoding is more well-behaved; the contours are nearly concentric and elliptical around the limit (Figure \ref{Creighton_muon_loss_landscape} (b, d)).

In an uneven and complicated loss landscape, it is difficult for a first-order optimizer to travel to a minimum, which causes a slow convergence rate. Adding positional encoding can make the landscape smoother, so the first-order optimizer can travel to a minimum faster. This is also consistent with what we observed in Figure \ref{loss_curve_pe}.

In short, positional encoding is not beneficial for all inversion problems. When the subsurface model contains fine-scale structures, and we are employing a survey sensitive to those structures, positional encoding may improve convergence speed and reconstruction quality. However, complex positional encoding can introduce spurious artifacts into the recovered models. This issue is particularly important for geophysical inversions with diffuse sensitivities, such as DCR, where positional encoding may degrade inversion quality (see examples in \citeA{11053853}). Therefore, positional encoding should be applied cautiously: basic positional encoding or no positional encoding can be used as an initial choice, while more complex positional encoding should only be employed when the inversion problem requires the recovery of finer-scale structures.

\section{Discussion and Future Work}
\label{Discussion}

We have provided empirical evidence with qualitative and quantitative analyses to investigate the implicit bias and inductive bias of the TTL methods applied to geophysical inversions. In this section, we discuss other factors that affect the inversion results from an optimization perspective, along with potential future work. 

Among the different ways of manipulating the model architectures, one important topic is how a change of depth has a different influence compared to a change of width. We use depth to mean the number of blocks, each with one non-linear activation, and width to mean the number of trainable parameters in each linear layer. \citeA{raghu2017expressivepowerdeepneural} argue that the complexity of the function that an NN represents grows exponentially with depth. \citeA{montúfar2014numberlinearregionsdeep} found that with the same number of neurons, deeper NNs give more accurate and more complex decision boundaries in binary classification problems. \citeA{li2018visualizinglosslandscapeneural} point out that the loss landscape of a deeper CNN model has more chaotic behavior. In contrast, as the number of filters per layer increases, the loss landscape of a CNN model is less chaotic. From the perspective of finite-sample expressivity (memorization capacity of a model), we can use more depth to memorize with fewer hidden nodes \cite{yun2019smallrelunetworkspowerful}. These studies imply that the effects of changing depth and width are different. In other words, when we design experiments to study the TTL methods, it is essential to take these effects into account. In the Creighton example, we find that the best result when using Gaussian positional encoding comes from the inversion with a 6-layer MLP, but the best result without using positional encoding comes from the inversion with a 12-layer MLP. This finding suggests that in scenarios where both large-scale and small-scale structures exist, adding a positional encoding requires fine-tuning of the number of layers of the ML architecture.

\citeA{li2018visualizinglosslandscapeneural} found that the landscape of a ResNet with smaller kernel sizes will have more chaotic behavior around the optimum (tested on CIFAR-10). It is worth examining the effect of kernel size in CNN-based reparameterization methods. In the Creighton example, a CNN-based TTL method (such as the DIP-Inv method proposed by \citeA{10587271}) returns different results for different 3D kernel sizes. A smaller kernel size yields a more compact recovery of the anomalies. Unlike NFs-Inv, DIP-Inv requires an explicit smallness term to suppress the spurious perturbed artifacts in the background in both the Creighton Mine and the Block Cave examples. A more systematic study on the difference between the implicit regularization of CNN-based TTL methods and MLP-based TTL methods can be a possible direction of future work.

In this study, we attribute the effect of a large learning rate to a two-phase learning process, in which the optimization escapes a sharp minimum and converges to a flat one. However, this does not imply that a small learning rate cannot reach a flat minimum. In the rare scenario where the nearby minimum around the initial point is a flat minimum, a small learning rate may land in that nearby flat minimum as well. 




%


\section{Conclusion}
\label{Conclusion}
In this study, we evaluate TTL methods in several synthetic examples. Our work shows that implicit bias from the optimizer and inductive bias from the architecture can also be observed and used in a setting without training data. We find that the relationship between the optimizer and the sharpness of the limit, established in supervised learning, also holds in TTL. For TTL, choosing a large learning rate helps find a flatter minimum. We observe that flatter limits are associated with sharper boundaries in the recovered target. We also show that positional encoding introduces an inductive bias that speeds up convergence, which we attribute to a smoother loss landscape. The utility of the positional encoding is problem-dependent. Taken together, these results suggest that the learning rate and the positional encoding should be treated as tunable choices in a TTL inversion, alongside the network architecture.
 


%
%


\appendix
\section{Positional Encoding Functions}
\label{Positional encoding notation}
We present the notation for the three positional encoding functions used in our study below \cite{10.1145/3503250, 9606601, tancik2020fourierfeaturesletnetworks}.
\begin{flalign}
\label{Basic encoding}
& \textrm{Basic encoding} & \nonumber\\
& \gamma(\textbf{x}) = [cos(\pi\textbf{x}), sin(\pi\textbf{x})]^{T}.&&
\end{flalign}
\begin{flalign}
\label{linear encoding}
& \textrm{Linear positional encoding} &\nonumber\\
& \gamma(\textbf{x}) = [cos(\pi k^{1}\textbf{x}), sin(\pi k^{1}\textbf{x}),...,cos(\pi k^{L}\textbf{x}), sin(\pi k^{L}\textbf{x})]^{T}, \quad \textrm{where} \quad k^{i} = \frac{i}{2}.
\end{flalign}
\begin{flalign}
\label{Gaussian encoding}
& \textrm{Gaussian positional encoding} &\nonumber\\
& \gamma(\textbf{x}) = [cos(\pi B\textbf{x}), sin(\pi B\textbf{x})], &&
\end{flalign}
where $B \in R^{\frac{h}{2} \times w }$ is sampled from a normal distribution with mean 0 and standard deviation $\sigma$.

\section{Machine Learning Model Architecture}
\label{Machine Learning Model Architecture}
\begin{table}[h!]
\centering
\caption{Details of the MLP architecture for NFs-Inv}
\begin{tabular}{|c|l|}
\hline
\multirow{2}{1em}{hb1} & Fully-connected layer (input dimensionality, 128) \\
& LeakyReLU (negative slope 0.2)\\
\hline
\multirow{2}{1em}{hb2} & Fully-connected layer (128, 256) \\
& LeakyReLU (negative slope 0.2)\\
\hline
\multirow{2}{1em}{hb3} & Fully-connected layer (256, 256) \\
& LeakyReLU (negative slope 0.2)\\
\hline
\multirow{2}{1em}{hb4} & Fully-connected layer (256, 256) \\
& LeakyReLU (negative slope 0.2)\\
\hline
\multirow{2}{1em}{hb5} & Fully-connected layer (256, 256) \\
& LeakyReLU (negative slope 0.2)\\
\hline
\multirow{2}{1em}{hb6} & Fully-connected layer (256, 128) \\
& LeakyReLU (negative slope 0.2)\\
\hline
\multirow{2}{1em}{hb7} & Fully-connected layer (128, 64) \\
& LeakyReLU (negative slope 0.2)\\
\hline
\multirow{2}{1em}{hb8} & Fully-connected layer (64, 1) \\
& Tanh\\
\hline
&output $\times$ 2 $ + $ 2 \\
\hline
\end{tabular}
\label{MLP_creighton_Mine}
\end{table}

For the case where the input dimensionality is larger than 128 (e.g., with Gaussian positional encoding), the first two hidden layers each contain 256 neurons (i.e., the first two layers have a structure of a fully connected layer (256, 256) and LeakyReLU (negative slope 0.2)).

For the Creighton Mine example, the MLPs for the NFs-Inv with basic positional encoding and the linear positional encoding (L = 4) cases (corresponding to the results in Figure \ref{linear_pe} (b, f, j) and Figure \ref{Creighton_inversion} (d, h, l)) have 8 layers. The MLP for NFs-Inv without positional encoding has 12 layers by adding 4 hidden layers (with the structure of a fully connected layer (256, 256) and LeakyReLU (negative slope 0.2)) between layer hb4 and layer hb5. The MLPs for NFs-Inv with the linear positional encoding (L = 8, 16) and the Gaussian positional encoding ($\sigma$ = 0.5, 1.0, 2.0) has 6 layers by removing layer hb4 and layer hb5 (corresponding to the result in Figure \ref{linear_pe} and \ref{sigma_creigton}). We choose the same decay function for $\beta$, as described in \citeA{10587271}: $\tau = 5 \times 10^3$ for the case with basic positional encoding, $\tau = 4 \times 10^3$ for the case with linear positional encoding (L = 4, 8, 16), and $\tau =2.7 \times 10^3$ for the Gaussian positional encoding cases ($\sigma$ = 0.5, 1.0, 2.0). As the input dimensionality is less than 128 (e.g., without positional encoding or with linear positional encoding), the first two layers remain the same as shown in Table \ref{MLP_creighton_Mine}.  

For the seismic tomography example, the first two hidden layers each contain 256 neurons for both the no positional encoding case and the Gaussian positional encoding cases. The MLP has 7 layers by deleting 1 hidden layer (with structure of Fully-connected layer (256, 256) and LeakyReLU (negative slope 0.2)) between layer hb4 and layer hb5 in the architecture shown in Table \ref{MLP_creighton_Mine}.

For the Block Cave example, the MLPs for both the NFs-Inv without positional encoding and the Gaussian positional encoding ($\sigma$ = 2.0) cases (corresponding to the results in Figure \ref{Block_inversion} (b, f, j) and Figure \ref{Block_inversion} (d, h, l)) has 10 layers by adding 2 hidden layers (with the structure of Fully-connected layer (256, 256) and LeakyReLU (negative slope 0.2)) between layer hb4 and layer hb5. 

For the simplified Block Cave example, the architecture has 8 layers as shown in Table \ref{MLP_creighton_Mine} without positional encoding. Moreover, the output layer is bounded by [-1, 5] (i.e., output $\times$ 3 $ + $ 2).

\section{NFs-Inv Results with Different Number of Hidden Layers}
\label{NFs-Inv with different number of hidden layers}

\begin{figure}
\centering
\noindent\includegraphics[width=0.8\textwidth]{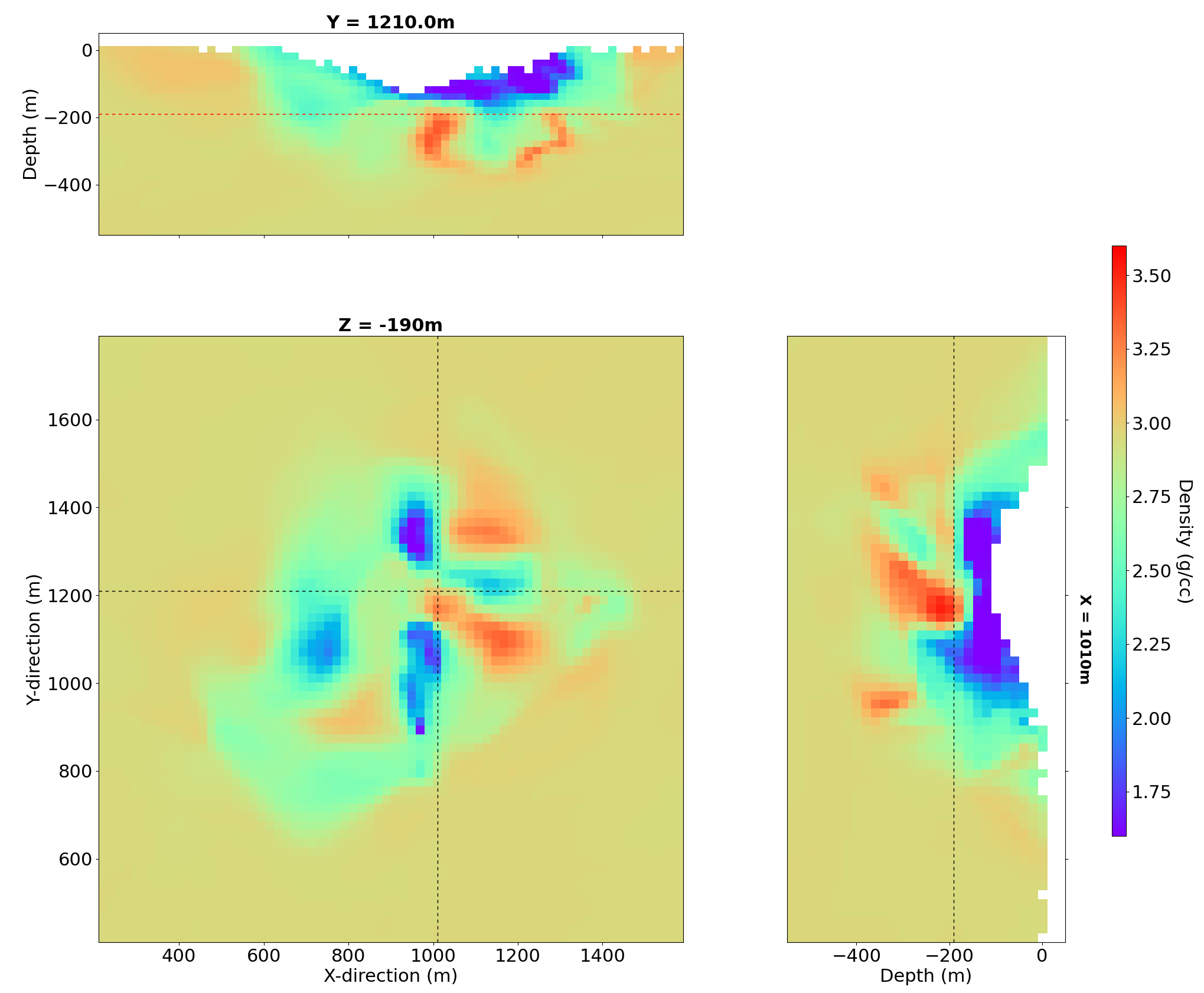}
\caption{The NFs-Inv result without positional encoding with an 8-layer MLP}
\label{no_PE_8_layers}
\end{figure}

In Figure \ref{no_PE_8_layers}, we present the NFs-Inv result without positional encoding with an 8-layer MLP.

In Table \ref{Creighton appendixB comparison}, we list the inversion performance on the Creighton Mine example for the network reparameterization methods that are not shown in Table \ref{Creighton Figure 1 comparison}.
\begin{table}[h!]
\caption{Inversion Performance on the Creighton Mine by TTL Methods}
\label{Creighton appendixB comparison}
\centering
\begin{tabular}{l c c c c c}
\hline
  & \shortstack{Input \\ dimensionality} & Model size & Data misfit & MSE $\downarrow$ & MAE $\downarrow$\\
\hline
   No PE (8 layers) & 3 & 272135 & 219 & 0.0027 & 0.0186 \\
   Basic PE (8 layers) & 6 & 272513 & 125 & 0.0027 & 0.0169 \\
   Linear PE (L = 8) & 48 & 277889 & 100 & 0.0032 &0.0226\\
   Linear PE (L = 16) & 96 & 284033 & 24 & 0.0051 &0.0231\\
   Gaussian PE ($\sigma$ = 0.5) & 256& 238593 & 439 & 0.0034 & 0.0245\\
   Gaussian PE ($\sigma$ = 1.0) & 256& 238593 & 164 & 0.0028 & 0.0192\\
   Gaussian PE ($\sigma$ = 2.0) & 256& 238593 & 67 & 0.0031 & 0.0217\\
\hline
\end{tabular}
\end{table}
\section{More Examples of Hessian Analysis}
\label{More Examples of Hessian Analysis}
In Section \ref{Effect of large learning rate on the training dynamics}, we present two inversion results for each survey method. Two-phase learning does not occur at only one learning rate; instead, it occurs over a range of large learning rates. To show that, we present additional inversion results, whose corresponding learning rate values are different from the ones shown in Section \ref{Effect of large learning rate on the training dynamics}, for each survey method. 

To find the eigenvalues, we adapt the SciPy implementation on the Implicitly Restarted Lanczos Method \cite{lehoucq1998arpack}. The corresponding codes can be found in the GitHub repository in the data availability section. 

\begin{figure}
\centering
\noindent\includegraphics[width=\textwidth]{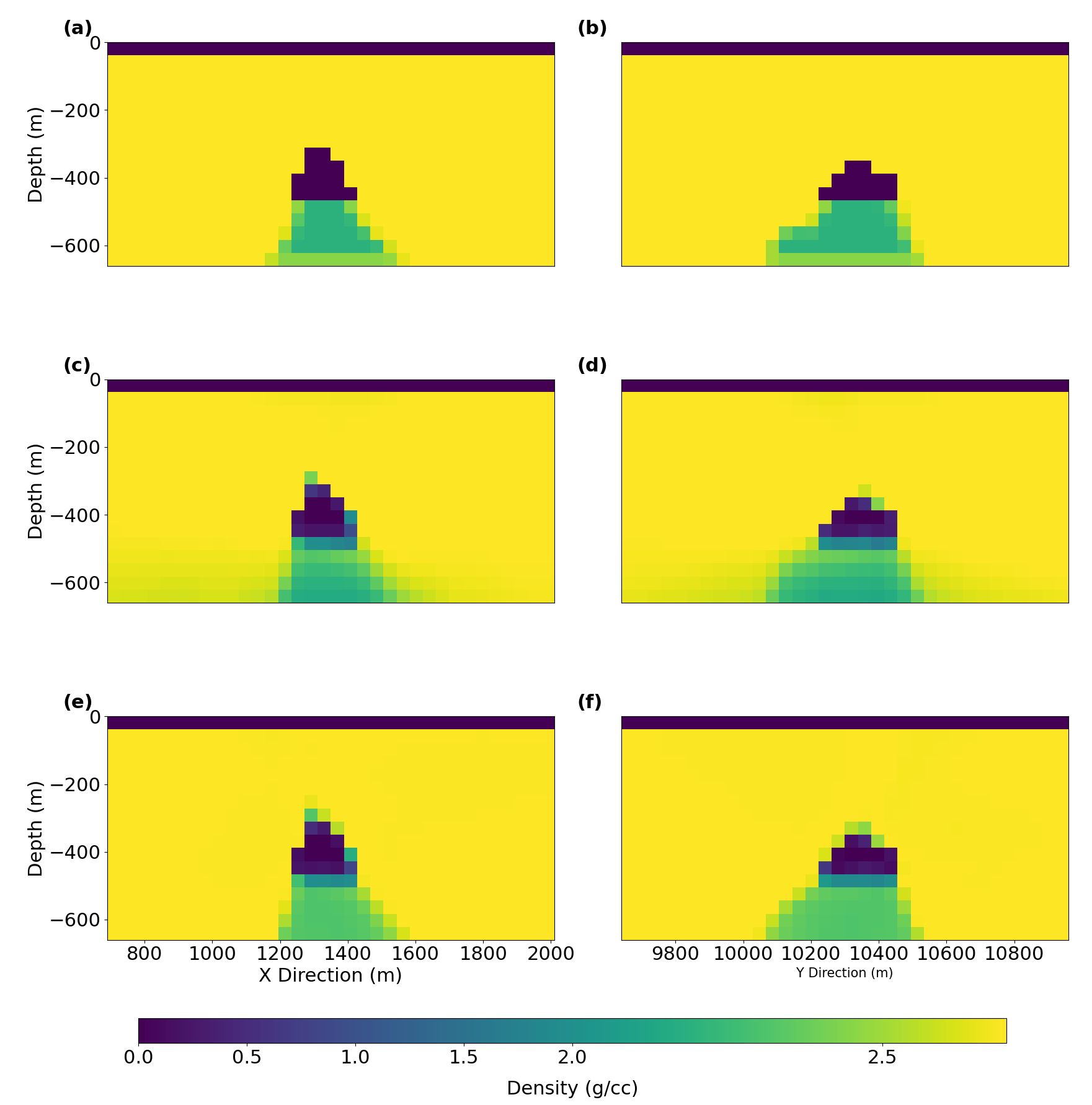}
\caption{The 2D slices of the 3D muon tomography inversion results using NFs-Inv without any explicit regularization. (a, b): The 2D slices of the true simplified Block Cave model at (Y = 10300.0 m and X = 1350.0 m); (c, d): The 2D slices of the NFs-Inv inversion result from a learning rate of 0.0002; (e, f): The 2D slices of the NFs-Inv inversion result from a learning rate of 0.002. The experiment settings, such as neural network architecture and initialization, for generating (c, d) and (e, f) are exactly the same except for the learning rate value.}
\label{Figure_AC_1}
\end{figure}

\begin{figure}
\centering
\noindent\includegraphics[width=\textwidth]{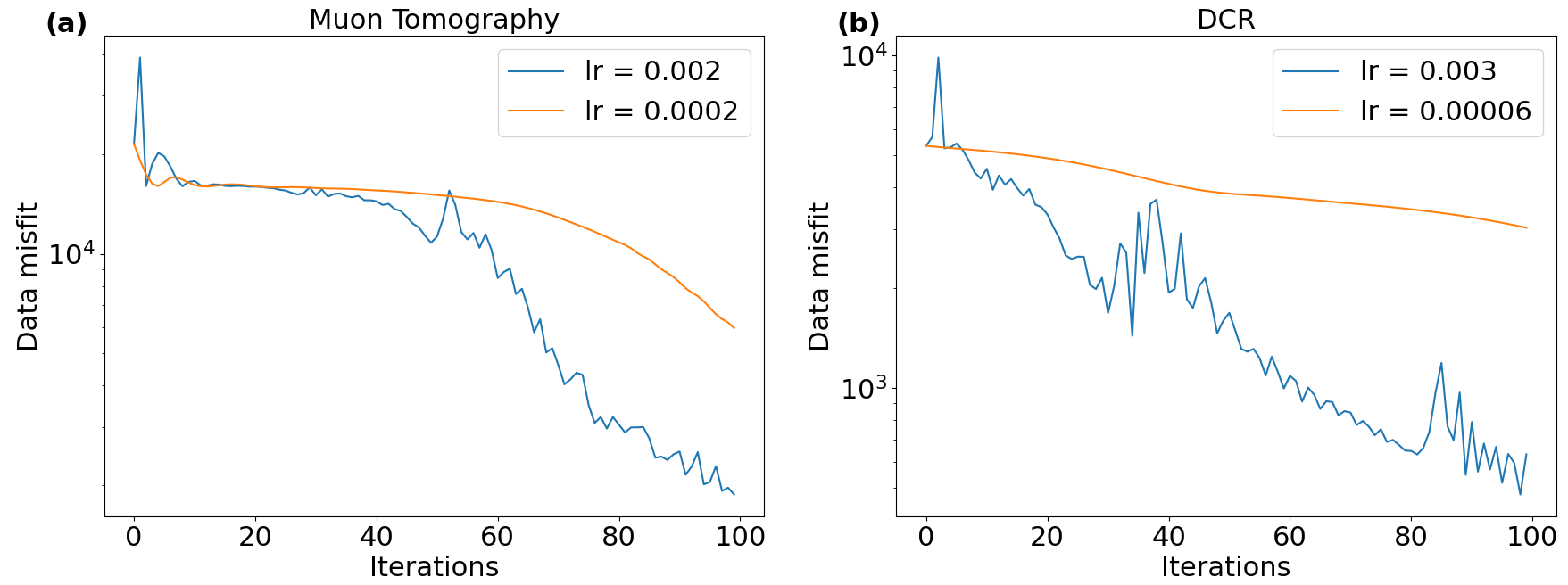}
\caption{The catapult phenomenon at the beginning of learning. (a): The loss curve of the first 100 iterations for the 3D muon tomography inversion on the simplified Block Cave example with learning rate 0.002 or 0.0002; (b): The loss curves of the first 100 iterations for the 2D DCR inversion with learning rate 0.003 or 0.00006.}
\label{Figure_AC_2_4}
\end{figure}

For the 3D muon tomography inversion, the inversion results with learning rates 0.0002 and 0.002 are shown in Figure \ref{Figure_AC_1} (c, d) and (e, f), respectively. We run 5000 and 1420 iterations for the cases with learning rates 0.0002 and 0.002, respectively, to make sure both optimization processes fit the data to the same degree (see Table \ref{sharp values AC}). The corresponding loss curve (first 100 iterations) can be found in Figure \ref{Figure_AC_2_4} (a).

\begin{figure}
\centering
\noindent\includegraphics[width=\textwidth]{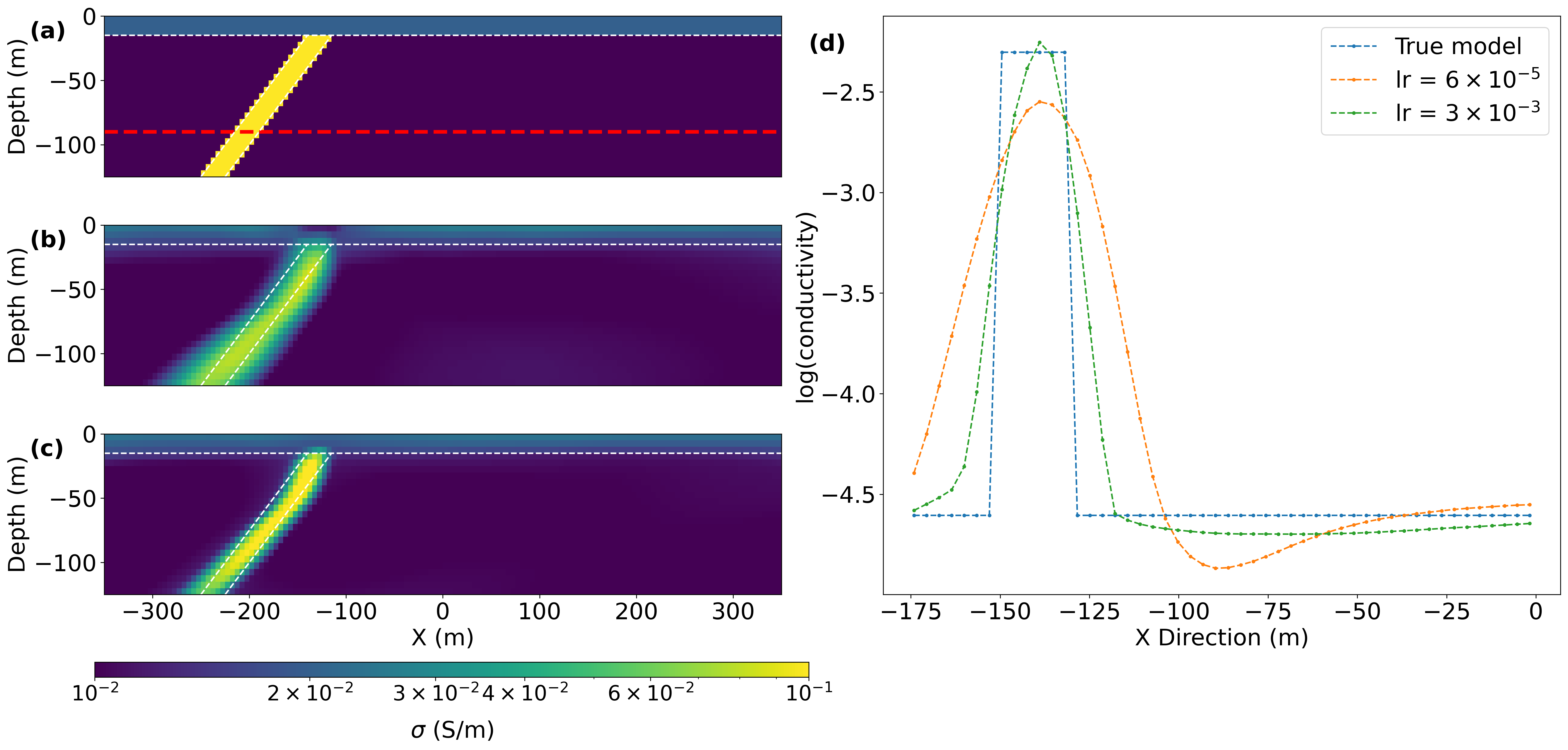}
\caption{The 1D curves and 2D plots of the 2D DCR inversion results using NFs-Inv without any explicit regularization. (a): The true model; (b): The NFs-Inv inversion result with learning rate 0.00006; (c): The NFs-Inv inversion result with learning rate 0.003; (d): The 1D curve of the NFs-Inv inversion results along the red line shown in (a). The experiment settings, such as neural network architecture and initialization for generating (b) and (c), are exactly the same except for the learning rate value.}
\label{Figure_AC_3}
\end{figure}

For the 2D direct current resistivity inversion, the inversion results with learning rates 0.00006 and 0.003 are shown in Figure \ref{Figure_AC_3} (b) and (c), respectively. We run 2000 and 400 iterations for the cases with learning rates 0.00006 and 0.003, respectively, to make sure both optimization processes fit the data to the same degree (see Table \ref{sharp values AC}). The corresponding loss curve (first 100 iterations) can be found in Figure \ref{Figure_AC_2_4} (b).

\begin{table}[h!]
\caption{Data Misfit, Sharpness, Cosine Similarity, and Total Variation of the Inverted Density/Conductivity Models With Different Learning Rates}
\label{sharp values AC}
\centering
\begin{tabular}{l c c c c c c c}
\hline
Case  & Learning rate & Data misfit &MSE $\downarrow$& MAE$\downarrow$&Sharpness & Similarity&Total variation\\
\hline
   Block Cave  &  2e-3  & 19 & 0.0005&0.0102&4.667$\times 10^6$ & 0.8747 & 8020\\
   Block Cave  &  2e-4  & 22 & 0.0015&0.0271&1.869 $\times 10^7$ & 0.9396 & 8283\\
   DCR  & 3e-3 & 156 &  0.0606&  0.1533& 1.118$\times 10^6$ &  0.8847 & 448.50\\
   DCR  & 6e-5 & 154 &  0.1512& 0.2402& 4.972$\times 10^7$ &  0.9697 & 543.74\\
\hline
\end{tabular}
\end{table}

From Table \ref{sharp values AC}, we conclude that the values of the sharpness, cosine similarity, and total variation are consistent with the conclusion made in Section \ref{Effect of large learning rate on the training dynamics}.


\section{More Examples of Loss Curves of the Inversions}
\label{More Loss Curves of the Inversions}
\begin{figure}
\centering
\noindent\includegraphics[width=1.0\textwidth]{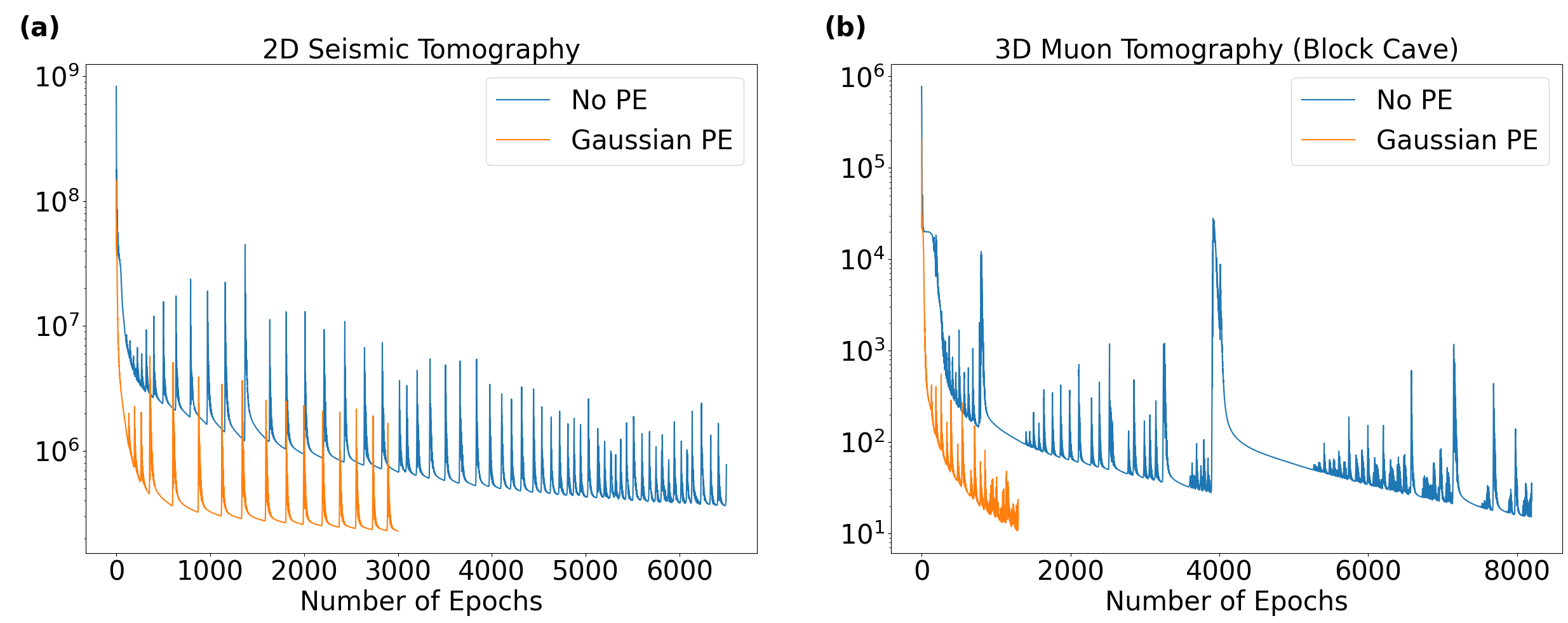}
\caption{The loss curves of the inversions with different positional encodings. (a): The loss curves for the 2D seismic tomography inversion for the cases without positional encoding and with the Gaussian positional encoding ($\sigma$ = 1.5). (b): The loss curves for the 3D muon tomography inversion (Example 1) for the cases without positional encoding and with the Gaussian positional encoding ($\sigma$ = 2.0).}
\label{Figure_AD_1}
\end{figure}

Adding positional encoding can speed up convergence by changing the loss landscape. This is also observed in many cases other than the ones shown in Figure \ref{loss_curve_pe}. In Figure \ref{Figure_AD_1}, we present the loss curve for the inversion examples shown in the 2D seismic tomography inversion and the Block Cave (Example 1) case.

For the seismic tomography example, we run 6500 and 3000 iterations for the inversion without positional encoding and with Gaussian positional encoding ($\sigma$ = 1.5), respectively. For the Block Cave example, we run 8200 and 1300 iterations for the inversion without positional encoding and with Gaussian positional encoding ($\sigma$ = 2.0), respectively.

\section{More Analysis on the Seismic Tomography example}
\label{More Analysis on the Seismic Tomography example}
In Section \ref{Positional encoding}, we present the seismic tomography inversion results with different positional encoding. In Table \ref{Seismic table}, we present the evaluation metrics for these cases. 

\begin{table}[h]
\caption{Inversion Performance on the Block Cave Example by TTL Methods}
\label{Seismic table}
\centering
\begin{tabular}{l c c }
\hline
 & MSE $\downarrow$ & MAE $\downarrow$\\
\hline
   No PE   &  1.318&   0.751\\
   Gaussian PE ($\sigma$ = 0.5)  &  1.162& 0.716\\
   Gaussian PE ($\sigma$ = 1.5)  &  0.987&  0.652\\
\hline
\end{tabular}
\end{table}

\section*{Open Research Section}
\section*{Data Availability Statement}
The repository contains: The data, forward numerical modeling codes, and inversion algorithms used to reproduce the direct-current resistivity and seismic tomography results, the inversion algorithms used for the muon tomography examples, and the analysis codes (e.g., loss landscape visualization and Hessian calculation), will be made available upon publication. The forward simulation code for the 3D muon tomography example belongs to Ideon and is not publicly available, but is described in \citeA{doi:https://doi.org/10.1002/9781119722748.ch16}. We are working on permissions to share the Creighton Mine model and the Block Caving model. 
\section*{Conflict of Interest disclosure}
The authors declare there are no conflicts of interest for this manuscript.

\acknowledgments
We gratefully acknowledge Patrick Belliveau, Kamran Karimi, and Nigel Phillips from Ideon Technologies for their valuable support on the muon tomography methods, including providing the forward-modelling codes for muon tomography, synthetic models for the two muon tomography examples, and demonstration codes for conventional muon tomography inversion. The block caving model was developed based on conversations between Ideon Technologies with Tony Diering. We are also grateful to Vale Base Metals for permission to publish the Creighton Mine example. This work was supported by the Mitacs Accelerate program through Project IT39167.
\bibliography{reference}

\begin{thebibliography}{}

\bibitem [\protect \citeauthoryear {%
Astic%
, Heagy%
\BCBL {}\ \BBA {} Oldenburg%
}{%
Astic%
\ \protect \BOthers {.}}{%
{\protect \APACyear {2021}}%
}]{%
Astic2021}
\APACinsertmetastar {%
Astic2021}%
\begin{APACrefauthors}%
Astic, T.%
, Heagy, L\BPBI J.%
\BCBL {}\ \BBA {} Oldenburg, D\BPBI W.%
\end{APACrefauthors}%
\unskip\
\newblock
\APACrefYearMonthDay{2021}{}{}.
\newblock
{\BBOQ}\APACrefatitle {Petrophysically and geologically guided multi-physics inversion using a dynamic Gaussian mixture model} {Petrophysically and geologically guided multi-physics inversion using a dynamic gaussian mixture model}.{\BBCQ}
\newblock
\APACjournalVolNumPages{Geophysical Journal International}{224}{1}{40--68}.
\newblock
\begin{APACrefDOI} \doi{10.1093/gji/ggaa378} \end{APACrefDOI}
\PrintBackRefs{\CurrentBib}

\bibitem [\protect \citeauthoryear {%
Beneventano%
, Pinto%
\BCBL {}\ \BBA {} Poggio%
}{%
Beneventano%
\ \protect \BOthers {.}}{%
{\protect \APACyear {2024}}%
}]{%
beneventano2024neuralnetworkslearnsupport}
\APACinsertmetastar {%
beneventano2024neuralnetworkslearnsupport}%
\begin{APACrefauthors}%
Beneventano, P.%
, Pinto, A.%
\BCBL {}\ \BBA {} Poggio, T.%
\end{APACrefauthors}%
\unskip\
\newblock
\APACrefYearMonthDay{2024}{}{}.
\newblock
\APACrefbtitle {How Neural Networks Learn the Support is an Implicit Regularization Effect of SGD.} {How neural networks learn the support is an implicit regularization effect of sgd.}
\newblock
\begin{APACrefURL} \url{https://arxiv.org/abs/2406.11110} \end{APACrefURL}
\PrintBackRefs{\CurrentBib}

\bibitem [\protect \citeauthoryear {%
Butler%
}{%
Butler%
}{%
{\protect \APACyear {2005}}%
}]{%
ref25}
\APACinsertmetastar {%
ref25}%
\begin{APACrefauthors}%
Butler, D\BPBI K.%
\end{APACrefauthors}%
\ (\BED).
\unskip\
\newblock
\APACrefYear{2005}.
\newblock
\APACrefbtitle {Near-Surface Geophysics} {Near-surface geophysics}.
\newblock
\APACaddressPublisher{}{Society of Exploration Geophysicists}.
\newblock
\begin{APACrefDOI} \doi{10.1190/1.9781560801719} \end{APACrefDOI}
\PrintBackRefs{\CurrentBib}

\bibitem [\protect \citeauthoryear {%
Chaudhari%
\ \protect \BOthers {.}}{%
Chaudhari%
\ \protect \BOthers {.}}{%
{\protect \APACyear {2017}}%
}]{%
chaudhari2017entropysgdbiasinggradientdescent}
\APACinsertmetastar {%
chaudhari2017entropysgdbiasinggradientdescent}%
\begin{APACrefauthors}%
Chaudhari, P.%
, Choromanska, A.%
, Soatto, S.%
, LeCun, Y.%
, Baldassi, C.%
, Borgs, C.%
\BDBL {}Zecchina, R.%
\end{APACrefauthors}%
\unskip\
\newblock
\APACrefYearMonthDay{2017}{}{}.
\newblock
\APACrefbtitle {Entropy-SGD: Biasing Gradient Descent Into Wide Valleys.} {Entropy-sgd: Biasing gradient descent into wide valleys.}
\newblock
\begin{APACrefURL} \url{https://arxiv.org/abs/1611.01838} \end{APACrefURL}
\PrintBackRefs{\CurrentBib}

\bibitem [\protect \citeauthoryear {%
Cockett%
, Kang%
, Heagy%
, Pidlisecky%
\BCBL {}\ \BBA {} Oldenburg%
}{%
Cockett%
\ \protect \BOthers {.}}{%
{\protect \APACyear {2015}}%
}]{%
COCKETT2015142}
\APACinsertmetastar {%
COCKETT2015142}%
\begin{APACrefauthors}%
Cockett, R.%
, Kang, S.%
, Heagy, L\BPBI J.%
, Pidlisecky, A.%
\BCBL {}\ \BBA {} Oldenburg, D\BPBI W.%
\end{APACrefauthors}%
\unskip\
\newblock
\APACrefYearMonthDay{2015}{}{}.
\newblock
{\BBOQ}\APACrefatitle {SimPEG: An open source framework for simulation and gradient based parameter estimation in geophysical applications} {Simpeg: An open source framework for simulation and gradient based parameter estimation in geophysical applications}.{\BBCQ}
\newblock
\APACjournalVolNumPages{Computers \& Geosciences}{85}{}{142-154}.
\newblock
\begin{APACrefURL} \url{https://www.sciencedirect.com/science/article/pii/S009830041530056X} \end{APACrefURL}
\newblock
\begin{APACrefDOI} \doi{https://doi.org/10.1016/j.cageo.2015.09.015} \end{APACrefDOI}
\PrintBackRefs{\CurrentBib}

\bibitem [\protect \citeauthoryear {%
Cohen%
, Kaur%
, Li%
, Kolter%
\BCBL {}\ \BBA {} Talwalkar%
}{%
Cohen%
\ \protect \BOthers {.}}{%
{\protect \APACyear {2022}}%
}]{%
cohen2022gradientdescentneuralnetworks}
\APACinsertmetastar {%
cohen2022gradientdescentneuralnetworks}%
\begin{APACrefauthors}%
Cohen, J\BPBI M.%
, Kaur, S.%
, Li, Y.%
, Kolter, J\BPBI Z.%
\BCBL {}\ \BBA {} Talwalkar, A.%
\end{APACrefauthors}%
\unskip\
\newblock
\APACrefYearMonthDay{2022}{}{}.
\newblock
\APACrefbtitle {Gradient Descent on Neural Networks Typically Occurs at the Edge of Stability.} {Gradient descent on neural networks typically occurs at the edge of stability.}
\newblock
\begin{APACrefURL} \url{https://arxiv.org/abs/2103.00065} \end{APACrefURL}
\PrintBackRefs{\CurrentBib}

\bibitem [\protect \citeauthoryear {%
Constable%
, Parker%
\BCBL {}\ \BBA {} Constable%
}{%
Constable%
\ \protect \BOthers {.}}{%
{\protect \APACyear {1987}}%
}]{%
constable1987occam}
\APACinsertmetastar {%
constable1987occam}%
\begin{APACrefauthors}%
Constable, S\BPBI C.%
, Parker, R\BPBI L.%
\BCBL {}\ \BBA {} Constable, C\BPBI G.%
\end{APACrefauthors}%
\unskip\
\newblock
\APACrefYearMonthDay{1987}{}{}.
\newblock
{\BBOQ}\APACrefatitle {Occam's inversion: {A} practical algorithm for generating smooth models from electromagnetic sounding data} {Occam's inversion: {A} practical algorithm for generating smooth models from electromagnetic sounding data}.{\BBCQ}
\newblock
\APACjournalVolNumPages{Geophysics}{52}{3}{289--300}.
\newblock
\begin{APACrefDOI} \doi{10.1190/1.1442303} \end{APACrefDOI}
\PrintBackRefs{\CurrentBib}

\bibitem [\protect \citeauthoryear {%
Dinh%
, Pascanu%
, Bengio%
\BCBL {}\ \BBA {} Bengio%
}{%
Dinh%
\ \protect \BOthers {.}}{%
{\protect \APACyear {2017}}%
}]{%
dinh2017sharpminimageneralizedeep}
\APACinsertmetastar {%
dinh2017sharpminimageneralizedeep}%
\begin{APACrefauthors}%
Dinh, L.%
, Pascanu, R.%
, Bengio, S.%
\BCBL {}\ \BBA {} Bengio, Y.%
\end{APACrefauthors}%
\unskip\
\newblock
\APACrefYearMonthDay{2017}{}{}.
\newblock
\APACrefbtitle {Sharp Minima Can Generalize For Deep Nets.} {Sharp minima can generalize for deep nets.}
\newblock
\begin{APACrefURL} \url{https://arxiv.org/abs/1703.04933} \end{APACrefURL}
\PrintBackRefs{\CurrentBib}

\bibitem [\protect \citeauthoryear {%
Dziugaite%
\ \BBA {} Roy%
}{%
Dziugaite%
\ \BBA {} Roy%
}{%
{\protect \APACyear {2017}}%
}]{%
dziugaite2017computingnonvacuousgeneralizationbounds}
\APACinsertmetastar {%
dziugaite2017computingnonvacuousgeneralizationbounds}%
\begin{APACrefauthors}%
Dziugaite, G\BPBI K.%
\BCBT {}\ \BBA {} Roy, D\BPBI M.%
\end{APACrefauthors}%
\unskip\
\newblock
\APACrefYearMonthDay{2017}{}{}.
\newblock
\APACrefbtitle {Computing Nonvacuous Generalization Bounds for Deep (Stochastic) Neural Networks with Many More Parameters than Training Data.} {Computing nonvacuous generalization bounds for deep (stochastic) neural networks with many more parameters than training data.}
\newblock
\begin{APACrefURL} \url{https://arxiv.org/abs/1703.11008} \end{APACrefURL}
\PrintBackRefs{\CurrentBib}

\bibitem [\protect \citeauthoryear {%
Efron%
, Hastie%
, Johnstone%
\BCBL {}\ \BBA {} Tibshirani%
}{%
Efron%
\ \protect \BOthers {.}}{%
{\protect \APACyear {2004}}%
}]{%
Efron_2004}
\APACinsertmetastar {%
Efron_2004}%
\begin{APACrefauthors}%
Efron, B.%
, Hastie, T.%
, Johnstone, I.%
\BCBL {}\ \BBA {} Tibshirani, R.%
\end{APACrefauthors}%
\unskip\
\newblock
\APACrefYearMonthDay{2004}{{\APACmonth{04}}}{}.
\newblock
{\BBOQ}\APACrefatitle {Least angle regression} {Least angle regression}.{\BBCQ}
\newblock
\APACjournalVolNumPages{The Annals of Statistics}{32}{2}{}.
\newblock
\begin{APACrefURL} \url{http://dx.doi.org/10.1214/009053604000000067} \end{APACrefURL}
\newblock
\begin{APACrefDOI} \doi{10.1214/009053604000000067} \end{APACrefDOI}
\PrintBackRefs{\CurrentBib}

\bibitem [\protect \citeauthoryear {%
Fournier%
\ \BBA {} Oldenburg%
}{%
Fournier%
\ \BBA {} Oldenburg%
}{%
{\protect \APACyear {2019}}%
}]{%
ref21}
\APACinsertmetastar {%
ref21}%
\begin{APACrefauthors}%
Fournier, D.%
\BCBT {}\ \BBA {} Oldenburg, D.%
\end{APACrefauthors}%
\unskip\
\newblock
\APACrefYearMonthDay{2019}{07}{}.
\newblock
{\BBOQ}\APACrefatitle {Inversion using spatially variable mixed p norms} {Inversion using spatially variable mixed p norms}.{\BBCQ}
\newblock
\APACjournalVolNumPages{Geophysical Journal International}{218}{}{268-282}.
\newblock
\begin{APACrefDOI} \doi{10.1093/gji/ggz156} \end{APACrefDOI}
\PrintBackRefs{\CurrentBib}

\bibitem [\protect \citeauthoryear {%
Goodfellow%
, Bengio%
\BCBL {}\ \BBA {} Courville%
}{%
Goodfellow%
\ \protect \BOthers {.}}{%
{\protect \APACyear {2016}}%
}]{%
goodfellow2016deep}
\APACinsertmetastar {%
goodfellow2016deep}%
\begin{APACrefauthors}%
Goodfellow, I.%
, Bengio, Y.%
\BCBL {}\ \BBA {} Courville, A.%
\end{APACrefauthors}%
\unskip\
\newblock
\APACrefYear{2016}.
\newblock
\APACrefbtitle {Deep Learning} {Deep learning}.
\newblock
\APACaddressPublisher{Cambridge, MA}{MIT Press}.
\newblock
\begin{APACrefURL} \url{https://www.deeplearningbook.org} \end{APACrefURL}
\PrintBackRefs{\CurrentBib}

\bibitem [\protect \citeauthoryear {%
Gunasekar%
, Lee%
, Soudry%
\BCBL {}\ \BBA {} Srebro%
}{%
Gunasekar%
\ \protect \BOthers {.}}{%
{\protect \APACyear {2020}}%
}]{%
gunasekar2020characterizingimplicitbiasterms}
\APACinsertmetastar {%
gunasekar2020characterizingimplicitbiasterms}%
\begin{APACrefauthors}%
Gunasekar, S.%
, Lee, J.%
, Soudry, D.%
\BCBL {}\ \BBA {} Srebro, N.%
\end{APACrefauthors}%
\unskip\
\newblock
\APACrefYearMonthDay{2020}{}{}.
\newblock
\APACrefbtitle {Characterizing Implicit Bias in Terms of Optimization Geometry.} {Characterizing implicit bias in terms of optimization geometry.}
\newblock
\begin{APACrefURL} \url{https://arxiv.org/abs/1802.08246} \end{APACrefURL}
\PrintBackRefs{\CurrentBib}

\bibitem [\protect \citeauthoryear {%
Haber%
, Ascher%
\BCBL {}\ \BBA {} Oldenburg%
}{%
Haber%
\ \protect \BOthers {.}}{%
{\protect \APACyear {2000}}%
}]{%
Haber2000}
\APACinsertmetastar {%
Haber2000}%
\begin{APACrefauthors}%
Haber, E.%
, Ascher, U\BPBI M.%
\BCBL {}\ \BBA {} Oldenburg, D.%
\end{APACrefauthors}%
\unskip\
\newblock
\APACrefYearMonthDay{2000}{}{}.
\newblock
{\BBOQ}\APACrefatitle {On Optimization Techniques for Solving Nonlinear Inverse Problems} {On optimization techniques for solving nonlinear inverse problems}.{\BBCQ}
\newblock
\APACjournalVolNumPages{Inverse Problems}{16}{5}{1263--1280}.
\newblock
\begin{APACrefURL} \url{https://doi.org/10.1088/0266-5611/16/5/309} \end{APACrefURL}
\newblock
\begin{APACrefDOI} \doi{10.1088/0266-5611/16/5/309} \end{APACrefDOI}
\PrintBackRefs{\CurrentBib}

\bibitem [\protect \citeauthoryear {%
Huang%
, Wang%
, Tao%
\BCBL {}\ \BBA {} Zhao%
}{%
Huang%
\ \protect \BOthers {.}}{%
{\protect \APACyear {2020}}%
}]{%
huang2020deepresidualnetworksgeneralize}
\APACinsertmetastar {%
huang2020deepresidualnetworksgeneralize}%
\begin{APACrefauthors}%
Huang, K.%
, Wang, Y.%
, Tao, M.%
\BCBL {}\ \BBA {} Zhao, T.%
\end{APACrefauthors}%
\unskip\
\newblock
\APACrefYearMonthDay{2020}{}{}.
\newblock
\APACrefbtitle {Why Do Deep Residual Networks Generalize Better than Deep Feedforward Networks? -- A Neural Tangent Kernel Perspective.} {Why do deep residual networks generalize better than deep feedforward networks? -- a neural tangent kernel perspective.}
\newblock
\begin{APACrefURL} \url{https://arxiv.org/abs/2002.06262} \end{APACrefURL}
\PrintBackRefs{\CurrentBib}

\bibitem [\protect \citeauthoryear {%
Huitzil%
, Morzfeld%
\BCBL {}\ \BBA {} Constable%
}{%
Huitzil%
\ \protect \BOthers {.}}{%
{\protect \APACyear {2025}}%
}]{%
Huitzil2025RamBO}
\APACinsertmetastar {%
Huitzil2025RamBO}%
\begin{APACrefauthors}%
Huitzil, E\BPBI V.%
, Morzfeld, M.%
\BCBL {}\ \BBA {} Constable, S.%
\end{APACrefauthors}%
\unskip\
\newblock
\APACrefYearMonthDay{2025}{April}{}.
\newblock
{\BBOQ}\APACrefatitle {RamBO: randomized blocky Occam, a practical algorithm for generating blocky models and associated uncertainties} {Rambo: randomized blocky occam, a practical algorithm for generating blocky models and associated uncertainties}.{\BBCQ}
\newblock
\APACjournalVolNumPages{Geophysical Journal International}{241}{1}{567--579}.
\newblock
\begin{APACrefURL} \url{https://academic.oup.com/gji/article/241/1/567/8011546} \end{APACrefURL}
\newblock
\begin{APACrefDOI} \doi{10.1093/gji/ggaf055} \end{APACrefDOI}
\PrintBackRefs{\CurrentBib}

\bibitem [\protect \citeauthoryear {%
{Ideon Technologies}%
}{%
{Ideon Technologies}%
}{%
{\protect \APACyear {2026}}%
}]{%
ideonTechnologies2026Creighton}
\APACinsertmetastar {%
ideonTechnologies2026Creighton}%
\begin{APACrefauthors}%
{Ideon Technologies}.%
\end{APACrefauthors}%
\unskip\
\newblock
\APACrefYearMonthDay{2026}{}{}.
\newblock
\APACrefbtitle {{Muon Tomography for Mapping Voids and Remnant Mineralization}.} {{Muon Tomography for Mapping Voids and Remnant Mineralization}.}
\newblock
\APAChowpublished {Case study}.
\newblock
\begin{APACrefURL} \url{https://ideon.ai/wp-content/uploads/2026/04/Case-Study-Vale-Base-Metals-Creighton-FINAL.pdf} \end{APACrefURL}
\newblock
\APACrefnote{Vale Base Metals, Creighton Mine}
\PrintBackRefs{\CurrentBib}

\bibitem [\protect \citeauthoryear {%
Jacot%
, Gabriel%
\BCBL {}\ \BBA {} Hongler%
}{%
Jacot%
\ \protect \BOthers {.}}{%
{\protect \APACyear {2018}}%
}]{%
NEURIPS2018_5a4be1fa}
\APACinsertmetastar {%
NEURIPS2018_5a4be1fa}%
\begin{APACrefauthors}%
Jacot, A.%
, Gabriel, F.%
\BCBL {}\ \BBA {} Hongler, C.%
\end{APACrefauthors}%
\unskip\
\newblock
\APACrefYearMonthDay{2018}{}{}.
\newblock
{\BBOQ}\APACrefatitle {Neural Tangent Kernel: Convergence and Generalization in Neural Networks} {Neural tangent kernel: Convergence and generalization in neural networks}.{\BBCQ}
\newblock
\BIn{} S.~Bengio, H.~Wallach, H.~Larochelle, K.~Grauman, N.~Cesa-Bianchi\BCBL {}\ \BBA {} R.~Garnett\ (\BEDS), \APACrefbtitle {Advances in Neural Information Processing Systems} {Advances in neural information processing systems}\ (\BVOL~31).
\newblock
\APACaddressPublisher{}{Curran Associates, Inc.}
\newblock
\begin{APACrefURL} \url{https://proceedings.neurips.cc/paper_files/paper/2018/file/5a4be1fa34e62bb8a6ec6b91d2462f5a-Paper.pdf} \end{APACrefURL}
\PrintBackRefs{\CurrentBib}

\bibitem [\protect \citeauthoryear {%
Jia%
, Sun%
, Du%
\BCBL {}\ \BBA {} Lin%
}{%
Jia%
\ \protect \BOthers {.}}{%
{\protect \APACyear {2025}}%
}]{%
10978066}
\APACinsertmetastar {%
10978066}%
\begin{APACrefauthors}%
Jia, A.%
, Sun, J.%
, Du, B.%
\BCBL {}\ \BBA {} Lin, Y.%
\end{APACrefauthors}%
\unskip\
\newblock
\APACrefYearMonthDay{2025}{}{}.
\newblock
{\BBOQ}\APACrefatitle {Seismic Full Waveform Inversion With Uncertainty Analysis Using Unsupervised Variational Deep Learning} {Seismic full waveform inversion with uncertainty analysis using unsupervised variational deep learning}.{\BBCQ}
\newblock
\APACjournalVolNumPages{IEEE Transactions on Geoscience and Remote Sensing}{63}{}{1-16}.
\newblock
\begin{APACrefDOI} \doi{10.1109/TGRS.2025.3564647} \end{APACrefDOI}
\PrintBackRefs{\CurrentBib}

\bibitem [\protect \citeauthoryear {%
Kalita%
}{%
Kalita%
}{%
{\protect \APACyear {2023}}%
}]{%
kalita2023machine}
\APACinsertmetastar {%
kalita2023machine}%
\begin{APACrefauthors}%
Kalita, J\BPBI K.%
\end{APACrefauthors}%
\unskip\
\newblock
\APACrefYear{2023}.
\newblock
\APACrefbtitle {Machine Learning: Theory and Practice} {Machine learning: Theory and practice}.
\newblock
\APACaddressPublisher{Boca Raton, FL}{CRC Press / Taylor \& Francis Group}.
\newblock
\begin{APACrefDOI} \doi{10.1201/9781003002611} \end{APACrefDOI}
\PrintBackRefs{\CurrentBib}

\bibitem [\protect \citeauthoryear {%
Keskar%
, Mudigere%
, Nocedal%
, Smelyanskiy%
\BCBL {}\ \BBA {} Tang%
}{%
Keskar%
\ \protect \BOthers {.}}{%
{\protect \APACyear {2017}}%
}]{%
keskar2017largebatchtrainingdeeplearning}
\APACinsertmetastar {%
keskar2017largebatchtrainingdeeplearning}%
\begin{APACrefauthors}%
Keskar, N\BPBI S.%
, Mudigere, D.%
, Nocedal, J.%
, Smelyanskiy, M.%
\BCBL {}\ \BBA {} Tang, P\BPBI T\BPBI P.%
\end{APACrefauthors}%
\unskip\
\newblock
\APACrefYearMonthDay{2017}{}{}.
\newblock
\APACrefbtitle {On Large-Batch Training for Deep Learning: Generalization Gap and Sharp Minima.} {On large-batch training for deep learning: Generalization gap and sharp minima.}
\newblock
\begin{APACrefURL} \url{https://arxiv.org/abs/1609.04836} \end{APACrefURL}
\PrintBackRefs{\CurrentBib}

\bibitem [\protect \citeauthoryear {%
Kingma%
\ \BBA {} Ba%
}{%
Kingma%
\ \BBA {} Ba%
}{%
{\protect \APACyear {2017}}%
}]{%
kingma2017adammethodstochasticoptimization}
\APACinsertmetastar {%
kingma2017adammethodstochasticoptimization}%
\begin{APACrefauthors}%
Kingma, D\BPBI P.%
\BCBT {}\ \BBA {} Ba, J.%
\end{APACrefauthors}%
\unskip\
\newblock
\APACrefYearMonthDay{2017}{}{}.
\newblock
\APACrefbtitle {Adam: A Method for Stochastic Optimization.} {Adam: A method for stochastic optimization.}
\newblock
\begin{APACrefURL} \url{https://arxiv.org/abs/1412.6980} \end{APACrefURL}
\PrintBackRefs{\CurrentBib}

\bibitem [\protect \citeauthoryear {%
Lehoucq%
, Sorensen%
\BCBL {}\ \BBA {} Yang%
}{%
Lehoucq%
\ \protect \BOthers {.}}{%
{\protect \APACyear {1998}}%
}]{%
lehoucq1998arpack}
\APACinsertmetastar {%
lehoucq1998arpack}%
\begin{APACrefauthors}%
Lehoucq, R\BPBI B.%
, Sorensen, D\BPBI C.%
\BCBL {}\ \BBA {} Yang, C.%
\end{APACrefauthors}%
\unskip\
\newblock
\APACrefYear{1998}.
\newblock
\APACrefbtitle {{ARPACK Users' Guide}: Solution of Large Scale Eigenvalue Problems by Implicitly Restarted Arnoldi Methods} {{ARPACK Users' Guide}: Solution of large scale eigenvalue problems by implicitly restarted arnoldi methods}.
\newblock
\APACaddressPublisher{Philadelphia, PA}{SIAM}.
\PrintBackRefs{\CurrentBib}

\bibitem [\protect \citeauthoryear {%
H.~Li%
, Xu%
, Taylor%
, Studer%
\BCBL {}\ \BBA {} Goldstein%
}{%
H.~Li%
\ \protect \BOthers {.}}{%
{\protect \APACyear {2018}}%
}]{%
li2018visualizinglosslandscapeneural}
\APACinsertmetastar {%
li2018visualizinglosslandscapeneural}%
\begin{APACrefauthors}%
Li, H.%
, Xu, Z.%
, Taylor, G.%
, Studer, C.%
\BCBL {}\ \BBA {} Goldstein, T.%
\end{APACrefauthors}%
\unskip\
\newblock
\APACrefYearMonthDay{2018}{}{}.
\newblock
\APACrefbtitle {Visualizing the Loss Landscape of Neural Nets.} {Visualizing the loss landscape of neural nets.}
\newblock
\begin{APACrefURL} \url{https://arxiv.org/abs/1712.09913} \end{APACrefURL}
\PrintBackRefs{\CurrentBib}

\bibitem [\protect \citeauthoryear {%
X.~Li%
, Zhao%
\BCBL {}\ \BBA {} Zhou%
}{%
X.~Li%
\ \protect \BOthers {.}}{%
{\protect \APACyear {2026}}%
}]{%
LI2026106082}
\APACinsertmetastar {%
LI2026106082}%
\begin{APACrefauthors}%
Li, X.%
, Zhao, J.%
\BCBL {}\ \BBA {} Zhou, S.%
\end{APACrefauthors}%
\unskip\
\newblock
\APACrefYearMonthDay{2026}{}{}.
\newblock
{\BBOQ}\APACrefatitle {Implicit neural representations for 3D gravity inversion} {Implicit neural representations for 3d gravity inversion}.{\BBCQ}
\newblock
\APACjournalVolNumPages{Computers \& Geosciences}{208}{}{106082}.
\newblock
\begin{APACrefURL} \url{https://www.sciencedirect.com/science/article/pii/S0098300425002328} \end{APACrefURL}
\newblock
\begin{APACrefDOI} \doi{https://doi.org/10.1016/j.cageo.2025.106082} \end{APACrefDOI}
\PrintBackRefs{\CurrentBib}

\bibitem [\protect \citeauthoryear {%
Liu%
, Vashisth%
, Grana%
\BCBL {}\ \BBA {} Mukerji%
}{%
Liu%
\ \protect \BOthers {.}}{%
{\protect \APACyear {2023}}%
}]{%
Liu2023JointInversionPINN}
\APACinsertmetastar {%
Liu2023JointInversionPINN}%
\begin{APACrefauthors}%
Liu, M.%
, Vashisth, D.%
, Grana, D.%
\BCBL {}\ \BBA {} Mukerji, T.%
\end{APACrefauthors}%
\unskip\
\newblock
\APACrefYearMonthDay{2023}{}{}.
\newblock
{\BBOQ}\APACrefatitle {Joint inversion of geophysical data for geologic carbon sequestration monitoring: A differentiable physics-informed neural network model} {Joint inversion of geophysical data for geologic carbon sequestration monitoring: A differentiable physics-informed neural network model}.{\BBCQ}
\newblock
\APACjournalVolNumPages{Journal of Geophysical Research: Solid Earth}{128}{3}{e2022JB025372}.
\newblock
\begin{APACrefURL} \url{https://doi.org/10.1029/2022JB025372} \end{APACrefURL}
\newblock
\begin{APACrefDOI} \doi{10.1029/2022JB025372} \end{APACrefDOI}
\PrintBackRefs{\CurrentBib}

\bibitem [\protect \citeauthoryear {%
Loshchilov%
\ \BBA {} Hutter%
}{%
Loshchilov%
\ \BBA {} Hutter%
}{%
{\protect \APACyear {2017}}%
}]{%
loshchilov2017sgdrstochasticgradientdescent}
\APACinsertmetastar {%
loshchilov2017sgdrstochasticgradientdescent}%
\begin{APACrefauthors}%
Loshchilov, I.%
\BCBT {}\ \BBA {} Hutter, F.%
\end{APACrefauthors}%
\unskip\
\newblock
\APACrefYearMonthDay{2017}{}{}.
\newblock
\APACrefbtitle {SGDR: Stochastic Gradient Descent with Warm Restarts.} {Sgdr: Stochastic gradient descent with warm restarts.}
\newblock
\begin{APACrefURL} \url{https://arxiv.org/abs/1608.03983} \end{APACrefURL}
\PrintBackRefs{\CurrentBib}

\bibitem [\protect \citeauthoryear {%
Mildenhall%
\ \protect \BOthers {.}}{%
Mildenhall%
\ \protect \BOthers {.}}{%
{\protect \APACyear {2020}}%
}]{%
mildenhall2020nerfrepresentingscenesneural}
\APACinsertmetastar {%
mildenhall2020nerfrepresentingscenesneural}%
\begin{APACrefauthors}%
Mildenhall, B.%
, Srinivasan, P\BPBI P.%
, Tancik, M.%
, Barron, J\BPBI T.%
, Ramamoorthi, R.%
\BCBL {}\ \BBA {} Ng, R.%
\end{APACrefauthors}%
\unskip\
\newblock
\APACrefYearMonthDay{2020}{}{}.
\newblock
\APACrefbtitle {NeRF: Representing Scenes as Neural Radiance Fields for View Synthesis.} {Nerf: Representing scenes as neural radiance fields for view synthesis.}
\newblock
\begin{APACrefURL} \url{https://arxiv.org/abs/2003.08934} \end{APACrefURL}
\PrintBackRefs{\CurrentBib}

\bibitem [\protect \citeauthoryear {%
Mildenhall%
\ \protect \BOthers {.}}{%
Mildenhall%
\ \protect \BOthers {.}}{%
{\protect \APACyear {2021}}%
}]{%
10.1145/3503250}
\APACinsertmetastar {%
10.1145/3503250}%
\begin{APACrefauthors}%
Mildenhall, B.%
, Srinivasan, P\BPBI P.%
, Tancik, M.%
, Barron, J\BPBI T.%
, Ramamoorthi, R.%
\BCBL {}\ \BBA {} Ng, R.%
\end{APACrefauthors}%
\unskip\
\newblock
\APACrefYearMonthDay{2021}{dec}{}.
\newblock
{\BBOQ}\APACrefatitle {NeRF: representing scenes as neural radiance fields for view synthesis} {Nerf: representing scenes as neural radiance fields for view synthesis}.{\BBCQ}
\newblock
\APACjournalVolNumPages{Commun. ACM}{65}{1}{99–106}.
\newblock
\begin{APACrefURL} \url{https://doi.org/10.1145/3503250} \end{APACrefURL}
\newblock
\begin{APACrefDOI} \doi{10.1145/3503250} \end{APACrefDOI}
\PrintBackRefs{\CurrentBib}

\bibitem [\protect \citeauthoryear {%
Mishra%
, Laaksonen%
, Kamm%
\BCBL {}\ \BBA {} Singh%
}{%
Mishra%
\ \protect \BOthers {.}}{%
{\protect \APACyear {2025}}%
}]{%
Mishra2025INRGravity}
\APACinsertmetastar {%
Mishra2025INRGravity}%
\begin{APACrefauthors}%
Mishra, P\BPBI K.%
, Laaksonen, S.%
, Kamm, J.%
\BCBL {}\ \BBA {} Singh, A.%
\end{APACrefauthors}%
\unskip\
\newblock
\APACrefYearMonthDay{2025}{}{}.
\newblock
{\BBOQ}\APACrefatitle {Three-dimensional inversion of gravity data using implicit neural representations and scientific machine learning} {Three-dimensional inversion of gravity data using implicit neural representations and scientific machine learning}.{\BBCQ}
\newblock
\APACjournalVolNumPages{Chinese Journal of Geophysics}{}{}{}.
\newblock
\begin{APACrefURL} \url{https://doi.org/10.6038/cjg2025S0563} \end{APACrefURL}
\newblock
\begin{APACrefDOI} \doi{10.6038/cjg2025S0563} \end{APACrefDOI}
\PrintBackRefs{\CurrentBib}

\bibitem [\protect \citeauthoryear {%
Montúfar%
, Pascanu%
, Cho%
\BCBL {}\ \BBA {} Bengio%
}{%
Montúfar%
\ \protect \BOthers {.}}{%
{\protect \APACyear {2014}}%
}]{%
montúfar2014numberlinearregionsdeep}
\APACinsertmetastar {%
montúfar2014numberlinearregionsdeep}%
\begin{APACrefauthors}%
Montúfar, G.%
, Pascanu, R.%
, Cho, K.%
\BCBL {}\ \BBA {} Bengio, Y.%
\end{APACrefauthors}%
\unskip\
\newblock
\APACrefYearMonthDay{2014}{}{}.
\newblock
\APACrefbtitle {On the Number of Linear Regions of Deep Neural Networks.} {On the number of linear regions of deep neural networks.}
\newblock
\begin{APACrefURL} \url{https://arxiv.org/abs/1402.1869} \end{APACrefURL}
\PrintBackRefs{\CurrentBib}

\bibitem [\protect \citeauthoryear {%
Nagamine%
, Iwasaki%
, Shimomura%
\BCBL {}\ \BBA {} Ishida%
}{%
Nagamine%
\ \protect \BOthers {.}}{%
{\protect \APACyear {1995}}%
}]{%
NAGAMINE1995585}
\APACinsertmetastar {%
NAGAMINE1995585}%
\begin{APACrefauthors}%
Nagamine, K.%
, Iwasaki, M.%
, Shimomura, K.%
\BCBL {}\ \BBA {} Ishida, K.%
\end{APACrefauthors}%
\unskip\
\newblock
\APACrefYearMonthDay{1995}{}{}.
\newblock
{\BBOQ}\APACrefatitle {Method of probing inner-structure of geophysical substance with the horizontal cosmic-ray muons and possible application to volcanic eruption prediction} {Method of probing inner-structure of geophysical substance with the horizontal cosmic-ray muons and possible application to volcanic eruption prediction}.{\BBCQ}
\newblock
\APACjournalVolNumPages{Nuclear Instruments and Methods in Physics Research Section A: Accelerators, Spectrometers, Detectors and Associated Equipment}{356}{2}{585-595}.
\newblock
\begin{APACrefURL} \url{https://www.sciencedirect.com/science/article/pii/0168900294011699} \end{APACrefURL}
\newblock
\begin{APACrefDOI} \doi{https://doi.org/10.1016/0168-9002(94)01169-9} \end{APACrefDOI}
\PrintBackRefs{\CurrentBib}

\bibitem [\protect \citeauthoryear {%
Neyshabur%
, Bhojanapalli%
, McAllester%
\BCBL {}\ \BBA {} Srebro%
}{%
Neyshabur%
\ \protect \BOthers {.}}{%
{\protect \APACyear {2017}}%
}]{%
neyshabur2017exploringgeneralizationdeeplearning}
\APACinsertmetastar {%
neyshabur2017exploringgeneralizationdeeplearning}%
\begin{APACrefauthors}%
Neyshabur, B.%
, Bhojanapalli, S.%
, McAllester, D.%
\BCBL {}\ \BBA {} Srebro, N.%
\end{APACrefauthors}%
\unskip\
\newblock
\APACrefYearMonthDay{2017}{}{}.
\newblock
\APACrefbtitle {Exploring Generalization in Deep Learning.} {Exploring generalization in deep learning.}
\newblock
\begin{APACrefURL} \url{https://arxiv.org/abs/1706.08947} \end{APACrefURL}
\PrintBackRefs{\CurrentBib}

\bibitem [\protect \citeauthoryear {%
Niu%
, Qu%
\BCBL {}\ \BBA {} Li%
}{%
Niu%
\ \protect \BOthers {.}}{%
{\protect \APACyear {2025}}%
}]{%
NiuPhysicsConstrained2025}
\APACinsertmetastar {%
NiuPhysicsConstrained2025}%
\begin{APACrefauthors}%
Niu, Y.%
, Qu, Y.%
\BCBL {}\ \BBA {} Li, Z.%
\end{APACrefauthors}%
\unskip\
\newblock
\APACrefYearMonthDay{2025}{}{}.
\newblock
{\BBOQ}\APACrefatitle {A physics-constrained autoencoder for full-waveform inversion using axial self-attention} {A physics-constrained autoencoder for full-waveform inversion using axial self-attention}.{\BBCQ}
\newblock
\APACjournalVolNumPages{Journal of Seismic Exploration}{}{}{}.
\newblock
\begin{APACrefURL} \url{https://doi.org/10.36922/JSE025480119} \end{APACrefURL}
\newblock
\begin{APACrefDOI} \doi{10.36922/JSE025480119} \end{APACrefDOI}
\PrintBackRefs{\CurrentBib}

\bibitem [\protect \citeauthoryear {%
Oldenburg%
\ \BBA {} Li%
}{%
Oldenburg%
\ \BBA {} Li%
}{%
{\protect \APACyear {2005}}%
}]{%
OldenburgandLi}
\APACinsertmetastar {%
OldenburgandLi}%
\begin{APACrefauthors}%
Oldenburg, D.%
\BCBT {}\ \BBA {} Li, Y.%
\end{APACrefauthors}%
\unskip\
\newblock
\APACrefYearMonthDay{2005}{03}{}.
\newblock
{\BBOQ}\APACrefatitle {5. Inversion for Applied Geophysics: A Tutorial} {5. inversion for applied geophysics: A tutorial}.{\BBCQ}
\newblock
\APACjournalVolNumPages{Near-surface Geophysics}{}{}{}.
\newblock
\begin{APACrefDOI} \doi{10.1190/1.9781560801719.ch5} \end{APACrefDOI}
\PrintBackRefs{\CurrentBib}

\bibitem [\protect \citeauthoryear {%
Oldenburg%
\ \BBA {} Li%
}{%
Oldenburg%
\ \BBA {} Li%
}{%
{\protect \APACyear {2012}}%
}]{%
ref47}
\APACinsertmetastar {%
ref47}%
\begin{APACrefauthors}%
Oldenburg, D.%
\BCBT {}\ \BBA {} Li, Y.%
\end{APACrefauthors}%
\unskip\
\newblock
\APACrefYearMonthDay{2012}{}{}.
\newblock
{\BBOQ}\APACrefatitle {5. Inversion for Applied Geophysics: A Tutorial} {5. inversion for applied geophysics: A tutorial}.{\BBCQ}
\newblock
\BIn{} \APACrefbtitle {Near-Surface Geophysics} {Near-surface geophysics}\ (\BPG~89-150).
\newblock
\begin{APACrefURL} \url{https://library.seg.org/doi/abs/10.1190/1.9781560801719.ch5} \end{APACrefURL}
\newblock
\begin{APACrefDOI} \doi{10.1190/1.9781560801719.ch5} \end{APACrefDOI}
\PrintBackRefs{\CurrentBib}

\bibitem [\protect \citeauthoryear {%
Oymak%
\ \BBA {} Soltanolkotabi%
}{%
Oymak%
\ \BBA {} Soltanolkotabi%
}{%
{\protect \APACyear {2019}}%
}]{%
pmlr-v97-oymak19a}
\APACinsertmetastar {%
pmlr-v97-oymak19a}%
\begin{APACrefauthors}%
Oymak, S.%
\BCBT {}\ \BBA {} Soltanolkotabi, M.%
\end{APACrefauthors}%
\unskip\
\newblock
\APACrefYearMonthDay{2019}{09--15 Jun}{}.
\newblock
{\BBOQ}\APACrefatitle {Overparameterized Nonlinear Learning: Gradient Descent Takes the Shortest Path?} {Overparameterized nonlinear learning: Gradient descent takes the shortest path?}{\BBCQ}
\newblock
\BIn{} K.~Chaudhuri\ \BBA {} R.~Salakhutdinov\ (\BEDS), \APACrefbtitle {Proceedings of the 36th International Conference on Machine Learning} {Proceedings of the 36th international conference on machine learning}\ (\BVOL~97, \BPGS\ 4951--4960).
\newblock
\APACaddressPublisher{}{PMLR}.
\newblock
\begin{APACrefURL} \url{https://proceedings.mlr.press/v97/oymak19a.html} \end{APACrefURL}
\PrintBackRefs{\CurrentBib}

\bibitem [\protect \citeauthoryear {%
Parker%
}{%
Parker%
}{%
{\protect \APACyear {1977}}%
}]{%
Parker1977}
\APACinsertmetastar {%
Parker1977}%
\begin{APACrefauthors}%
Parker, R\BPBI L.%
\end{APACrefauthors}%
\unskip\
\newblock
\APACrefYearMonthDay{1977}{}{}.
\newblock
{\BBOQ}\APACrefatitle {Understanding Inverse Theory} {Understanding inverse theory}.{\BBCQ}
\newblock
\APACjournalVolNumPages{Annual Review of Earth and Planetary Sciences}{5}{1}{35--64}.
\newblock
\begin{APACrefURL} \url{https://doi.org/10.1146/annurev.ea.05.050177.000343} \end{APACrefURL}
\newblock
\begin{APACrefDOI} \doi{10.1146/annurev.ea.05.050177.000343} \end{APACrefDOI}
\PrintBackRefs{\CurrentBib}

\bibitem [\protect \citeauthoryear {%
Peng%
}{%
Peng%
}{%
{\protect \APACyear {2025}}%
}]{%
peng2025deep}
\APACinsertmetastar {%
peng2025deep}%
\begin{APACrefauthors}%
Peng, L.%
\end{APACrefauthors}%
\unskip\
\newblock
\APACrefYear{2025}.
\newblock
\APACrefbtitle {Deep Learning Generalization: Theoretical Foundations and Practical Strategies} {Deep learning generalization: Theoretical foundations and practical strategies}.
\newblock
\APACaddressPublisher{London, UK}{Routledge}.
\PrintBackRefs{\CurrentBib}

\bibitem [\protect \citeauthoryear {%
Qi%
, Su%
, Mo%
\BCBL {}\ \BBA {} Guibas%
}{%
Qi%
\ \protect \BOthers {.}}{%
{\protect \APACyear {2017}}%
}]{%
qi2017pointnetdeeplearningpoint}
\APACinsertmetastar {%
qi2017pointnetdeeplearningpoint}%
\begin{APACrefauthors}%
Qi, C\BPBI R.%
, Su, H.%
, Mo, K.%
\BCBL {}\ \BBA {} Guibas, L\BPBI J.%
\end{APACrefauthors}%
\unskip\
\newblock
\APACrefYearMonthDay{2017}{}{}.
\newblock
\APACrefbtitle {PointNet: Deep Learning on Point Sets for 3D Classification and Segmentation.} {Pointnet: Deep learning on point sets for 3d classification and segmentation.}
\newblock
\begin{APACrefURL} \url{https://arxiv.org/abs/1612.00593} \end{APACrefURL}
\PrintBackRefs{\CurrentBib}

\bibitem [\protect \citeauthoryear {%
Raghu%
, Poole%
, Kleinberg%
, Ganguli%
\BCBL {}\ \BBA {} Sohl-Dickstein%
}{%
Raghu%
\ \protect \BOthers {.}}{%
{\protect \APACyear {2017}}%
}]{%
raghu2017expressivepowerdeepneural}
\APACinsertmetastar {%
raghu2017expressivepowerdeepneural}%
\begin{APACrefauthors}%
Raghu, M.%
, Poole, B.%
, Kleinberg, J.%
, Ganguli, S.%
\BCBL {}\ \BBA {} Sohl-Dickstein, J.%
\end{APACrefauthors}%
\unskip\
\newblock
\APACrefYearMonthDay{2017}{}{}.
\newblock
\APACrefbtitle {On the Expressive Power of Deep Neural Networks.} {On the expressive power of deep neural networks.}
\newblock
\begin{APACrefURL} \url{https://arxiv.org/abs/1606.05336} \end{APACrefURL}
\PrintBackRefs{\CurrentBib}

\bibitem [\protect \citeauthoryear {%
Rahaman%
\ \protect \BOthers {.}}{%
Rahaman%
\ \protect \BOthers {.}}{%
{\protect \APACyear {2019}}%
}]{%
rahaman2019spectralbiasneuralnetworks}
\APACinsertmetastar {%
rahaman2019spectralbiasneuralnetworks}%
\begin{APACrefauthors}%
Rahaman, N.%
, Baratin, A.%
, Arpit, D.%
, Draxler, F.%
, Lin, M.%
, Hamprecht, F\BPBI A.%
\BDBL {}Courville, A.%
\end{APACrefauthors}%
\unskip\
\newblock
\APACrefYearMonthDay{2019}{}{}.
\newblock
\APACrefbtitle {On the Spectral Bias of Neural Networks.} {On the spectral bias of neural networks.}
\newblock
\begin{APACrefURL} \url{https://arxiv.org/abs/1806.08734} \end{APACrefURL}
\PrintBackRefs{\CurrentBib}

\bibitem [\protect \citeauthoryear {%
Razin%
, Maman%
\BCBL {}\ \BBA {} Cohen%
}{%
Razin%
\ \protect \BOthers {.}}{%
{\protect \APACyear {2022}}%
}]{%
razin2022implicitregularizationhierarchicaltensor}
\APACinsertmetastar {%
razin2022implicitregularizationhierarchicaltensor}%
\begin{APACrefauthors}%
Razin, N.%
, Maman, A.%
\BCBL {}\ \BBA {} Cohen, N.%
\end{APACrefauthors}%
\unskip\
\newblock
\APACrefYearMonthDay{2022}{}{}.
\newblock
\APACrefbtitle {Implicit Regularization in Hierarchical Tensor Factorization and Deep Convolutional Neural Networks.} {Implicit regularization in hierarchical tensor factorization and deep convolutional neural networks.}
\newblock
\begin{APACrefURL} \url{https://arxiv.org/abs/2201.11729} \end{APACrefURL}
\PrintBackRefs{\CurrentBib}

\bibitem [\protect \citeauthoryear {%
Romero%
, Heidrich%
\BCBL {}\ \BBA {} Ravasi%
}{%
Romero%
\ \protect \BOthers {.}}{%
{\protect \APACyear {2025}}%
}]{%
Romero2025Bayesian}
\APACinsertmetastar {%
Romero2025Bayesian}%
\begin{APACrefauthors}%
Romero, J.%
, Heidrich, W.%
\BCBL {}\ \BBA {} Ravasi, M.%
\end{APACrefauthors}%
\unskip\
\newblock
\APACrefYearMonthDay{2025}{}{}.
\newblock
{\BBOQ}\APACrefatitle {Bayesian seismic inversion with implicit neural representations} {Bayesian seismic inversion with implicit neural representations}.{\BBCQ}
\newblock
\APACjournalVolNumPages{Geophysical Journal International}{242}{3}{1--21}.
\newblock
\begin{APACrefURL} \url{https://doi.org/10.1093/gji/ggaf249} \end{APACrefURL}
\newblock
\begin{APACrefDOI} \doi{10.1093/gji/ggaf249} \end{APACrefDOI}
\PrintBackRefs{\CurrentBib}

\bibitem [\protect \citeauthoryear {%
Sagun%
, Bottou%
\BCBL {}\ \BBA {} LeCun%
}{%
Sagun%
\ \protect \BOthers {.}}{%
{\protect \APACyear {2017}}%
}]{%
sagun2017eigenvalueshessiandeeplearning}
\APACinsertmetastar {%
sagun2017eigenvalueshessiandeeplearning}%
\begin{APACrefauthors}%
Sagun, L.%
, Bottou, L.%
\BCBL {}\ \BBA {} LeCun, Y.%
\end{APACrefauthors}%
\unskip\
\newblock
\APACrefYearMonthDay{2017}{}{}.
\newblock
\APACrefbtitle {Eigenvalues of the Hessian in Deep Learning: Singularity and Beyond.} {Eigenvalues of the hessian in deep learning: Singularity and beyond.}
\newblock
\begin{APACrefURL} \url{https://arxiv.org/abs/1611.07476} \end{APACrefURL}
\PrintBackRefs{\CurrentBib}

\bibitem [\protect \citeauthoryear {%
Schliserman%
, Vansover-Hager%
\BCBL {}\ \BBA {} Koren%
}{%
Schliserman%
\ \protect \BOthers {.}}{%
{\protect \APACyear {2025}}%
}]{%
schliserman2025flatminimageneralizationinsights}
\APACinsertmetastar {%
schliserman2025flatminimageneralizationinsights}%
\begin{APACrefauthors}%
Schliserman, M.%
, Vansover-Hager, S.%
\BCBL {}\ \BBA {} Koren, T.%
\end{APACrefauthors}%
\unskip\
\newblock
\APACrefYearMonthDay{2025}{}{}.
\newblock
\APACrefbtitle {Flat Minima and Generalization: Insights from Stochastic Convex Optimization.} {Flat minima and generalization: Insights from stochastic convex optimization.}
\newblock
\begin{APACrefURL} \url{https://arxiv.org/abs/2511.03548} \end{APACrefURL}
\PrintBackRefs{\CurrentBib}

\bibitem [\protect \citeauthoryear {%
Schouten%
, Furseth%
\BCBL {}\ \BBA {} van Nieuwkoop%
}{%
Schouten%
\ \protect \BOthers {.}}{%
{\protect \APACyear {2022}}%
}]{%
doi:https://doi.org/10.1002/9781119722748.ch16}
\APACinsertmetastar {%
doi:https://doi.org/10.1002/9781119722748.ch16}%
\begin{APACrefauthors}%
Schouten, D.%
, Furseth, D.%
\BCBL {}\ \BBA {} van Nieuwkoop, J.%
\end{APACrefauthors}%
\unskip\
\newblock
\APACrefYearMonthDay{2022}{}{}.
\newblock
{\BBOQ}\APACrefatitle {Muon Tomography for Underground Resources} {Muon tomography for underground resources}.{\BBCQ}
\newblock
\BIn{} \APACrefbtitle {Muography} {Muography}\ (\BPG~221-235).
\newblock
\APACaddressPublisher{}{American Geophysical Union (AGU)}.
\newblock
\begin{APACrefURL} \url{https://agupubs.onlinelibrary.wiley.com/doi/abs/10.1002/9781119722748.ch16} \end{APACrefURL}
\newblock
\begin{APACrefDOI} \doi{https://doi.org/10.1002/9781119722748.ch16} \end{APACrefDOI}
\PrintBackRefs{\CurrentBib}

\bibitem [\protect \citeauthoryear {%
J.~Sun%
, Innanen%
, Zhang%
\BCBL {}\ \BBA {} Trad%
}{%
J.~Sun%
\ \protect \BOthers {.}}{%
{\protect \APACyear {2023}}%
}]{%
https://doi.org/10.1029/2022JB025964}
\APACinsertmetastar {%
https://doi.org/10.1029/2022JB025964}%
\begin{APACrefauthors}%
Sun, J.%
, Innanen, K.%
, Zhang, T.%
\BCBL {}\ \BBA {} Trad, D.%
\end{APACrefauthors}%
\unskip\
\newblock
\APACrefYearMonthDay{2023}{}{}.
\newblock
{\BBOQ}\APACrefatitle {Implicit Seismic Full Waveform Inversion With Deep Neural Representation} {Implicit seismic full waveform inversion with deep neural representation}.{\BBCQ}
\newblock
\APACjournalVolNumPages{Journal of Geophysical Research: Solid Earth}{128}{3}{e2022JB025964}.
\newblock
\begin{APACrefURL} \url{https://agupubs.onlinelibrary.wiley.com/doi/abs/10.1029/2022JB025964} \end{APACrefURL}
\newblock
\APACrefnote{e2022JB025964 2022JB025964}
\newblock
\begin{APACrefDOI} \doi{https://doi.org/10.1029/2022JB025964} \end{APACrefDOI}
\PrintBackRefs{\CurrentBib}

\bibitem [\protect \citeauthoryear {%
J.~Sun%
\ \BBA {} Li%
}{%
J.~Sun%
\ \BBA {} Li%
}{%
{\protect \APACyear {2015}}%
}]{%
Sun2015}
\APACinsertmetastar {%
Sun2015}%
\begin{APACrefauthors}%
Sun, J.%
\BCBT {}\ \BBA {} Li, Y.%
\end{APACrefauthors}%
\unskip\
\newblock
\APACrefYearMonthDay{2015}{}{}.
\newblock
{\BBOQ}\APACrefatitle {Multidomain petrophysically constrained inversion and geology differentiation using guided fuzzy c-means clustering} {Multidomain petrophysically constrained inversion and geology differentiation using guided fuzzy c-means clustering}.{\BBCQ}
\newblock
\APACjournalVolNumPages{Geophysics}{80}{4}{ID1--ID18}.
\newblock
\begin{APACrefDOI} \doi{10.1190/geo2014-0049.1} \end{APACrefDOI}
\PrintBackRefs{\CurrentBib}

\bibitem [\protect \citeauthoryear {%
Y.~Sun%
, Liu%
, Xie%
, Wohlberg%
\BCBL {}\ \BBA {} Kamilov%
}{%
Y.~Sun%
\ \protect \BOthers {.}}{%
{\protect \APACyear {2021}}%
}]{%
9606601}
\APACinsertmetastar {%
9606601}%
\begin{APACrefauthors}%
Sun, Y.%
, Liu, J.%
, Xie, M.%
, Wohlberg, B.%
\BCBL {}\ \BBA {} Kamilov, U\BPBI S.%
\end{APACrefauthors}%
\unskip\
\newblock
\APACrefYearMonthDay{2021}{}{}.
\newblock
{\BBOQ}\APACrefatitle {CoIL: Coordinate-Based Internal Learning for Tomographic Imaging} {Coil: Coordinate-based internal learning for tomographic imaging}.{\BBCQ}
\newblock
\APACjournalVolNumPages{IEEE Transactions on Computational Imaging}{7}{}{1400-1412}.
\newblock
\begin{APACrefDOI} \doi{10.1109/TCI.2021.3125564} \end{APACrefDOI}
\PrintBackRefs{\CurrentBib}

\bibitem [\protect \citeauthoryear {%
H\BPBI K.~Tanaka%
\ \protect \BOthers {.}}{%
H\BPBI K.~Tanaka%
\ \protect \BOthers {.}}{%
{\protect \APACyear {2007}}%
}]{%
TANAKA2007104}
\APACinsertmetastar {%
TANAKA2007104}%
\begin{APACrefauthors}%
Tanaka, H\BPBI K.%
, Nakano, T.%
, Takahashi, S.%
, Yoshida, J.%
, Takeo, M.%
, Oikawa, J.%
\BDBL {}Niwa, K.%
\end{APACrefauthors}%
\unskip\
\newblock
\APACrefYearMonthDay{2007}{}{}.
\newblock
{\BBOQ}\APACrefatitle {High resolution imaging in the inhomogeneous crust with cosmic-ray muon radiography: The density structure below the volcanic crater floor of Mt. Asama, Japan} {High resolution imaging in the inhomogeneous crust with cosmic-ray muon radiography: The density structure below the volcanic crater floor of mt. asama, japan}.{\BBCQ}
\newblock
\APACjournalVolNumPages{Earth and Planetary Science Letters}{263}{1}{104-113}.
\newblock
\begin{APACrefURL} \url{https://www.sciencedirect.com/science/article/pii/S0012821X07005638} \end{APACrefURL}
\newblock
\begin{APACrefDOI} \doi{https://doi.org/10.1016/j.epsl.2007.09.001} \end{APACrefDOI}
\PrintBackRefs{\CurrentBib}

\bibitem [\protect \citeauthoryear {%
H\BPBI K\BPBI M.~Tanaka%
\ \protect \BOthers {.}}{%
H\BPBI K\BPBI M.~Tanaka%
\ \protect \BOthers {.}}{%
{\protect \APACyear {2010}}%
}]{%
https://doi.org/10.1029/2010JB007677}
\APACinsertmetastar {%
https://doi.org/10.1029/2010JB007677}%
\begin{APACrefauthors}%
Tanaka, H\BPBI K\BPBI M.%
, Taira, H.%
, Uchida, T.%
, Tanaka, M.%
, Takeo, M.%
, Ohminato, T.%
\BDBL {}Tsuiji, H.%
\end{APACrefauthors}%
\unskip\
\newblock
\APACrefYearMonthDay{2010}{}{}.
\newblock
{\BBOQ}\APACrefatitle {Three-dimensional computational axial tomography scan of a volcano with cosmic ray muon radiography} {Three-dimensional computational axial tomography scan of a volcano with cosmic ray muon radiography}.{\BBCQ}
\newblock
\APACjournalVolNumPages{Journal of Geophysical Research: Solid Earth}{115}{B12}{}.
\newblock
\begin{APACrefURL} \url{https://agupubs.onlinelibrary.wiley.com/doi/abs/10.1029/2010JB007677} \end{APACrefURL}
\newblock
\begin{APACrefDOI} \doi{https://doi.org/10.1029/2010JB007677} \end{APACrefDOI}
\PrintBackRefs{\CurrentBib}

\bibitem [\protect \citeauthoryear {%
Tancik%
\ \protect \BOthers {.}}{%
Tancik%
\ \protect \BOthers {.}}{%
{\protect \APACyear {2020}}%
}]{%
tancik2020fourierfeaturesletnetworks}
\APACinsertmetastar {%
tancik2020fourierfeaturesletnetworks}%
\begin{APACrefauthors}%
Tancik, M.%
, Srinivasan, P\BPBI P.%
, Mildenhall, B.%
, Fridovich-Keil, S.%
, Raghavan, N.%
, Singhal, U.%
\BDBL {}Ng, R.%
\end{APACrefauthors}%
\unskip\
\newblock
\APACrefYearMonthDay{2020}{}{}.
\newblock
\APACrefbtitle {Fourier Features Let Networks Learn High Frequency Functions in Low Dimensional Domains.} {Fourier features let networks learn high frequency functions in low dimensional domains.}
\newblock
\begin{APACrefURL} \url{https://arxiv.org/abs/2006.10739} \end{APACrefURL}
\PrintBackRefs{\CurrentBib}

\bibitem [\protect \citeauthoryear {%
Tikhonov%
\ \BBA {} Arsenin%
}{%
Tikhonov%
\ \BBA {} Arsenin%
}{%
{\protect \APACyear {1977}}%
}]{%
tikhonov1977solutions}
\APACinsertmetastar {%
tikhonov1977solutions}%
\begin{APACrefauthors}%
Tikhonov, A\BPBI N.%
\BCBT {}\ \BBA {} Arsenin, V\BPBI Y.%
\end{APACrefauthors}%
\unskip\
\newblock
\APACrefYear{1977}.
\newblock
\APACrefbtitle {Solutions of ill-posed problems} {Solutions of ill-posed problems}.
\newblock
\APACaddressPublisher{Washington, D.C.}{V. H. Winston \& Sons}.
\newblock
\APACrefnote{Distributed solely by Halsted Press, a division of John Wiley \& Sons, New York}
\PrintBackRefs{\CurrentBib}

\bibitem [\protect \citeauthoryear {%
Tromp%
, Tape%
\BCBL {}\ \BBA {} Liu%
}{%
Tromp%
\ \protect \BOthers {.}}{%
{\protect \APACyear {2005}}%
}]{%
Tromp2005}
\APACinsertmetastar {%
Tromp2005}%
\begin{APACrefauthors}%
Tromp, J.%
, Tape, C.%
\BCBL {}\ \BBA {} Liu, Q.%
\end{APACrefauthors}%
\unskip\
\newblock
\APACrefYearMonthDay{2005}{{\APACmonth{01}}}{}.
\newblock
{\BBOQ}\APACrefatitle {Seismic tomography, adjoint methods, time reversal and banana-doughnut kernels} {Seismic tomography, adjoint methods, time reversal and banana-doughnut kernels}.{\BBCQ}
\newblock
\APACjournalVolNumPages{Geophysical Journal International}{160}{1}{195--216}.
\newblock
\begin{APACrefURL} \url{https://doi.org/10.1111/j.1365-246X.2004.02453.x} \end{APACrefURL}
\newblock
\begin{APACrefDOI} \doi{10.1111/j.1365-246X.2004.02453.x} \end{APACrefDOI}
\PrintBackRefs{\CurrentBib}

\bibitem [\protect \citeauthoryear {%
Vardi%
}{%
Vardi%
}{%
{\protect \APACyear {2022}}%
}]{%
vardi2022implicitbiasdeeplearningalgorithms}
\APACinsertmetastar {%
vardi2022implicitbiasdeeplearningalgorithms}%
\begin{APACrefauthors}%
Vardi, G.%
\end{APACrefauthors}%
\unskip\
\newblock
\APACrefYearMonthDay{2022}{}{}.
\newblock
\APACrefbtitle {On the Implicit Bias in Deep-Learning Algorithms.} {On the implicit bias in deep-learning algorithms.}
\newblock
\begin{APACrefURL} \url{https://arxiv.org/abs/2208.12591} \end{APACrefURL}
\PrintBackRefs{\CurrentBib}

\bibitem [\protect \citeauthoryear {%
Wang%
\ \protect \BOthers {.}}{%
Wang%
\ \protect \BOthers {.}}{%
{\protect \APACyear {2027}}%
}]{%
WANG2027106277}
\APACinsertmetastar {%
WANG2027106277}%
\begin{APACrefauthors}%
Wang, Y.%
, Garcia, X.%
, Attias, E.%
, Zhang, B.%
, Xiong, F.%
, Liu, J.%
\BCBL {}\ \BBA {} Guo, Z.%
\end{APACrefauthors}%
\unskip\
\newblock
\APACrefYearMonthDay{2027}{}{}.
\newblock
{\BBOQ}\APACrefatitle {Implicit neural representation for 2D magnetotelluric inversion: A physics-constrained deep learning approach} {Implicit neural representation for 2d magnetotelluric inversion: A physics-constrained deep learning approach}.{\BBCQ}
\newblock
\APACjournalVolNumPages{Computers \& Geosciences}{218}{}{106277}.
\newblock
\begin{APACrefURL} \url{https://www.sciencedirect.com/science/article/pii/S0098300426001743} \end{APACrefURL}
\newblock
\begin{APACrefDOI} \doi{https://doi.org/10.1016/j.cageo.2026.106277} \end{APACrefDOI}
\PrintBackRefs{\CurrentBib}

\bibitem [\protect \citeauthoryear {%
Wang%
, Xu%
, Zhao%
\BCBL {}\ \BBA {} Tao%
}{%
Wang%
\ \protect \BOthers {.}}{%
{\protect \APACyear {2023}}%
}]{%
wang2023goodregularitycreateslarge}
\APACinsertmetastar {%
wang2023goodregularitycreateslarge}%
\begin{APACrefauthors}%
Wang, Y.%
, Xu, Z.%
, Zhao, T.%
\BCBL {}\ \BBA {} Tao, M.%
\end{APACrefauthors}%
\unskip\
\newblock
\APACrefYearMonthDay{2023}{}{}.
\newblock
\APACrefbtitle {Good regularity creates large learning rate implicit biases: edge of stability, balancing, and catapult.} {Good regularity creates large learning rate implicit biases: edge of stability, balancing, and catapult.}
\newblock
\begin{APACrefURL} \url{https://arxiv.org/abs/2310.17087} \end{APACrefURL}
\PrintBackRefs{\CurrentBib}

\bibitem [\protect \citeauthoryear {%
Wen%
, Li%
\BCBL {}\ \BBA {} Ma%
}{%
Wen%
\ \protect \BOthers {.}}{%
{\protect \APACyear {2023}}%
}]{%
wen2023sharpnessminimizationalgorithmsminimize}
\APACinsertmetastar {%
wen2023sharpnessminimizationalgorithmsminimize}%
\begin{APACrefauthors}%
Wen, K.%
, Li, Z.%
\BCBL {}\ \BBA {} Ma, T.%
\end{APACrefauthors}%
\unskip\
\newblock
\APACrefYearMonthDay{2023}{}{}.
\newblock
\APACrefbtitle {Sharpness Minimization Algorithms Do Not Only Minimize Sharpness To Achieve Better Generalization.} {Sharpness minimization algorithms do not only minimize sharpness to achieve better generalization.}
\newblock
\begin{APACrefURL} \url{https://arxiv.org/abs/2307.11007} \end{APACrefURL}
\PrintBackRefs{\CurrentBib}

\bibitem [\protect \citeauthoryear {%
F.~Wu%
, Li%
, Fu%
, Han%
\BCBL {}\ \BBA {} Chen%
}{%
F.~Wu%
\ \protect \BOthers {.}}{%
{\protect \APACyear {2026}}%
}]{%
Wu2026HighResolutionEFWI}
\APACinsertmetastar {%
Wu2026HighResolutionEFWI}%
\begin{APACrefauthors}%
Wu, F.%
, Li, Y.%
, Fu, Z.%
, Han, B.%
\BCBL {}\ \BBA {} Chen, Y.%
\end{APACrefauthors}%
\unskip\
\newblock
\APACrefYearMonthDay{2026}{}{}.
\newblock
{\BBOQ}\APACrefatitle {High-resolution elastic full-waveform inversion using dual-channel CNN and Kolmogorov--Arnold network} {High-resolution elastic full-waveform inversion using dual-channel cnn and kolmogorov--arnold network}.{\BBCQ}
\newblock
\APACjournalVolNumPages{Journal of Applied Geophysics}{246}{}{106095}.
\newblock
\begin{APACrefURL} \url{https://doi.org/10.1016/j.jappgeo.2026.106095} \end{APACrefURL}
\newblock
\begin{APACrefDOI} \doi{10.1016/j.jappgeo.2026.106095} \end{APACrefDOI}
\PrintBackRefs{\CurrentBib}

\bibitem [\protect \citeauthoryear {%
S.~Wu%
, Sun%
\BCBL {}\ \BBA {} Chen%
}{%
S.~Wu%
\ \protect \BOthers {.}}{%
{\protect \APACyear {2025}}%
}]{%
Wu2025Variational}
\APACinsertmetastar {%
Wu2025Variational}%
\begin{APACrefauthors}%
Wu, S.%
, Sun, J.%
\BCBL {}\ \BBA {} Chen, J.%
\end{APACrefauthors}%
\unskip\
\newblock
\APACrefYearMonthDay{2025}{}{}.
\newblock
{\BBOQ}\APACrefatitle {Variational inference for geophysical Bayesian inverse problems using normalizing flows: an unsupervised approach to electromagnetic data inversion} {Variational inference for geophysical bayesian inverse problems using normalizing flows: an unsupervised approach to electromagnetic data inversion}.{\BBCQ}
\newblock
\APACjournalVolNumPages{Geophysical Journal International}{242}{}{1--14}.
\newblock
\begin{APACrefURL} \url{https://doi.org/10.1093/gji/ggaf239} \end{APACrefURL}
\newblock
\begin{APACrefDOI} \doi{10.1093/gji/ggaf239} \end{APACrefDOI}
\PrintBackRefs{\CurrentBib}

\bibitem [\protect \citeauthoryear {%
Y.~Wu%
\ \BBA {} Ma%
}{%
Y.~Wu%
\ \BBA {} Ma%
}{%
{\protect \APACyear {2025}}%
}]{%
https://doi.org/10.1029/2025JH000621}
\APACinsertmetastar {%
https://doi.org/10.1029/2025JH000621}%
\begin{APACrefauthors}%
Wu, Y.%
\BCBT {}\ \BBA {} Ma, J.%
\end{APACrefauthors}%
\unskip\
\newblock
\APACrefYearMonthDay{2025}{}{}.
\newblock
{\BBOQ}\APACrefatitle {How Does Neural Network Reparametrization Improve Geophysical Inversion?} {How does neural network reparametrization improve geophysical inversion?}{\BBCQ}
\newblock
\APACjournalVolNumPages{Journal of Geophysical Research: Machine Learning and Computation}{2}{2}{e2025JH000621}.
\newblock
\begin{APACrefURL} \url{https://agupubs.onlinelibrary.wiley.com/doi/abs/10.1029/2025JH000621} \end{APACrefURL}
\newblock
\APACrefnote{e2025JH000621 2025JH000621}
\newblock
\begin{APACrefDOI} \doi{https://doi.org/10.1029/2025JH000621} \end{APACrefDOI}
\PrintBackRefs{\CurrentBib}

\bibitem [\protect \citeauthoryear {%
Xu%
\ \BBA {} Heagy%
}{%
Xu%
\ \BBA {} Heagy%
}{%
{\protect \APACyear {2024}}%
}]{%
10587271}
\APACinsertmetastar {%
10587271}%
\begin{APACrefauthors}%
Xu, A.%
\BCBT {}\ \BBA {} Heagy, L\BPBI J.%
\end{APACrefauthors}%
\unskip\
\newblock
\APACrefYearMonthDay{2024}{}{}.
\newblock
{\BBOQ}\APACrefatitle {A Test-Time Learning Approach to Reparameterize the Geophysical Inverse Problem with a Convolutional Neural Network} {A test-time learning approach to reparameterize the geophysical inverse problem with a convolutional neural network}.{\BBCQ}
\newblock
\APACjournalVolNumPages{IEEE Transactions on Geoscience and Remote Sensing}{}{}{1-1}.
\newblock
\begin{APACrefDOI} \doi{10.1109/TGRS.2024.3424659} \end{APACrefDOI}
\PrintBackRefs{\CurrentBib}

\bibitem [\protect \citeauthoryear {%
Xu%
\ \BBA {} Heagy%
}{%
Xu%
\ \BBA {} Heagy%
}{%
{\protect \APACyear {2025}}%
}]{%
11053853}
\APACinsertmetastar {%
11053853}%
\begin{APACrefauthors}%
Xu, A.%
\BCBT {}\ \BBA {} Heagy, L\BPBI J.%
\end{APACrefauthors}%
\unskip\
\newblock
\APACrefYearMonthDay{2025}{}{}.
\newblock
{\BBOQ}\APACrefatitle {Toward Understanding the Benefits of Neural Network Parameterizations in Geophysical Inversions: A Study With Neural Fields} {Toward understanding the benefits of neural network parameterizations in geophysical inversions: A study with neural fields}.{\BBCQ}
\newblock
\APACjournalVolNumPages{IEEE Transactions on Geoscience and Remote Sensing}{63}{}{1-14}.
\newblock
\begin{APACrefDOI} \doi{10.1109/TGRS.2025.3583970} \end{APACrefDOI}
\PrintBackRefs{\CurrentBib}

\bibitem [\protect \citeauthoryear {%
Yang%
\ \BBA {} Ma%
}{%
Yang%
\ \BBA {} Ma%
}{%
{\protect \APACyear {2025}}%
}]{%
Yang2025GaborFWI}
\APACinsertmetastar {%
Yang2025GaborFWI}%
\begin{APACrefauthors}%
Yang, F.%
\BCBT {}\ \BBA {} Ma, J.%
\end{APACrefauthors}%
\unskip\
\newblock
\APACrefYearMonthDay{2025}{}{}.
\newblock
{\BBOQ}\APACrefatitle {Gabor wavelet-activation implicit neural learning for full-waveform inversion} {Gabor wavelet-activation implicit neural learning for full-waveform inversion}.{\BBCQ}
\newblock
\APACjournalVolNumPages{Geophysics}{90}{3}{R71--R87}.
\newblock
\begin{APACrefURL} \url{https://doi.org/10.1190/GEO2024-0038.1} \end{APACrefURL}
\newblock
\begin{APACrefDOI} \doi{10.1190/GEO2024-0038.1} \end{APACrefDOI}
\PrintBackRefs{\CurrentBib}

\bibitem [\protect \citeauthoryear {%
Yun%
, Sra%
\BCBL {}\ \BBA {} Jadbabaie%
}{%
Yun%
\ \protect \BOthers {.}}{%
{\protect \APACyear {2019}}%
}]{%
yun2019smallrelunetworkspowerful}
\APACinsertmetastar {%
yun2019smallrelunetworkspowerful}%
\begin{APACrefauthors}%
Yun, C.%
, Sra, S.%
\BCBL {}\ \BBA {} Jadbabaie, A.%
\end{APACrefauthors}%
\unskip\
\newblock
\APACrefYearMonthDay{2019}{}{}.
\newblock
\APACrefbtitle {Small ReLU networks are powerful memorizers: a tight analysis of memorization capacity.} {Small relu networks are powerful memorizers: a tight analysis of memorization capacity.}
\newblock
\begin{APACrefURL} \url{https://arxiv.org/abs/1810.07770} \end{APACrefURL}
\PrintBackRefs{\CurrentBib}

\bibitem [\protect \citeauthoryear {%
C.~Zhang%
, Bengio%
, Hardt%
, Recht%
\BCBL {}\ \BBA {} Vinyals%
}{%
C.~Zhang%
\ \protect \BOthers {.}}{%
{\protect \APACyear {2021}}%
}]{%
rethink}
\APACinsertmetastar {%
rethink}%
\begin{APACrefauthors}%
Zhang, C.%
, Bengio, S.%
, Hardt, M.%
, Recht, B.%
\BCBL {}\ \BBA {} Vinyals, O.%
\end{APACrefauthors}%
\unskip\
\newblock
\APACrefYearMonthDay{2021}{{\APACmonth{02}}}{}.
\newblock
{\BBOQ}\APACrefatitle {Understanding deep learning (still) requires rethinking generalization} {Understanding deep learning (still) requires rethinking generalization}.{\BBCQ}
\newblock
\APACjournalVolNumPages{Commun. ACM}{64}{3}{107–115}.
\newblock
\begin{APACrefURL} \url{https://doi.org/10.1145/3446776} \end{APACrefURL}
\newblock
\begin{APACrefDOI} \doi{10.1145/3446776} \end{APACrefDOI}
\PrintBackRefs{\CurrentBib}

\bibitem [\protect \citeauthoryear {%
T.~Zhang%
, Sun%
, Trad%
\BCBL {}\ \BBA {} Innanen%
}{%
T.~Zhang%
\ \protect \BOthers {.}}{%
{\protect \APACyear {2023}}%
}]{%
10097732}
\APACinsertmetastar {%
10097732}%
\begin{APACrefauthors}%
Zhang, T.%
, Sun, J.%
, Trad, D.%
\BCBL {}\ \BBA {} Innanen, K.%
\end{APACrefauthors}%
\unskip\
\newblock
\APACrefYearMonthDay{2023}{}{}.
\newblock
{\BBOQ}\APACrefatitle {Multilayer Perceptron and Bayesian Neural Network-Based Elastic Implicit Full Waveform Inversion} {Multilayer perceptron and bayesian neural network-based elastic implicit full waveform inversion}.{\BBCQ}
\newblock
\APACjournalVolNumPages{IEEE Transactions on Geoscience and Remote Sensing}{61}{}{1-16}.
\newblock
\begin{APACrefDOI} \doi{10.1109/TGRS.2023.3265657} \end{APACrefDOI}
\PrintBackRefs{\CurrentBib}

\bibitem [\protect \citeauthoryear {%
X.~Zhang%
\ \BBA {} Curtis%
}{%
X.~Zhang%
\ \BBA {} Curtis%
}{%
{\protect \APACyear {2021}}%
}]{%
Zhang2021BayesianINN}
\APACinsertmetastar {%
Zhang2021BayesianINN}%
\begin{APACrefauthors}%
Zhang, X.%
\BCBT {}\ \BBA {} Curtis, A.%
\end{APACrefauthors}%
\unskip\
\newblock
\APACrefYearMonthDay{2021}{}{}.
\newblock
{\BBOQ}\APACrefatitle {Bayesian geophysical inversion using invertible neural networks} {Bayesian geophysical inversion using invertible neural networks}.{\BBCQ}
\newblock
\APACjournalVolNumPages{Journal of Geophysical Research: Solid Earth}{126}{9}{e2021JB022320}.
\newblock
\begin{APACrefURL} \url{https://doi.org/10.1029/2021JB022320} \end{APACrefURL}
\newblock
\begin{APACrefDOI} \doi{10.1029/2021JB022320} \end{APACrefDOI}
\PrintBackRefs{\CurrentBib}

\bibitem [\protect \citeauthoryear {%
W.~Zhu%
, Xu%
, Darve%
, Biondi%
\BCBL {}\ \BBA {} Beroza%
}{%
W.~Zhu%
\ \protect \BOthers {.}}{%
{\protect \APACyear {2021}}%
}]{%
zhu2021integratingdeepneuralnetworks}
\APACinsertmetastar {%
zhu2021integratingdeepneuralnetworks}%
\begin{APACrefauthors}%
Zhu, W.%
, Xu, K.%
, Darve, E.%
, Biondi, B.%
\BCBL {}\ \BBA {} Beroza, G\BPBI C.%
\end{APACrefauthors}%
\unskip\
\newblock
\APACrefYearMonthDay{2021}{}{}.
\newblock
\APACrefbtitle {Integrating Deep Neural Networks with Full-waveform Inversion: Reparametrization, Regularization, and Uncertainty Quantification.} {Integrating deep neural networks with full-waveform inversion: Reparametrization, regularization, and uncertainty quantification.}
\newblock
\begin{APACrefURL} \url{https://arxiv.org/abs/2012.11149} \end{APACrefURL}
\PrintBackRefs{\CurrentBib}

\bibitem [\protect \citeauthoryear {%
Z.~Zhu%
, Wu%
, Yu%
, Wu%
\BCBL {}\ \BBA {} Ma%
}{%
Z.~Zhu%
\ \protect \BOthers {.}}{%
{\protect \APACyear {2019}}%
}]{%
zhu2019anisotropicnoisestochasticgradient}
\APACinsertmetastar {%
zhu2019anisotropicnoisestochasticgradient}%
\begin{APACrefauthors}%
Zhu, Z.%
, Wu, J.%
, Yu, B.%
, Wu, L.%
\BCBL {}\ \BBA {} Ma, J.%
\end{APACrefauthors}%
\unskip\
\newblock
\APACrefYearMonthDay{2019}{}{}.
\newblock
\APACrefbtitle {The Anisotropic Noise in Stochastic Gradient Descent: Its Behavior of Escaping from Sharp Minima and Regularization Effects.} {The anisotropic noise in stochastic gradient descent: Its behavior of escaping from sharp minima and regularization effects.}
\newblock
\begin{APACrefURL} \url{https://arxiv.org/abs/1803.00195} \end{APACrefURL}
\PrintBackRefs{\CurrentBib}

\end{thebibliography}

\end{document}